\documentclass{article}

\usepackage[main,final]{neurips_2026}

\usepackage[utf8]{inputenc}
\usepackage[T2A,T1]{fontenc}
\usepackage[russian,english]{babel}
\DeclareTextSymbolDefault{\cyrk}{T2A}
\DeclareTextSymbolDefault{\cyrn}{T2A}
\DeclareTextSymbolDefault{\cyri}{T2A}
\DeclareTextSymbolDefault{\cyrg}{T2A}
\DeclareTextSymbolDefault{\cyra}{T2A}
\DeclareTextSymbolDefault{\cyrd}{T2A}
\DeclareTextSymbolDefault{\cyrl}{T2A}
\DeclareTextSymbolDefault{\cyrya}{T2A}
\DeclareTextSymbolDefault{\cyrb}{T2A}
\DeclareTextSymbolDefault{\cyrr}{T2A}
\DeclareTextSymbolDefault{\cyro}{T2A}
\DeclareTextSymbolDefault{\cyrsh}{T2A}
\DeclareTextSymbolDefault{\cyryu}{T2A}
\usepackage{hyperref}
\usepackage{url}
\usepackage{microtype}
\usepackage{graphicx}
\usepackage{tikz}
\usepackage{adjustbox}
\usepackage{subcaption}
\usetikzlibrary{arrows.meta,positioning,calc,decorations.pathreplacing}
\usepackage{subcaption}
\usepackage{booktabs}
\usepackage{amsmath}
\usepackage[capitalize,noabbrev]{cleveref}
\usepackage{amssymb}
\usepackage{amsfonts}
\usepackage{mathtools}
\usepackage{amsthm}
\usepackage{enumitem}
\usepackage{nicefrac}
\usepackage{xcolor}
\usepackage{float}
\usepackage{tabularx}

\newcolumntype{Y}{>{\raggedright\arraybackslash}X}

\theoremstyle{plain}
\newtheorem{theorem}{Theorem}[section]
\newtheorem{proposition}[theorem]{Proposition}

\theoremstyle{definition}

\theoremstyle{remark}

\title{Ad-Hoc Teamwork from Human Demonstrations}

\author{%
Darius Muglich\thanks{Part of this work was carried out while visiting CHAI at the University of California, Berkeley.}\\
University of Oxford; BOLD
\And Niklas Lauffer\\
CHAI, University of California, Berkeley
\AND Tin Dizdarevi\'{c}
\And Jakob Nicolaus Foerster\\
University of Oxford; BOLD
}
\hypersetup{hidelinks,pdftitle={Ad-Hoc Teamwork from Human Demonstrations},
 pdfauthor={Darius Muglich, Niklas Lauffer, Tin Dizdarević, Jakob Nicolaus Foerster}}

\begin{document}

\maketitle

\begin{abstract}
Human players in cooperative games often rely on conventions: reusable patterns of play that coordinate well when used by the whole team, but can fail otherwise. Evaluating agents in this setting is difficult because human demonstration datasets are usually unlabeled: trajectories do not identify which player, group, or convention produced them. As a result, standard proxy-based evaluations can miss important population diversity. In particular, proxy bots produced by regularised self-play around a pooled behavioural cloning policy can remain concentrated around a single dominant mode of play. We introduce a pipeline for recovering and evaluating this hidden convention diversity from unlabeled demonstrations. Our method first learns latent convention structure from the dataset, then selects a compact set of distinct but plausible conventions, and finally reconstructs each selected convention into a high-performing playable proxy using KL-regularised PPO. A key practical challenge is that KL-regularised PPO is sensitive to the KL penalty, which is often tuned using online interaction. We provide an empirical offline calibration procedure for choosing the requested KL target in the PPO+KL reconstruction settings studied here. On Hanabi, we find that the BC-derived proxy suite is highly concentrated, and that the relative ordering of agents changes when evaluation uses the latent proxy suite instead.
\end{abstract}

% Human players in cooperative games often rely on conventions: reusable patterns of play that coordinate well when used by the entire team but can fail otherwise. 
% Evaluating machine learning methods in this area is challenging, since existing human datasets are usually unlabled, i.e. trajectories don't contain player IDs. As a result, common approaches, such using proxy bots based on regularised selfplay fail to reflect the diversity of the population. Instead of using diverse conventions, they collapse to one mode of play.
% To address this, we introduce a pipeline that first recovers latent clusters from unlabled datasets and then recovers a more diverse set of high performing proxy bots from these using KL-regularised PPO. 
% One of the key challenges with KL-regularised PPO is that the outcome is sensitive to the KL penalty and usually is tuned using \textit{online} data. Instead, using conceptual arguments we show that it can be calibrated fully offline. Our results show that the ordering of methods on the Hanabi teamwork benchmark changes depending on if and which latents are used for reconstruction. As such, we highlight an important shortcoming in current benchmarks and provide a compelling solution. 

\section{Introduction} \label{sec:intro}

Human coordination often depends on conventions \citep{lewis1969convention}. 
In cooperative games, different groups of players may use different signaling patterns or interpret the same action in different ways. 
These conventions can work well when shared, yet can fail otherwise. 
We study a setting in which a learner is given access to human-human games, but the demonstrations do not identify which player, group, or convention produced each trajectory. 
At deployment, the learner must coordinate zero-shot with new partners from the same broad human population. 
We call this setting \emph{ad-hoc teamwork from human demonstrations} (AHT-HD).

Evaluation in AHT-HD is difficult. 
The most direct test is to evaluate with real human partners, but human evaluation is expensive, noisy, and hard to reproduce~\citep{abramson2022evaluating}. 
A common alternative is proxy-based evaluation: train artificial partner policies from human-human demonstrations, then use them as a reproducible test suite. 
The Ad-Hoc Human-AI Coordination Challenge (AH2AC2) \citep{dizdarevic2025ad} follows this approach in Hanabi \citep{bard2020hanabi}: it trains behavioural cloning (BC) on a large corpus of human games, then uses KL-regularised PPO to turn the ``pooled BC'' policy into playable proxy bots.

Pooled BC learns the marginal demonstrated behaviour, conditioned on the observed history. 
This is a natural object to learn from unlabeled data, but it does not by itself give a diverse proxy suite. 
In a coordination game, a minority convention can have nonzero probability under the pooled BC policy, while KL-regularised self-play around that pooled reference still reconstructs the majority convention. 
This can happen even with a forward KL regulariser: the regulariser keeps the policy close to the reference at the action-distribution level, while the rollout reward selects one convention-level branch.

\begin{figure}[!t]
  \centering
  \includegraphics[width=0.92\linewidth]{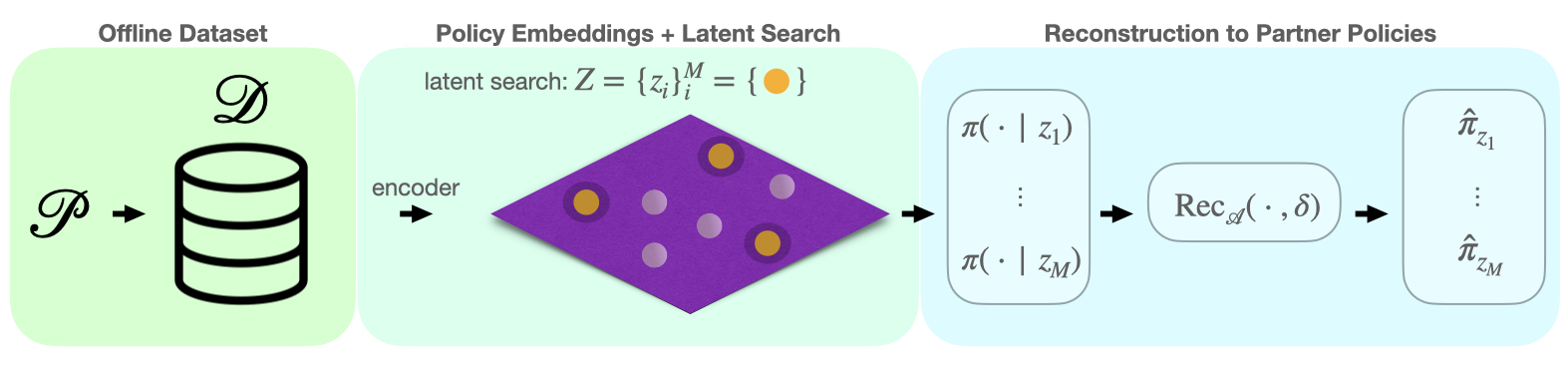}
  \caption{%
\textbf{Pipeline for same-data convention coverage.}
From an unlabeled dataset \(\mathcal D\), we learn convention latents, select a compact set of plausible but distinct references, and reconstruct each reference into a playable proxy using calibrated KL-regularised PPO. The resulting latent suite tests whether conclusions from BC-derived proxies remain stable under additional convention-like behaviours recovered from the same demonstrations.
}
  \label{fig:aht_hd_pipeline}
  \vspace{-5pt}
\end{figure}

We show this failure mode in two ways. First, in a signaling game, the pooled BC policy has support for both a majority and a minority convention, but
KL-regularised self-play around that pooled reference moves toward the majority
convention. Second, in Hanabi, the AH2AC2 BC-derived proxies are concentrated:
simple behavioural statistics of their rollouts place them in a narrow region of human play (Figure~\ref{fig:concentration}; Appendix~\ref{app:proxy-suite-diagnostics}).
Thus, support in a pooled policy is not the same as coverage by a finite reconstructed proxy suite.

If convention labels were available, one could train a proxy bot per convention.
In AHT-HD these labels are missing, so we recover convention-like structure
latently: we learn a masked latent model, select a small set of coherent but
mutually separated references, and reconstruct each reference into a playable
proxy with KL-regularised PPO. The reconstruction radius is chosen by an empirical
offline calibration rule, rather than by tuning on downstream evaluation.

We then use the resulting latent test proxies for evaluation. 
They are built from the same human demonstrations as the BC-derived proxies, but are selected to represent different coherent ways of playing. 
This gives a controlled test of the BC-derived suite: if an agent performs well against the BC proxies, does it also perform well against other plausible conventions recovered from the same data? 
In Hanabi, we find that the answer is not always yes. 
The BC-derived suite is useful but concentrated, and the relative ordering of agents changes when evaluation uses the latent suite.

Our contributions are:
\begin{itemize}
    \item We identify a coordination-specific proxy-concentration failure mode:
    BC-anchored KL-regularised reconstruction can produce a concentrated proxy
    suite even when the pooled policy assigns action-level support to multiple
    conventions. We demonstrate this mechanism analytically in a signaling game
    and empirically in Hanabi.

    \item We introduce a masked latent model for learning convention-like variation
    from unlabeled human-human demonstrations.

    \item We introduce a latent search procedure that selects a compact set of
    human-grounded, competent, mutually separated references from the learned latent space.
    
    \item We study KL-regularised PPO as a reconstruction operator. For the reference
    families tested here, offline reference-quality statistics provide a useful
    empirical guide for choosing the reconstruction radius, enabling held-out proxy
    construction without downstream tuning.

    \item We use the resulting latent proxy suite to audit AH2AC2-style evaluation.
    The BC-derived suite is concentrated, and detailed method orderings are not
    fully stable across proxy suites. The implementation extends AH2AC2, with code publicly available.\footnote{\url{https://github.com/bold-lab-ai/aht-hd}} Access to full-corpus benchmark artifacts remains restricted.
\end{itemize}
Overall, our results suggest that human-derived proxies do not automatically
guarantee convention coverage: proxy-based evaluations should report not only
how well agents perform, but also what diversity of proxy partners supports that
performance claim.

\section{Related Work}

\textbf{Ad-hoc teamwork, zero-shot coordination, and conventions.}
Ad-hoc teamwork studies coordination with previously unseen teammates, often through online
inference or adaptation to teammate behaviour~\citep{stone2010ad,barrett2011empirical,
barrett2012analysis,barrett2014communicating,ravula2019ad,mirsky2022survey}. Recent work studies offline variants~\citep{zhang2025ad}. Zero-shot coordination instead asks agents to
coordinate with novel partners without partner-specific adaptation at deployment. Other-Play shows
that self-play can settle on arbitrary conventions that fail with independently trained partners, and
uses known symmetries to avoid incompatible symmetry breaking~\citep{hu2020other}; K-level
reasoning, Off-Belief Learning, and related Hanabi methods similarly target robustness to novel
partners~\citep{cui2021k,hu2021off}. Other work studies convention-specific representations for
adaptation across partners and tasks~\citep{shih2021critical}. Our setting differs: we are given
unlabeled human-human demonstrations, without player or convention labels, and aim to recover
convention-like structure from this mixture.

\textbf{Human proxy benchmarks.}
Human evaluation is expensive and hard to reproduce, so proxy partners are important for scalable
human-AI coordination research. AH2AC2 introduces a Hanabi benchmark with human proxy agents
trained from a large-scale human gameplay dataset, providing cheap and reproducible evaluation
partners under limited human-data access~\citep{dizdarevic2025ad}. Recent benchmark analyses
also question whether existing coordination protocols isolate the intended coordination
difficulty~\citep{gessler2025overcookedv2}. We ask a complementary question: what conclusions can
a given proxy suite support? A BC-derived proxy suite is a natural way to build reproducible partners
from unlabeled data, but being human-derived does not by itself imply convention coverage.

\textbf{Diverse partners and latent strategy spaces.}
Several methods improve zero-shot or human-AI coordination by constructing diverse partner
populations or responses~\citep{strouse2021collaborating,lupu2021trajectory,zhao2023maximum,
sarkar2023diverse,cui2023adversarial,rahman2024minimum}. Generative partner models such as
GAMMA and GOAT learn latent spaces of partner behaviour and use them to sample or search for
training partners~\citep{liang2024learning,chaudhary2025improving}. These works establish that
diversity and convention mismatch matter. Our use of diversity is different: we search within a
human-data latent space for a compact set of coherent but separated references, reconstruct them
into playable proxies, and use them to audit evaluation sensitivity rather than to generate arbitrary
training partners or adversarial curricula.

Deployment-time partner inference is complementary: TALENTS dynamically reweights strategy experts from partner evidence \citep{li2025modeling}; MeLIBA models persistent character and time-varying mental state \citep{zintgraf2021deep}; and PACE updates peer context through exploration \citep{ma2024fast}. Our pipeline constructs fixed evaluation partners from offline logs.

\textbf{KL regularisation, mode concentration, and reconstruction.}
KL regularisation around imitation-learned policies can produce stronger agents while retaining
human-like behaviour~\citep{jacob2022modeling,hu2022human}. Recent work shows that the usual
intuition that forward KL is mass-covering and reverse KL is mode-seeking does not directly transfer
to RL objectives: mode coverage can depend on reward scale, reference probabilities, and
regularisation strength~\citep{gx2025kl}. Our focus is the coordination-specific consequence:
even if a pooled human prior gives action-level support to several conventions, KL-regularised
self-play can still select one convention-level branch.

\section{Setting: Unlabeled Demonstrations and Pooled Proxy Suites}
\label{sec:aht-hd}

\subsection{Cooperative partially observed games}

We model the task as a finite-horizon cooperative Dec-POMDP \citep{oliehoek2007dec} with shared reward. 
Each player acts from its local action-observation history, and a joint policy 
\(\pi\) induces expected return \(J(\pi)\). 
Here \(h_t^i\) is player position (seat) \(i\)'s local action--observation history, \(\pi^i(a_t^i\mid h_t^i)\) its local policy, and \(\pi=(\pi^1,\ldots,\pi^N)\) the joint policy. An episode is one complete game, with one local trajectory per seat. Below, \(K\) is the number of recorded games and \(H\) the maximum horizon. Full notation is given in Appendix~\ref{app:setting-details}.

\subsection{Unlabeled human demonstrations}

The learner receives an offline dataset
\begin{equation}
\mathcal D=\{\tau^{(k)}\}_{k=1}^K,
\qquad
\tau^{(k)}=(o^{(k)}_{1:\ell_k},a^{(k)}_{1:\ell_k}),
\qquad
\ell_k \le H,
\end{equation}
of human-human trajectories. The dataset does not identify which player, group, or convention produced each trajectory. Thus, the data form an unlabeled mixture of human behaviour.

We use \emph{convention} operationally: a convention is a reusable pattern of play that coordinates well when used by the whole team, but can fail otherwise.

The learner may use the demonstrations and the simulator during training. It does not get partner-specific interaction with the deployed human before evaluation.

\subsection{Pooled BC and BC-derived proxy suites}

A natural construction for proxy evaluation is to train behavioural cloning on the full dataset: $\pi_{\mathrm{BC}}
=
\arg\min_{\pi}
\;
\mathbb E_{(h,a)\sim\mathcal D}
[-\log \pi(a\mid h)].$
Because the demonstrations are unlabeled, this pooled BC policy estimates the dataset action distribution conditioned on the observed history.

To obtain playable proxy partners, one can run KL-regularised PPO around this pooled BC reference. 
A BC-derived proxy suite is then a finite set of independently reconstructed policies,
\begin{equation}
\mathcal P_{\mathrm{BC}}
=
\{p_1,\ldots,p_M\},
\qquad
p_m \leftarrow \textsc{KL-PPO}(\pi_{\mathrm{BC}};\xi_m),
\end{equation}
where \(\xi_m\) denotes the random seed or independent reconstruction run.

This construction is useful and natural. However, a potential issue is that several reconstructions around the same pooled reference need not cover several conventions. Since every proxy is regularised toward the same policy, independent runs can recover the same high-density branch of play. We call such a suite concentrated when its members occupy a narrow region of
behaviour space, behaving like nearby variants of one another rather than
spanning distinct ways of coordinating.

\subsection{Pooled reconstruction can concentrate a proxy suite}

A signaling game illustrates why repeated reconstruction around one pooled BC reference need
not recover convention diversity. Nature draws \(s\in\{0,1\}\); a sender observes \(s\), sends
\(m\in\{0,1\}\), and a receiver observes \(m\) and guesses \(a\). Both players receive reward
\(1[a=s]\). There are two optimal conventions: identity, \(m=s,a=m\), and flip,
\(m=1-s,a=1-m\).

Suppose the offline data mix these conventions, with weight \(p>1/2\) on identity. Pooled BC
therefore gives nonzero support to the minority flip convention whenever \(p<1\). Let \(t\in[0,1]\)
denote the weight placed on identity in the symmetric convention-mixture family, so \(t=1\) is pure identity, \(t=0\) is pure flip, and \(t=p\) is
the pooled BC reference. Appendix~\ref{app:toy-signaling} shows that the global maximiser of the unrestricted four-parameter KL-regularised self-play objective lies in this family, so the 1D analysis below is without loss of
generality. Let \(t_\lambda^\star\) denote that maximiser.

\begin{proposition}
Within the symmetric convention-mixture family, for any \(p\in(1/2,1)\) and any \(\lambda>0\), every maximiser satisfies
\begin{equation}
t_\lambda^\star > p > 1/2.
\end{equation}
Thus, in this family, reconstruction moves farther toward the majority convention than the pooled BC reference itself.
\end{proposition}

Figure~\ref{fig:concentration} (right) visualises this effect: points above the diagonal \(t=p\) indicate movement toward the majority convention. The toy shows that action-level support under a pooled policy is not the same as coverage by a reconstructed proxy family; to obtain convention coverage, we need varied
convention references before reconstruction.

Appendix~\ref{app:noise-extension} extends this mechanism to symmetric binary corruption and establishes its non-identifiability boundary; this is not a general denoising guarantee.

\newlength{\panelheight}
\setlength{\panelheight}{0.22\textheight}

\begin{figure*}[t]
  \centering
  \begin{minipage}[t]{0.49\textwidth}
    \centering
    \includegraphics[
      width=\linewidth,height=\panelheight,keepaspectratio
    ]{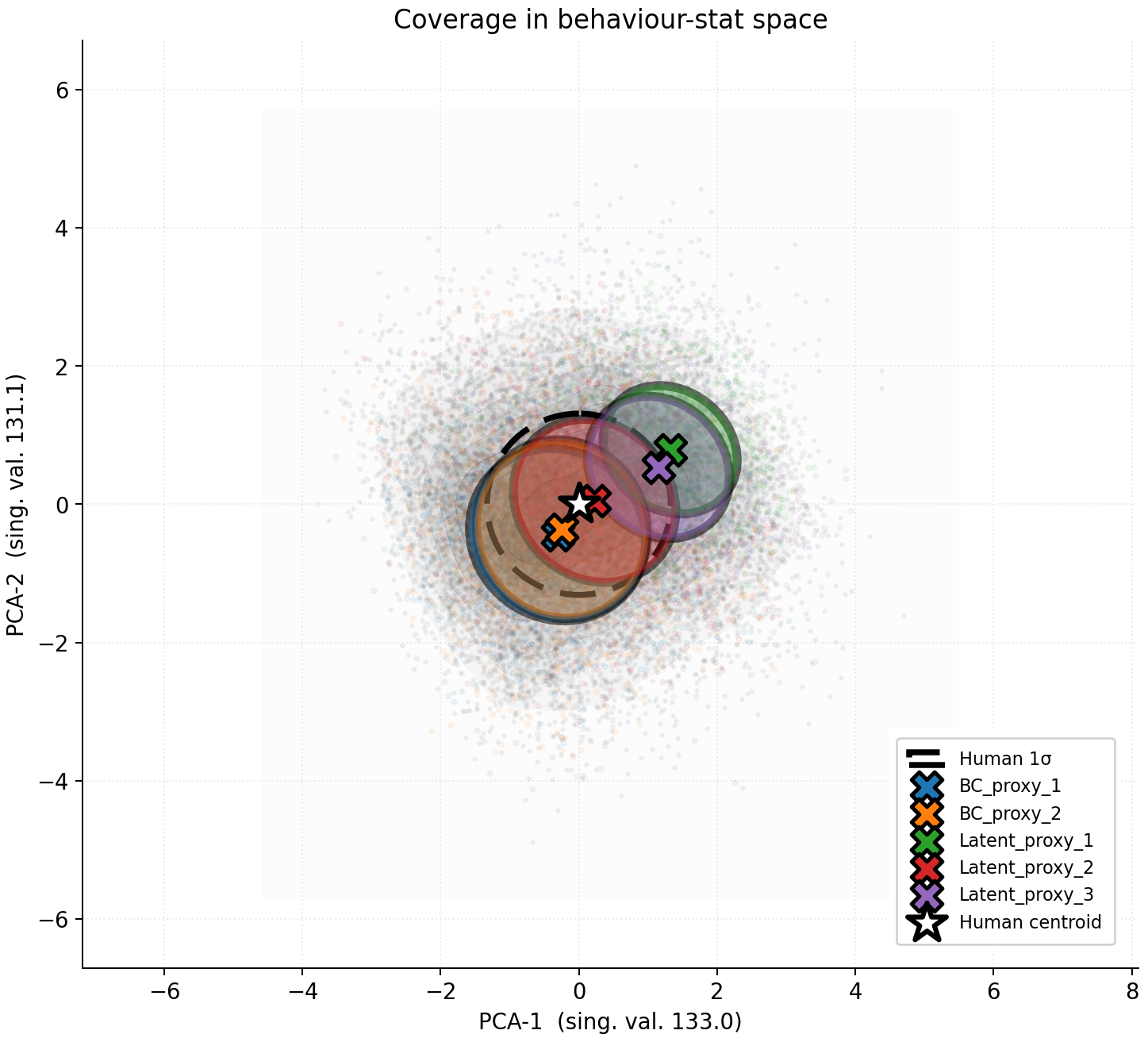}
  \end{minipage}\hfill
  \begin{minipage}[t]{0.49\textwidth}
    \centering
    \includegraphics[
      width=\linewidth,height=\panelheight,keepaspectratio
    ]{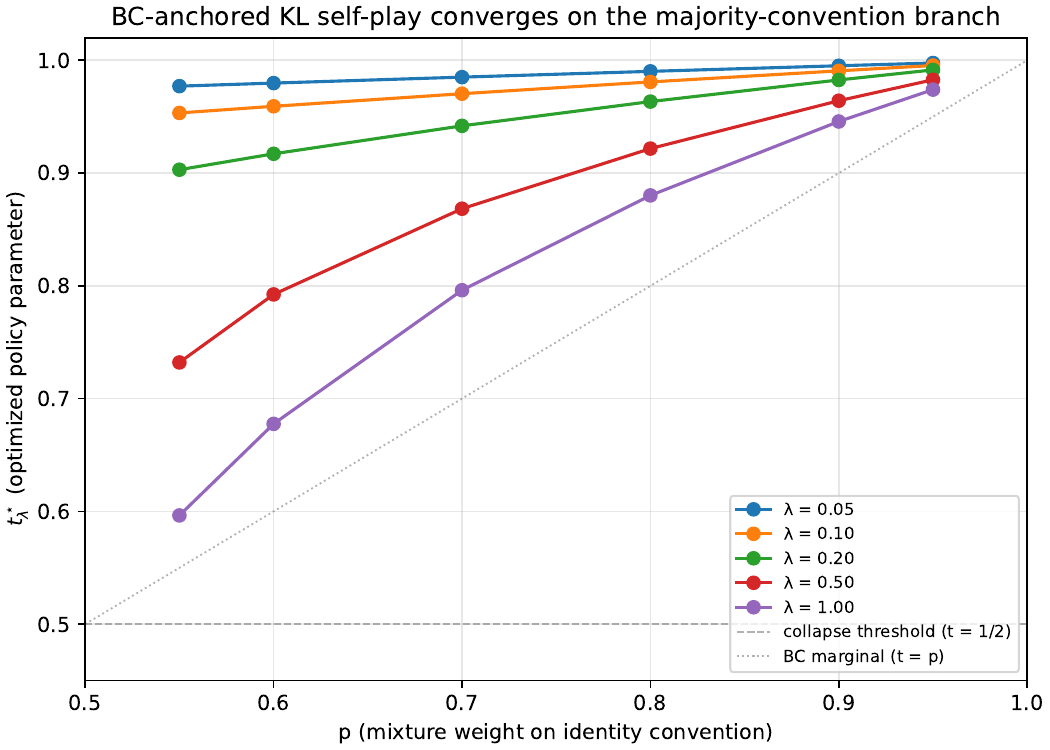}
  \end{minipage}
  \caption{
    \textbf{Pooled reconstruction can concentrate a proxy suite.}
    \textbf{Left}: In Hanabi, BC-derived proxies form a narrow cluster in behaviour space, while latent-derived proxies cover additional regions of human play. Ellipses show one-standard-deviation proxy regions; Appendix~\ref{app:proxy-suite-diagnostics} gives the behaviour space construction and density tests.
    \textbf{Right}: In the signaling game, KL-regularised reconstruction moves the pooled BC reference \(t=p\) toward the majority convention.
  }
  \label{fig:concentration}
  \vspace{-0pt}
\end{figure*}

\section{Method}

We construct a finite set of playable proxy partners in three stages
(Figure~\ref{fig:aht_hd_pipeline}): masked latent modelling, finite latent selection,
and KL-regularised reconstruction. The first stage learns reusable structure
from unlabeled demonstrations; the second selects coherent but cross-play-separated
references; the third turns those references into robust rollout policies while
controlling their distance from the reference.

\subsection{Latent Modeling and Search}\label{sec:latent-modeling}

\textbf{Latent-variable model.}
We learn a latent-variable model of local human behaviour from \(\mathcal D\). For episode \(\tau\) and seat \(i\), the encoder summarizes the seat-observation sequence \(o_{1:\ell}^i\) as one latent,
\begin{equation}
z^i\sim q_\phi(z\mid o_{1:\ell}^i),\qquad
p_\phi(a_{1:\ell}^i\mid h_{1:\ell}^i,z^i)=\prod_{t=1}^{\ell}p_\phi(a_t^i\mid h_t^i,z^i).
\end{equation}
Actions are decoder targets, not encoder inputs. The autoregressive LSTM remains history-dependent for fixed \(z^i\); the restriction is that the latent convention component is fixed within the seat episode.
In symmetric cooperative tasks, a single latent can parameterise behaviour across seats; in asymmetric tasks, the same construction can be extended by conditioning on seat identity. We train the model by maximising the standard variational evidence lower bound (ELBO) \citep{kingma2013auto}. Training details are in Appendix~\ref{app:hyperparameters}.

\textbf{Masked encoder regularisation.}
Our aim is not merely to reconstruct individual trajectories, but to learn latents that capture reusable conventions. For a joint trajectory \(\tau=(o_{1:\ell},a_{1:\ell})\), define a corrupted encoder input
\begin{equation}
\tilde o_t^i=C_o(o_t^i;\omega_t),
\end{equation}
where the mask variables \(\omega_{1:\ell}\) are sampled independently across timesteps and \(C_o\) applies block dropout over observation features \citep{ghiasi2018dropblock}. The encoder infers
\begin{equation}
z^i\sim q_\phi(z\mid \tilde o_{1:\ell}^i),
\end{equation}
while the decoder predicts the original uncorrupted actions from uncorrupted local histories. Because the input corruption varies across timesteps and the KL term penalises overly informative posteriors, trajectory-specific cues become less useful. This biases the latent toward information that remains predictive under corruption and is more likely to transfer across episodes. Section~\ref{sec:experiments} tests this directly using cross-episode transfer at matched information budget.

\textbf{Finite convention selection.}
The latent model defines a continuous space, but a proxy suite must be finite and reusable. We initialise \(Z\in\mathbb R^{M\times d}\) and refine it using evolutionary strategies \citep{rechenberg1978evolutionsstrategien,beyer1995toward}. The set-level objective is
\begin{equation}
\mathcal J(Z)
=
\mathrm{SP}(Z)
-
\lambda_{\mathrm{xp}}\mathrm{XP}(Z),
\end{equation}
Here \(\mathrm{SP}(Z)\) aggregates decoded-policy self-play returns and \(\mathrm{XP}(Z)\) aggregates pairwise cross-play returns. Search uses neither the behaviour statistics nor downstream coverage or rankings. Self-play is the return obtained when copies of the same decoded policy play together; cross-play is the return obtained when different decoded policies play together. Maximising self-play filters for coherent playable conventions, while penalising cross-play selects conventions that are mutually distinct. Appendix~\ref{app:hyperparameters} gives the aggregation operators and search details.

Appendix~\ref{app:latent-search-diagnostics} compares SP--XP search with
continuous sampling and k-means selection. K-means better recovers modal regions
of the encoded human distribution, while SP--XP search selects more competent
and mutually incompatible references; their union improves coverage over either set alone. We therefore interpret the selected latents
as a compact probe of convention-like variation, not as an estimate of
convention frequencies.

\subsection{Policy Reconstruction}\label{sec:inverse-reconstruction}

Given a reference policy intended to represent a convention, we want a playable proxy that works under rollout while remaining close to that reference. We reconstruct references using PPO \citep{schulman2017proximal} with KL regularisation.

\textbf{Requested and achieved KL.}
Given reference \(\pi_{\mathrm{ref}}\), reconstruction \(\mathrm{Rec}(\pi_{\mathrm{ref}},\delta_{\mathrm{tgt}})\) maximises return while controlling forward KL from the reference on rollout histories, with both policies renormalised over legal actions. A dual controller adjusts the KL penalty towards the requested target \(\delta_{\mathrm{tgt}}\); achieved rollout KL may differ from that target. Appendix~\ref{appendix:kl-regularised-rl} gives the objective and controller updates.

\textbf{Measuring reference quality.}
For pooled BC references, reference quality can be measured by held-out action
prediction on data from the same mixture. For synthetic single-generator
regimes, where the generating policy is known, it can be measured directly by
\(\mathrm{KL}(\pi_{\mathrm{gen}}\Vert \pi_{\mathrm{ref}})\). For latent
references from a heterogeneous human mixture, held-out prediction against the
full mixture is not the right target: a selected latent is intended to represent
one convention-like mode, not the pooled distribution. We therefore use
self-play return as an offline reference-quality statistic. The assumption is
that, for a fixed intended convention, better decoded references induce
occupancy measures closer to that convention and therefore achieve self-play
returns closer to its self-play return.

\textbf{Empirical calibration.}
For calibration references \(r\) trained with varying demonstration support, we sweep requested targets \(d\in\mathcal G\) and define
\begin{equation}
\delta^*(r)=\arg\min_{d\in\mathcal G}L_r\!\left(\mathrm{Rec}(\pi_{\mathrm{ref},r},d)\right).
\end{equation}
The external fidelity loss \(L_r\) is held-out cross-entropy for distribution-matched human BC, or direct generator discrepancy in synthetic single-generator experiments. We fit a monotone map \(m\) from reference quality to this selected target. For BC references, quality can be held-out non-noop accuracy; for latent references we use \(x_{\mathrm{sp}}=\mathrm{SP}(\pi_{\mathrm{ref}})/\mathrm{SP}_{\mathrm{norm}}\), with fixed domain-specific normalization. We measure the reference's quality and request \(m(x_{\mathrm{sp}})\); no ideal quality value is separately chosen. Self-play is an empirical heuristic when the intended convention generator is unobserved. Appendix~\ref{app:reconstruction-geometry} gives the sweeps and assumptions.

The map is domain- and reference-family-specific, not a general KL-to-human-likeness law. ``Offline'' means no new target-human interaction or downstream evaluation tuning; simulator rollouts are required.

\section{Experiments}\label{sec:experiments}

The experiments answer two questions. First, can we recover convention-like structure from unlabeled human demonstrations and reconstruct it into playable proxies? Second, if we build a more varied proxy suite from the same human data, do methods that look strong against the BC-derived proxies still look strong?

We evaluate in Hanabi~\citep{bard2020hanabi}, using the AH2AC2
human-gameplay corpus and proxy-evaluation protocol~\citep{dizdarevic2025ad}.
Hanabi is a natural AHT-HD domain: successful play depends on implicit
conventions under partial observability, and it has served as the primary testbed
for several works in cooperative AI and zero-shot coordination~\citep{hu2020other,
hu2021off, cui2021k, cui2023adversarial, muglich2022equivariant,
muglich2022generalized}. It is also unusually well suited to our audit, which
requires both a human-play corpus large enough to fit a non-degenerate pooled BC
reference and recover reusable latent structure, and an existing human-derived
proxy benchmark whose coverage can be tested. The AH2AC2 authors provided access
to the underlying private corpus, allowing us to use the same data source for
benchmark-compliant evaluation under AH2AC2 constraints and for methodological
analysis of latent structure and KL-regularised PPO reconstruction.

We use Hanabi/AH2AC2 as a benchmark audit rather than as a cross-domain
prevalence claim. The mechanism motivating the audit is general: as Section~\ref{sec:aht-hd} shows in a signaling game, a pooled BC policy can assign action-level support to multiple conventions while KL-regularised self-play still reconstructs a majority convention branch. Hanabi/AH2AC2 is the setting in which this issue can be tested end-to-end with real human demonstrations, held-out reconstructed proxies, and an established proxy-evaluation protocol. The broader claim is therefore not that the same rank changes must occur in every cooperative domain, but that proxy-suite coverage is an empirical property of the constructed evaluation suite. Appendix~\ref{app:proxy-suite-diagnostics} audits proxy coverage, Appendix~\ref{app:suite-dependence}
controls for proxy competence, Appendix~\ref{app:latent-search-diagnostics} studies latent search alternatives, Appendix~\ref{app:reconstruction-geometry} studies KL-calibration geometry, and Appendix~\ref{app:hyperparameters} gives provenance and compute details. The supplementary
material documents the training, reconstruction, and evaluation scripts and the restrictions on full-corpus benchmark artifacts.

\textbf{Recoverable and reusable latent structure.}
We first test whether the demonstrations contain recoverable behavioural heterogeneity. We compare pooled BC, which predicts actions from local history alone, to latent-conditioned decoding, which infers one latent \(z\) per trajectory and predicts actions from \((h_t,z)\). Figure~\ref{fig:main_results_pair} (left) shows that latent-conditioned decoding improves held-out non-noop action prediction at every dataset size, indicating that the human demonstrations contain structure not captured by a single pooled policy.

We then test whether the latent stores reusable structure rather than episode-specific details. Table~\ref{tab:cross_episode_transfer} reports cross-episode transfer at a matched latent KL budget. The unregularised VAE achieves lower self-reconstruction error, but degrades sharply when a latent inferred from one episode is reused to decode nearby held-out seat trajectories in latent space. The self-to-transfer gap is transfer NLL minus same-episode NLL; Appendix~\ref{app:hyperparameters} specifies the transfer protocol. The masked VAE sacrifices self-reconstruction but improves transfer and reduces the self-to-transfer gap, supporting the intended role of masking: biasing the latent away from brittle trajectory-specific cues and toward information reusable across demonstrations.

\textbf{Calibrating KL-regularised reconstruction.}
We next characterise the reconstruction operator from Section~\ref{sec:inverse-reconstruction}. For each reference policy \(\pi_{\mathrm{ref}}\), we reconstruct policies across target KL budgets and report the achieved KL \(\widehat\delta=\mathbb E[\mathrm{KL}(\pi_{\mathrm{ref}}\Vert\pi)]\) on on-policy rollouts. Reconstruction quality is measured using the observable target appropriate to each regime: held-out action prediction for distribution-matched BC references, direct generator KL for synthetic single-generator references, and self-play fidelity for convention-specific latent references.

In Hanabi, we consider heterogeneous human data and synthetic single-generator references, including one Off-Belief Learning policy~\citep{hu2021off} and two Other-Play policies~\citep{hu2020other}. Across these regimes, reconstruction loss as a function of achieved KL radius has a single optimum or shallow near-optimal plateau (Appendix~\ref{app:reconstruction-geometry}). Figure~\ref{fig:main_results_pair} (right) shows that the calibration-selected target \(\delta^\star\) varies monotonically with self-play fidelity \(x_{\mathrm{sp}}\); Appendix~\ref{app:reconstruction-geometry} gives the corresponding relationship with held-out accuracy \(x_{\mathrm{acc}}\) and the same qualitative geometry in an iterated two-lever game. These results support using a fitted calibration map \(\delta_{\mathrm{tgt}}=m(x)\) for the proxy reconstructions below.

\paragraph{Constructing the latent evaluation suite.}
We construct the latent evaluation suite \(P^{\mathrm{eval}}_{\mathrm{latent}}\)
by running the set-level latent search directly with suite size \(M=3\),
obtaining \(Z^{\mathrm{eval}}=\{z_1,z_2,z_3\}\). Each selected latent is
decoded into a reference \(\pi^j_{\mathrm{ref}}\) and reconstructed into a
playable proxy using the calibrated rule
\begin{equation}
\hat{\pi}^j
=
\mathrm{Rec}(\pi^j_{\mathrm{ref}},\delta_{\mathrm{tgt},j}),
\qquad
\delta_{\mathrm{tgt},j}=m(x_{\mathrm{sp}}(\pi^j_{\mathrm{ref}})).
\end{equation}

We deliberately keep this suite small. The AH2AC2-style BC evaluation family
contains two held-out proxies, so \(M=3\) gives a comparable-scale convention
probe rather than an estimate of the full human convention distribution. Here,
\(M\) sets probe resolution and \(\lambda_{\mathrm{xp}}\) sets separation pressure;
neither is tuned to maximise Table~\ref{tab:crossplay_main} rank changes or the
coverage diagnostic. The claim is therefore intentionally minimal: a fixed
three-proxy probe constructed from the same human corpus is already
enough to reveal coverage gaps and suite-dependent conclusions.

No selected latent is dropped, replaced, or selected from a larger reconstructed
pool. The BC and latent proxy families are held-out evaluation partners,
analogous to AH2AC2 test proxies. Throughout Table~\ref{tab:crossplay_main}, ``benchmark-compliant'' refers to the evaluated methods, which train only on the benchmark-permissible 2k human games. Appendix~\ref{app:hyperparameters} gives the full provenance of each proxy and training partner population.

\textbf{Auditing proxy-suite sensitivity.}
We now ask whether conclusions from the BC-derived proxy suite are stable under additional convention variation. 
Appendix~\ref{app:proxy-suite-diagnostics} audits what the proxy suites cover.
Here we report the pre-specified behaviour-statistic audit, which directly
measures interpretable rollout behaviour; the appendix also gives H-Group
positional checks and the complementary learned-VAE-space diagnostic. In
behaviour-statistic space, the latent mixture covers the human cloud better than
the BC mixture under reverse KL (3.21 versus 4.13), and the combined BC+latent
mixture improves further to 2.88. The gain is concentrated where BC is weakest:
among the 10\% of human points with lowest BC-mixture density, the latent mixture
assigns higher density to 87.2\%. Thus the latent suite is not merely lower in
cross-play; it adds coverage in human-supported regions under-covered by the
BC-derived suite.

All best-response (BR) agents use the same PPO training protocol and differ only in the partner distribution used during training: BC partners, decoded latent partners, or calibrated reconstructed partners. BR-Reconstruct uses \(x_{\mathrm{acc}}\) for BC references and \(x_{\mathrm{sp}}\) for latent references; in benchmark-compliant settings, calibration functions and reconstruction radii are identified using only permitted training data.

Table~\ref{tab:crossplay_main} reports the main evaluation results. 
The lower rows show the two suites agree on broad performance tiers, but some method-level conclusions are suite-dependent: for instance, BR-BC-Reconstruct + OBL has common-game point rank 9 (95\% rank interval [5,9]) on BC and 11 ([11,11]) on latent. Its reversals against the continuous-latent NZM and ZM baselines are supported by paired bootstrap analysis and repeat under the second construction (Appendix~\ref{app:suite-dependence}).  We treat these exact ranks as
descriptive within each held-out proxy family; the inferential claim is the
suite-dependence interaction tested in Appendix~\ref{app:suite-dependence}, not
a suite-independent certification of a single best method.

\begin{table}[t]
\centering
\small
\setlength{\tabcolsep}{4pt}
\renewcommand{\arraystretch}{0.94}
\begin{tabular}{lcc}
\toprule
Method & Latent proxies (3) & BC proxies (2) \\
\midrule
Avg. SP of proxies & 21.24 $\pm$ 0.03 & 23.82 $\pm$ 0.03 \\
Avg. XP of proxies & 11.93 $\pm$ 0.13 & 23.78 $\pm$ 0.05 \\
SP--XP gap          & 9.31              & 0.04 \\
\midrule
\multicolumn{3}{c}{\textit{Benchmark-compliant methods (trained using 2k human games)}} \\
\midrule
BR-Latent-Reconstruct + OBL & 19.819 $\pm$ 0.051 & 21.270 $\pm$ 0.090 \\
BR-BC-Reconstruct & 19.072 $\pm$ 0.069 & 22.363 $\pm$ 0.060 \\
OBL (Level 4) & 18.772 $\pm$ 0.095 & 19.939 $\pm$ 0.161 \\
BR-Latent-Reconstruct & 18.596 $\pm$ 0.064 & 20.420 $\pm$ 0.094 \\
BR-BC + OBL & 18.459 $\pm$ 0.060 & 20.704 $\pm$ 0.085 \\
BR-Latent + OBL & 18.195 $\pm$ 0.053 & 19.957 $\pm$ 0.071 \\
BR-Latent & 17.642 $\pm$ 0.052 & 19.912 $\pm$ 0.065 \\
BR-BC & 17.270 $\pm$ 0.049 & 19.953 $\pm$ 0.063 \\
BR-CtsSampledLatent (NZM) & 16.739 $\pm$ 0.050 & 19.056 $\pm$ 0.060 \\
BR-CtsSampledLatent (ZM) & 16.565 $\pm$ 0.053 & 18.761 $\pm$ 0.062 \\
BR-BC-Reconstruct + OBL & 16.053 $\pm$ 0.121 & 19.895 $\pm$ 0.156 \\
IPPO & 5.565 $\pm$ 0.148 & 8.447 $\pm$ 0.239 \\
Other-Play & 4.466 $\pm$ 0.140 & 9.890 $\pm$ 0.246 \\
\midrule
\end{tabular}
\caption{
\textbf{Proxy-suite concentration and evaluation sensitivity.}
Top rows compare the held-out proxy families: BC proxies have XP nearly equal to SP, while latent
proxies have a larger SP--XP gap. Lower rows report mean returns of
benchmark-compliant agents against both families over 1,024 common games; uncertainties are standard errors over per-game suite means for fixed checkpoints. BR denotes best response; CtsSampledLatent uses continuously sampled latent partners, centred at the posterior mean (NZM) or zero (ZM). Appendix~\ref{app:suite-dependence} gives the
self-play-matched inferential test for family-specific evaluation effects.
}
\label{tab:crossplay_main}
\vspace{-8pt}
\end{table}

A potential confound is that the latent proxies have lower self-play than the BC proxies. Appendix~\ref{app:suite-dependence} therefore also uses an earlier BC checkpoint targeted to comparable self-play. Let \(R_{XY}\) denote return for training family \(X\) and evaluation family \(Y\), with \(B,L\) denoting BC and latent. Define
\begin{equation}
d_B=R_{BB}-R_{BL},\quad d_L=R_{LB}-R_{LL},\quad
E=(d_B+d_L)/2,\quad I=d_B-d_L.
\end{equation}
\(E\) measures conditional suite easiness; \(I\) measures training-family compatibility. Self-play matching does not eliminate suite easiness. Across five matched comparisons, \(I=0.392\)--\(2.019\), and every paired two-sided test remains significant after Holm correction. Results also hold with the original BC checkpoints. All intervals resample whole games and condition on fixed training checkpoints.

\paragraph{Independent construction and human grounding.}
We independently retrained the masked encoder, reran the latent search, reconstructed the references, and constructed a new BC control targeted to the latent suite's average self-play. All 15 fixed methods were evaluated on 1,024 fresh common games per proxy. All five compatibility interactions were positive and four were Holm-significant. The suite-by-method contrasts repeated, while broad performance tiers remained similar (Appendix~\ref{app:suite-dependence}). This is one independent encoder/search replication, reusing the human source and PPO reconstruction seed, rather than an estimate of construction variance.

\begin{table}[t]
\centering\small
\begin{tabular}{lrrrr}
\toprule
Construction & BC KL & Latent KL & Union KL & Tail rescue \\
\midrule
Original & 4.13 & 3.21 & 2.88 & 87.2\% \\
Second & 3.994 & 2.417 & 2.132 & 95.5\% \\
\bottomrule
\end{tabular}
\caption{Human-to-suite reverse KL in the fixed 19-D behaviour space (lower is better), and fraction of BC's lowest-density human decile assigned higher density by latent proxies.}
\label{tab:coverage_replication}
\end{table}
The union's coverage improvement over BC is supported by a whole-game bootstrap interval excluding zero. On a disjoint human audit set, the decoded proxies remain supported by human behavioural density. Nevertheless, BC predicts held-out human actions better than the fixed latent proxy mixture. The earlier latent-reconstruction test instead infers a code from each target trajectory. Selected codes are globally unusual under posterior geometry; human grounding concerns decoded behaviour, competence and complementary coverage (Appendix~\ref{app:rebuttal-audits}).

Full-dimensional MMD shows greater within-latent heterogeneity in behaviour space and under both the original and independently fitted VAEs. Human proximity is representation-dependent: original-suite MMD favours BC in both spaces; the second suite favours latent in behaviour space and BC under both VAEs. MMD establishes symmetric discrepancy; directional coverage is assessed separately in Table~\ref{tab:coverage_replication} (Appendix~\ref{app:rebuttal-audits}). We did not test whether latent-suite scores better predict human-agent coordination.

Finally, several secondary observations clarify the pattern in Table~\ref{tab:crossplay_main}. Synthetic Off-Belief Learning rollouts, which are permitted by the benchmark, improve several latent-based methods, suggesting that structured zero-shot priors can complement latent proxy training. The effect is asymmetric within the BR family: BR-BC-Reconstruct + OBL drops on the latent suite relative to BR-BC-Reconstruct, while BR-Latent-Reconstruct + OBL gains. BR-Latent also substantially outperforms continuous Gaussian latent-sampling baselines~\citep{liang2024learning}, which often produce low-competence or incoherent partners in this limited-data regime (Appendix~\ref{app:latent-search-diagnostics}).

\section{Conclusion and Future Work}

We studied proxy-based evaluation for ad-hoc teamwork from human demonstrations. Although pooled
BC is a natural marginal estimator for unlabeled data, reconstructing several proxies around one
pooled reference can yield a concentrated suite: in a signaling game and Hanabi, KL-regularised self-play sharpens the majority convention. We introduced a complementary pipeline that learns latents from unlabeled demonstrations, selects latent references with high self-play and lower
cross-play, and reconstructs each reference with PPO+KL using an offline-calibrated reference-KL
radius.

Our benchmark message is deliberately scoped. The latent suite is not claimed to
be the uniquely correct benchmark, an estimate of human convention frequencies,
or a substitute for human evaluation. It is a falsificatory probe: if rankings
change under a small, human-grounded perturbation of the proxy family, then a
concentrated BC-derived suite does not by itself support broad claims of
robustness to heterogeneous human partners. The cross-domain message is not that
every cooperative benchmark will exhibit the same rank changes, but that repeated
KL-regularised reconstruction from one pooled human marginal does not certify
convention coverage. Coverage and suite sensitivity are empirical properties of
the proxy suite being used, and should be measured rather than assumed.

Several limitations remain: different proxy suites answer different deployment questions; our
calibration results are empirical and specific to the PPO+KL settings studied here; latent modes may
merge distinct conventions or miss rare behaviours; one episode-level latent does not capture all within-game strategy changes; Hanabi is the only end-to-end human-demonstration evaluation; and proxy analyses still require direct human validation. Future work should study richer mode discovery, further independently constructed
coverage probes, and which proxy families best predict deployment performance under different
human coordination settings.

Proxy-based evaluation can overstate progress if synthetic partners omit relevant human behaviours. Reporting coverage and suite sensitivity helps expose this risk, while direct human validation remains necessary before drawing deployment conclusions.

\newpage

% \section{Broader Impact}

% We have developed a pipeline for modeling heterogeneous, cooperative behaviour from limited demonstrations drawn from a target population. No technology is safe from being used for malicious purposes, which
% equally applies to our research. However, fully-cooperative settings target benevolent applications.

\begin{ack}
Darius Muglich was supported by Toshiba Research, as well as the EPSRC Centre for Doctoral Training in Autonomous and Intelligent Machines and Systems (EP/S024050/1). He thanks the Center for Human-Compatible Artificial Intelligence (CHAI) at the University of California, Berkeley for hosting his visit. Jakob Foerster was partially funded by UK Research and Innovation (UKRI; grant EP/Y028481/1) and was also supported by the JPMC Research Award and the Amazon Research Award. We acknowledge UKRI and EPSRC support for the British Open-ended Learning and Discovery Lab (BOLD).
\end{ack}

\bibliographystyle{plainnat}
\bibliography{the_bib}

\appendix

\section{Proxy-Suite Diagnostics and Behavioural Coverage}
\label{app:proxy-suite-diagnostics}

This appendix documents the two proxy families used in our cross-play evaluation and audits what
they cover. We first distinguish BC-derived proxies, which are marginal-family proxies obtained by
reconstructing around pooled BC, from latent-derived proxies, which are a constrained
convention-diversity probe constructed from the same offline source data. We then provide two
behavioural diagnostics. The H-Group audit checks whether the reconstructed latent proxies exhibit
externally recognisable positional signatures of a human-written Hanabi convention system. The
behaviour-statistic audit embeds human and proxy rollouts in an interpretable action-statistic space
to test concentration and coverage.

The appendix is deliberately scoped. We do not argue that the latent-derived family is the uniquely
correct evaluation suite, an estimate of human convention frequencies, or a substitute for human
evaluation. From unlabeled trajectories alone, we cannot certify that a latent variable is a convention
label in the strong sense of common knowledge, shared intent, or a named human system. The claim
is operational: the latent pipeline recovers convention-like behavioural modes that are grounded in
human data, coherent enough to play with themselves, separated under cross-play, reconstructable
into executable proxy partners, and behaviourally auditable along interpretable axes.

\subsection{BC-derived proxies as marginal-family proxies}
\label{app:bc-proxies-as-marginal}

BC-derived proxies are intended to approximate the \emph{marginal} behaviour of the human population underlying the offline dataset. Each proxy is obtained by training a behavioural cloning (BC) policy on offline human data, with diversity arising only from stochasticity in optimisation and hyperparameter variation. Our construction mirrors the proxy-generation procedure in \citet{dizdarevic2025ad}.

The BC policy is an LSTM actor--critic trained to minimise action cross-entropy on the offline human dataset. The architecture, observation preprocessing, legal-action masking, and optimisation setup match those used for BC baselines elsewhere in the paper (Appendix~\ref{app:hyperparameters}), ensuring comparability across methods.

We therefore treat the BC-derived proxies as valid and informative marginal-family proxies, not as a flawed baseline. The limitation is narrower: because no attempt is made to explicitly enforce diversity or incompatibility between BC proxies, they typically exhibit high cross-play and cluster closely in latent space (Table~\ref{tab:crossplay_main}, Figure~\ref{fig:concentration}), reflecting concentration around a shared marginal estimator of population behaviour.

\subsection{Latent-derived proxies as a constrained convention-diversity probe}
\label{app:latent-proxies-as-probe}

The latent-derived family should be read as a constrained convention-diversity probe: it is designed to expose variation along plausible convention axes recovered from the same offline data source, not to replace the marginal proxy family as the authoritative benchmark. The family is constrained in three ways. First, candidate latents are obtained from a learned latent-variable model trained on offline demonstrations. Second, set-level search selects latents that are individually competent in self-play and mutually distinct under cross-play. Third, decoded references are reconstructed into executable proxies using the same KL-regularised reconstruction machinery studied in the main paper.

This construction deliberately targets a different evaluation object from pooled BC. BC estimates the marginal human mixture; the latent-derived probe stresses whether conclusions are robust to convention-level variation latent in the same source data. This distinction is central: the latent-derived family is not claimed to be unbiased, exhaustive, or uniquely correct.

\subsection{Self-play versus diversity}
\label{app:self-play-versus-diversity}

The latent-based proxy suite is produced by an explicit \emph{diversity} search over a \emph{set} of latents, optimising the set-level objective
\[
J(Z)=\mathrm{SP}(Z)-\lambda_{\mathrm{xp}}\mathrm{XP}(Z)
\]
(Appendix~\ref{app:latent-search-diagnostics}). Because \(\mathrm{XP}(Z)\) is penalised, the search is incentivised to select latents whose decoded policies are mutually incompatible under cross-play. Empirically, this diversity pressure comes at a modest cost in per-latent self-play.

Concretely, for the three latents used to construct the benchmark latent-based test proxies, the decoded self-play scores are \(17.156\), \(16.969\), and \(17.266\), giving an average of \(17.130\). In contrast, when we \emph{do not} perform a diversity search over a set and instead optimise or select a single latent purely for self-play, the resulting latent-conditioned decoder achieves mean self-play \(19.749 \pm 0.034\), comparable to a BC policy trained on the full dataset (\(19.632 \pm 0.085\)).

Thus, the lower self-play of the latent-based proxy suite is primarily an intentional byproduct of enforcing mode diversity, rather than an inherent limitation of latent conditioning itself. Reconstruction regularisation strength is also selected for fidelity, not necessarily for maximising self-play.

\subsection{Observable H-Group convention signatures}
\label{app:hgroup-audit:signatures}

We use the H-Group convention system
[\href{https://hanabi.github.io/}{hanabi.github.io}] as an external,
expert-curated reference for one human Hanabi convention. This is not a test of
full H-Group compliance. We focus only on prescriptions that imply directly
measurable positional signatures in self-play rollouts: where discards land,
where blind plays land, where clue focus lands, and how many cards a clue
touches. The H-Group documentation itself warns against treating its rules as
rigid --- ``these are not hard and fast rules''
[\href{https://hanabi.github.io/reference}{Reference --- Rigidity Warning}] ---
so we interpret the results as distributional signatures rather than exact
rule-following certificates.

\paragraph{Audit question.}
Do reconstructed latent proxies make decisions consistent with H-Group
positional prescriptions where those prescriptions imply a sharp behavioural
signature, and how do they compare to strong non-H-Group Hanabi policy
populations on the same axes?

We measure decision frequencies and slot distributions over self-play rollouts.
We do not infer player intent, name moves such as \emph{Finesse}, \emph{Bluff},
or \emph{Ejection}, reconstruct belief states, or claim to identify
within-H-Group player variation. The H-Group documentation does not catalogue
within-population variation
[\href{https://hanabi.github.io/reference}{Reference --- Rigidity Warning},
\href{https://hanabi.github.io/about}{About}], and we do not make such claims. Accordingly, we do not use the H-Group audit as evidence that latent proxies recover behaviours
missed by BC proxies; its role is to show that the latent reconstructions remain in recognizable
human-convention territory, while the coverage claim is evaluated in the behaviour-statistic space.

\paragraph{Policy populations.}
This convention-signature audit uses four reconstructed latent partners, $L0,L1,L2,L3$, selected from the benchmark-permissible 2k human corpus and reconstructed with the offline-calibrated KL-PPO procedure. These are the same reconstructed latents used as benchmark-permissible BR-Latent-Reconstruct training partners, not the hidden Table~\ref{tab:crossplay_main} latent evaluation proxies. We deliberately audit this separate benchmark-permissible suite to test whether the pipeline recovers convention-like positional signatures without revealing the play style of the held-out evaluation proxies.

Each is evaluated for 500 self-play games.
Their mean self-play scores are 16.64, 16.83, 18.53, and 19.60. We also evaluate
a KL-anchored reconstruction of a behavioural-cloning policy trained on the same
2k corpus, with mean self-play 21.35 over 500 games. As non-H-Group controls, we
use Off-Belief Learning (OBL)~\citep{hu2021off}, Other-Play IPPO
(OP)~\citep{hu2020other}, and vanilla IPPO, each over 200 self-play games. These
controls are strong Hanabi policies but are not trained on human data and are not
designed to follow H-Group; their mean self-play scores are 24.04, 24.02, and
23.50.

\subsubsection*{Discard targeting: chop is rightmost-unclued}

\paragraph{Prescription.}
\href{https://hanabi.github.io/level-1\#the-chop}{Level 1 --- The Chop} defines
a player's chop as the next unclued card they would discard if they had nothing
else to do, with clued useless cards typically discarded first. At the slot
level, this predicts that discards should be right-side-heavy: slot 1 is the
leftmost/newest card and slot 5 is the rightmost/oldest card.

\paragraph{Measured signal.}
We measure the discard-slot distribution and the mass assigned to the right half
of the hand, slots 3--5.

\begin{table}[t]
\centering
\small
\setlength{\tabcolsep}{4pt}
\begin{tabular}{lccccccc}
\toprule
& slot 1 & slot 2 & slot 3 & slot 4 & slot 5 & right half & modal slot \\
\midrule
$L_0$ & 0.237 & 0.130 & 0.198 & 0.236 & 0.198 & 0.632 & slot 1\textsuperscript{$\dagger$} \\
$L_1$ & 0.228 & 0.098 & 0.212 & 0.313 & 0.149 & 0.674 & slot 4 \\
$L_2$ & 0.136 & 0.241 & 0.265 & 0.209 & 0.149 & 0.623 & slot 3 \\
$L_3$ & 0.103 & 0.214 & 0.274 & 0.242 & 0.166 & 0.682 & slot 3 \\
BC    & 0.080 & 0.163 & 0.223 & 0.257 & 0.277 & \textbf{0.757} & slot 5 \\
\midrule
OBL  & 0.523 & 0.177 & 0.138 & 0.084 & 0.078 & 0.300 & slot 1 \\
OP   & 0.175 & 0.545 & 0.088 & 0.095 & 0.097 & 0.280 & slot 2 \\
IPPO & 0.059 & 0.600 & 0.089 & 0.114 & 0.137 & 0.340 & slot 2 \\
\bottomrule
\end{tabular}
\caption{Discard-slot distribution and right-half mass. The latent + BC audit
policies put 0.62--0.76 of discard mass on the right half of the hand (slots
3--5). The three non-H-Group RL controls invert this pattern, putting
0.66--0.72 of discard mass on the left half (slots 1--2).
\textsuperscript{$\dagger$}$L_0$'s slot-1 mode (0.237) is tied with slot 4
(0.236) within 0.001.}
\label{tab:hgroup-discard-slot}
\end{table}

\paragraph{Result.}
The latent + BC audit policies match the right-side-heavy chop prescription:
every one puts at least 0.62 of discard mass on slots 3--5. The modal slot varies
across the latent proxies, which is compatible with chop migrating inward as
cards become clued and with occasional clued-trash discards. By contrast, OBL,
OP, and IPPO all fail the right-side-heavy prediction. OBL is modal at slot 1;
OP and IPPO are modal at slot 2. Thus this metric cleanly separates the latent +
BC audit policies from the three non-H-Group controls.

\subsubsection*{Blind-play position: Finesse Position is leftmost-unclued}

\paragraph{Prescription.}
\href{https://hanabi.github.io/level-1\#finesse-position}{Level 1 --- Finesse
Position} defines Finesse Position as the slot of a player's leftmost unclued
card. At the level measured here, the dominant H-Group prediction is that blind
plays should concentrate at slot 1. Higher-level exceptions such as Bluffs and
the Ejection / Discharge / Charm family can move the target in specific cases,
but we do not attempt to identify those named moves.

\paragraph{Measured signal.}
We measure the blind-play slot distribution, especially the mass assigned to
slot 1.

\begin{table}[t]
\centering
\small
\setlength{\tabcolsep}{4pt}
\begin{tabular}{lccccccc}
\toprule
& slot 1 & slot 2 & slot 3 & slot 4 & slot 5 & modal slot & total events \\
\midrule
$L_0$ & 0.733 & 0.000 & 0.050 & 0.117 & 0.100 & slot 1 & 60 \\
$L_1$ & 0.913 & 0.000 & 0.000 & 0.029 & 0.058 & slot 1 & 103 \\
$L_2$ & 1.000 & 0.000 & 0.000 & 0.000 & 0.000 & slot 1 & 30 \\
$L_3$ & 0.952 & 0.000 & 0.000 & 0.000 & 0.048 & slot 1 & 21 \\
BC    & 0.989 & 0.000 & 0.000 & 0.011 & 0.000 & slot 1 & 94 \\
\midrule
OBL  & 0.448 & 0.052 & 0.086 & 0.172 & 0.241 & slot 1 & 58 \\
OP   & 0.250 & 0.229 & 0.069 & 0.146 & 0.306 & slot 5 & 144 \\
IPPO & 0.146 & 0.543 & 0.012 & 0.065 & 0.233 & slot 2 & 322 \\
\bottomrule
\end{tabular}
\caption{Blind-play slot distribution. The latent + BC audit policies
concentrate 0.73--1.00 of blind plays at slot 1, matching Finesse Position. OBL
is modal at slot 1 but much less concentrated. OP is modal at slot 5, and IPPO
is modal at slot 2. Total event counts are blind plays observed across self-play
games.}
\label{tab:hgroup-blind-slot}
\end{table}

\paragraph{Result.}
The latent + BC audit policies match the Finesse Position prescription strongly:
every one is modal at slot 1, with slot-1 mass between 0.733 and 1.000. This
contrasts with their discard distributions, which are right-side-heavy rather
than slot-1-concentrated. OBL is also modal at slot 1, but at only 0.448 mass;
OP is modal at slot 5; and IPPO is modal at slot 2. IPPO is especially coherent
as a non-H-Group control: it is modal at slot 2 for both discards and blind
plays, suggesting a stable self-play convention rather than unstructured noise.

\subsubsection*{Clue focus and clue economy are non-discriminating}

\paragraph{Clue focus.}
\href{https://hanabi.github.io/level-1\#clue-focus}{Level 1 --- Clue Focus}
specifies a focus rule: if a clue introduces one new touched card, focus is on
that card; if several cards are newly touched and one is on chop, focus is on
chop; otherwise focus is on the leftmost newly touched card. At the slot level,
this predicts substantial slot-1 focus for play clues and secondary mass near
chop for save clues. Slot-1 focus mass is $L_0=0.476$, $L_1=0.447$,
$L_2=0.535$, $L_3=0.502$, $\mathrm{BC}=0.492$, $\mathrm{OBL}=0.452$,
$\mathrm{OP}=0.367$, and $\mathrm{IPPO}=0.366$. All eight bots are modal at
slot 1. The latent + BC audit policies and OBL sit between 0.45 and 0.54, while
OP and IPPO sit around 0.37 with stronger secondary mass on slots 4--5,
consistent with more save-clue focus. This prescription is therefore
non-discriminating in our audit: it is broadly satisfied by every measured
population and does not separate H-Group-like from non-H-Group play.

\paragraph{Clue economy.}
\href{https://hanabi.github.io/level-1\#minimum-clue-value-principle}{Level 1 ---
Minimum Clue Value Principle} says clues should touch at least one new useful
card, and the
\href{https://hanabi.github.io/beginner/good-touch-principle}{Beginner --- Good
Touch Principle} says clues should not also touch trash. Together, these
principles push clues toward touching a small number of cards, typically one or
two, while still providing useful information. The one-card-plus-two-card clue
mass is $L_0=0.967$, $L_1=0.965$, $L_2=0.963$, $L_3=0.959$,
$\mathrm{BC}=0.931$, $\mathrm{OBL}=0.936$, $\mathrm{OP}=0.904$, and
$\mathrm{IPPO}=0.896$. All eight bots concentrate at the low end of the
touched-card distribution. Like clue focus, clue economy is non-discriminating
in this audit.

\subsubsection*{Within-latent variation}
\label{app:hgroup-audit:within-suite}

After establishing the two discriminating positional signatures, we use pairwise
tests to ask whether the four latent audit proxies are merely copies of one
another. They are not. The latent proxies differ on several axes that the
H-Group documentation does not specify as a single fixed behavioural answer,
such as how often to give colour clues or save clues. All significance
statements below are Holm--Bonferroni corrected.

\begin{itemize}
    \item Colour-clue rate ranges from 0.321, mostly number clues, to 0.506,
    approximate colour-clue parity; max Cohen's $d=2.85$.
    \item Clued-discard rate ranges from 0.180 for BC to 0.497 for $L_0$; max
    Cohen's $d=2.62$.
    \item Chop-clue rate, used as a proxy for save-vs-play balance, ranges from
    0.288 to 0.370; max Cohen's $d=0.78$.
    \item Critical-card-saved rate and save-rank distribution also separate;
    max $|d|=0.43$ for critical-card-saved rate, and max TVD $=0.135$ for save
    rank.
    \item Discard-slot distribution separates with max TVD $=0.197$.
\end{itemize}

These within-latent axes do not distinguish the latent proxies from the
non-H-Group controls: every control value on these axes falls inside or adjacent
to the latent-proxy range. The audit-vs-control distinction is concentrated on
chop discarding and Finesse Position. The within-latent tests serve a different
purpose: they show that the latent proxies are behaviourally distinct while
jointly matching the two discriminating H-Group positional signatures.

We do not claim that these are known axes of variation among H-Group human
players. The descriptive claim is only that latent search recovers policies that
share the chop-discarding and Finesse-Position signatures while differing on save
policy, clue type, clued-discarding, and discard policy. Pooled-BC reconstruction
gives a single point in this broad positional region; latent search recovers
several points inside it.

\subsection{Behaviour-statistic space}
\label{app:hgroup-audit:behaviour-space}

The convention-signature audit above motivates a second, broader test: do the
proxy suites cover human behaviour space in different ways? We build a
19-dimensional behaviour vector from directly measurable per-seat-game rollout
statistics. This space is not a learned representation and is not used to select
or reconstruct the latent proxies. It is designed specifically to audit coverage of
interpretable action-distribution signatures.

\paragraph{Coverage dataset.}
For the coverage audit, the human cloud consists of 5000 human games, two seats
per game, giving 10000 per-seat-game points. Each proxy cloud consists of 500
self-play games, again two seats per game, giving 1000 per-seat-game points. The
proxy suite is the evaluation suite used in Table~\ref{tab:crossplay_main}: two
BC-derived proxies $B_1,B_2$ and three latent proxies $Z_1,Z_2,Z_3$, all derived from the large private corpus. Their
self-play means over these rollouts are 23.45, 24.16, 19.91, 22.20, and 21.69,
respectively.

\paragraph{Coordinates.}
Each per-seat-game vector contains the following statistics:

\begin{table}[t]
\centering
\small
\setlength{\tabcolsep}{5pt}
\resizebox{\linewidth}{!}{%
\begin{tabular}{lll}
\toprule
Statistic & Dim. & Definition \\
\midrule
Discard-slot distribution & 5 & Distribution over slots 1--5 when this seat discards. \\
Clue-focus slot distribution & 5 & Distribution over the inferred focus slot of clues given by this seat. \\
Save-rank distribution & 5 & Rank distribution for chop-targeted save clues. \\
Colour-clue rate & 1 & Fraction of clues by this seat that are colour clues. \\
Clued-discard rate & 1 & Fraction of discards by this seat that discard a clued card. \\
Blind-play rate & 1 & Fraction of plays by this seat made without a direct clue on the played card. \\
Chop-clue rate & 1 & Fraction of clues targeting the receiver's structural chop among non-locked hands. \\
\bottomrule
\end{tabular}}

\caption{The 19-dimensional behaviour-statistic representation. Distributional
blocks use Laplace $+0.5$ smoothing for empty buckets. All coordinates are
z-scored using the human cloud's mean and standard deviation before PCA,
Gaussian fitting, or density estimation.}
\label{tab:behaviour-space-coordinates}
\end{table}

\paragraph{Metric selection and the removed blind-play-slot block.}
The behaviour-statistic coordinates were fixed before the
proxy-family density comparisons. They were inherited from the hand-specified
H-Group audit metrics above: discard-slot distribution (M1), clued-discard rate
(M2), clue-focus slot distribution (M3), colour-clue rate (M5), chop-clue rate
(M6), save-rank distribution (M8), and blind-play rate (M9). No coordinate was
added, removed, or reweighted after inspecting whether it favoured the latent or
BC proxy family.

The only excluded pre-specified block is the five-dimensional blind-play-slot
distribution M10. We removed it before reporting the coverage audit because it
was dominated by a smoothing/count artefact rather than a stable behavioural
axis. Since most per-seat games contain no blind plays, Laplace-smoothed M10 collapses zero-event rows to the same prior vector, while nonzero-event rows fan outward in proportion to the raw blind-play count. In the initial 24-dimensional space, the first PCA component correlated with raw blind-play count at $r=0.80$, while no other event count exceeded $|r|=0.07$. We therefore retain the scalar blind-play rate M9, which directly measures the frequency of blind plays, and drop M10. This correction is conservative for our headline coverage result: including M10 inflates the reverse-KL gap between proxy families, whereas the reported 19-dimensional analysis gives smaller values.

\paragraph{Why this representation.}
The behaviour-statistic space has four useful properties for this audit.
First, it is \emph{direct}: the coordinates live at the action-distribution
level and summarise what policies actually do in rollouts. Second, it is
\emph{model-independent with respect to the latent method}: the space is
hand-crafted from interpretable Hanabi statistics rather than learned by the
VAE encoder or by the latent-search procedure. Third, it is \emph{non-circular}
for the coverage claim: the latent set is refined by self-play and cross-play
returns, not by optimising density or coverage in these coordinates. The policies
are of course trained to act, so the audit is not independent of action data in a
strong philosophical sense; the narrower claim is that the density analysis is
not an objective used by the latent search. Fourth, it is \emph{falsifiable per
dimension}: if a coverage result is driven by one coordinate, such as
colour-clue rate or discard position, that coordinate can be inspected directly.
This contrasts with the learned VAE space, whose axes are useful but not
intrinsically interpretable.

\paragraph{Density estimates.}
We use two density diagnostics. For concentration under human density, we fit a
Gaussian mixture model to the human cloud in each space, choosing the number of
components by BIC over $K\in\{1,2,3,4\}$. The selected human-density model has
$K=4$ in behaviour-statistic space, with weights 0.430, 0.420, 0.089, and 0.061,
and $K=2$ in the learned VAE space, with weights 0.921 and 0.079. For ensemble
coverage, we fit Gaussian densities to the human and proxy clouds, form mixture
densities over proxy components, and estimate KL quantities by Monte Carlo with
bootstrap confidence intervals. The Mahalanobis sanity checks in
Table~\ref{tab:mahalanobis-sanity} verify that the proxy clouds used in the
behaviour-statistic analysis are not simply far outside the human cloud under a
single Gaussian reference.

Because the learned VAE space is also available, Appendix~\ref{app:hgroup-audit:vae-comparison} repeats the same
diagnostics there. The two spaces are only partially aligned: CCA finds one
moderately shared axis but low overall linear cross-explanation. We therefore
treat disagreement between the spaces as a representation-scope condition rather
than as a contradiction.

\subsection{Qualitative coverage in behaviour-statistic space}
\label{app:hgroup-audit:qualitative-coverage}

Figure~\ref{fig:concentration} (left) visualises the behaviour-statistic
cloud after PCA fit on the human points. The two BC proxies sit close to one
another near the human centroid and the highest-density region of the human
cloud. The latent proxies remain within the broad human-supported cloud but
occupy more offset regions. This qualitative picture is the Hanabi analogue of
the toy signaling-game mechanism in the main text: several BC-derived proxies
can behave like a small neighbourhood around a pooled/marginal high-density
region, while latent conditioning provides references that explore additional
human-supported directions.

The PCA centroids make the visual concentration explicit. The human centroid is
near zero by construction. The BC proxy centroids are $(-0.31,-0.44)$ and
$(-0.25,-0.36)$ in the first two PCA coordinates. The latent proxy centroids are
$(1.32,0.79)$, $(0.23,0.05)$, and $(1.15,0.53)$. Thus one latent proxy is close
to the central region, while two latent proxies occupy a shifted but still
human-supported region.

\subsection{Do proxies concentrate more than typical humans?}
\label{app:hgroup-audit:q1q2}

Let $p_H$ be the fitted human density in a given representation. For a proxy
cloud $P_i$, define the concentration ratio
\begin{equation}
C_i
= \exp\left(
\mathbb{E}_{x\sim P_i}[\log p_H(x)]
- \mathbb{E}_{x\sim P_H}[\log p_H(x)]
\right).
\end{equation}
A ratio $C_i>1$ means that a typical proxy sample lands in a denser region of
human behaviour than a typical human sample. This is a concentration diagnostic:
it does not mean the proxy is more human-like in all respects; it means the proxy
avoids some of the tails of the human distribution.

\begin{table}[t]
\centering
\small
\setlength{\tabcolsep}{5pt}
\begin{tabular}{lcccc}
\toprule
Proxy & \multicolumn{2}{c}{Behaviour-statistic space} & \multicolumn{2}{c}{VAE space} \\
\cmidrule(lr){2-3}\cmidrule(lr){4-5}
& density ratio & 95\% CI & density ratio & 95\% CI \\
\midrule
$B_1$ & $\times 2.65$ & $[\times 2.05,\times 3.40]$ & $\times 2.86$ & $[\times 2.14,\times 3.82]$ \\
$B_2$ & $\times 3.07$ & $[\times 2.42,\times 3.86]$ & $\times 2.66$ & $[\times 1.97,\times 3.57]$ \\
$Z_1$ & $\times 1.77$ & $[\times 1.41,\times 2.21]$ & $\times 0.37$ & $[\times 0.29,\times 0.48]$ \\
$Z_2$ & $\times 2.55$ & $[\times 2.00,\times 3.24]$ & $\times 29.96$ & $[\times 23.67,\times 37.98]$ \\
$Z_3$ & $\times 2.34$ & $[\times 1.90,\times 2.88]$ & $\times 0.45$ & $[\times 0.34,\times 0.58]$ \\
\bottomrule
\end{tabular}
\caption{Proxy concentration under fitted human density. In behaviour-statistic
space, all five proxies land in denser-than-typical regions of human behaviour.
The two BC proxies are the most concentrated by this diagnostic. In VAE space,
the learned representation gives a more mixed picture: both BC proxies and
$Z_2$ are concentrated, while $Z_1$ and $Z_3$ are offset from high-density human
regions.}
\label{tab:density-ratios}
\end{table}

In behaviour-statistic space, all five proxies concentrate relative to typical
human play. The BC proxies have the largest density ratios, $\times 2.65$ and
$\times 3.07$. The latent proxies also concentrate, but less strongly:
$\times 1.77$, $\times 2.55$, and $\times 2.34$. Pooling within each family gives
mean human log-density $-2.25$ for BC samples and $-2.51$ for latent samples; the
BC-vs-latent density ratio is $\times 1.30$ with bootstrap CI
$[\times 1.07,\times 1.59]$ and Cohen's $d=0.07$. Thus BC proxies are
statistically denser under the human behaviour-statistic density, but the effect
is small.

The finding is thus that the BC proxies concentrate somewhat more on the highest-density regions, while the latent ensemble adds complementary coverage as shown next.

\subsection{Do latent proxies cover human behaviour that BC proxies miss?}
\label{app:hgroup-audit:q3}

Concentration under $p_H$ only asks where proxy samples land relative to the
human distribution. It does not directly ask whether a proxy family covers the
human distribution. For coverage, we estimate the reverse KL from the human
distribution to a proxy mixture,
\begin{equation}
D\left(P_H \;\middle\|\; \sum_i \alpha_i P_i\right),
\qquad \alpha_i\ge 0,
\qquad \sum_i \alpha_i=1,
\end{equation}
where lower values indicate better human-cloud coverage under the fitted density
families. We compare a BC-only mixture, a latent-only mixture, and an all-proxy
mixture.

\begin{table}[t]
\centering
\small
\setlength{\tabcolsep}{4pt}
\resizebox{\linewidth}{!}{%
\begin{tabular}{llcc}
\toprule
Space & Ensemble & $D(P_H\|P_{\mathrm{ens}})$ & Optimal mixture weights \\
\midrule
Behaviour & BC only & 4.13 $[3.82,4.53]$ & $B_1:0.996,\;B_2:0.004$ \\
Behaviour & Latent only & 3.21 $[3.09,3.45]$ & $Z_1:0.133,\;Z_2:0.696,\;Z_3:0.172$ \\
Behaviour & All proxies & \textbf{2.88} $[2.75,3.10]$ & $B_1:0.357,\;B_2:0.003,\;Z_1:0.150,\;Z_2:0.348,\;Z_3:0.143$ \\
\midrule
VAE & BC only & 6.29 $[5.17,7.30]$ & $B_1:0.843,\;B_2:0.157$ \\
VAE & Latent only & 32.73 $[31.95,33.61]$ & $Z_1:0.061,\;Z_2:0.796,\;Z_3:0.143$ \\
VAE & All proxies & \textbf{6.26} $[5.16,7.28]$ & $B_1:0.832,\;B_2:0.159,\;Z_1:0.002,\;Z_2:0.005,\;Z_3:0.002$ \\
\bottomrule
\end{tabular}}

\caption{Ensemble coverage of the human cloud. In behaviour-statistic space, the
latent mixture covers the human cloud better than the BC mixture, and the
all-proxy mixture is best. The all-proxy optimum uses both BC and latent
components. In VAE space, the BC mixture dominates and the all-proxy optimum puts
negligible mass on latent components.}
\label{tab:ensemble-kl}
\end{table}

In behaviour-statistic space, the latent ensemble improves reverse KL from 4.13
to 3.21 relative to the BC ensemble. The all-proxy ensemble improves further to
2.88 and uses a genuinely mixed solution: about 36\% weight on $B_1$, effectively
0\% on $B_2$, 15\% on $Z_1$, 35\% on $Z_2$, and 14\% on $Z_3$. This is the
clearest coverage result. The best behaviour-space coverage is neither purely
BC nor purely latent; it combines the high-density BC region with additional
latent-covered regions.

\paragraph{Per-human coverage advantage.}
To identify which humans are better covered by each family, define
\begin{equation}
\Delta(x) = \log p_{\mathrm{Latent\;mix}}(x) - \log p_{\mathrm{BC\;mix}}(x)
\end{equation}
for each human per-seat-game point $x$. Positive $\Delta(x)$ means the optimal
latent mixture assigns higher density to that human point; negative $\Delta(x)$
means the optimal BC mixture assigns higher density.

In behaviour-statistic space, $\Delta$ has mean $+1.687$, median $+0.281$, and
10th/90th percentiles $[-3.58,+5.23]$. The latent mixture assigns higher density
to 0.540 of human points, with 95\% CI $[0.530,0.550]$. It is at least one nat
denser for 0.397 of humans and at least two nats denser for 0.278 of humans. The
BC mixture assigns higher density to 0.460 of humans; it is at least one nat
denser for 0.315 of humans and at least two nats denser for 0.208 of humans.
Overall, the two families cover overlapping but different parts of the human
behaviour-statistic cloud.

The BC-tail analysis makes this complementarity sharper. We stratify human
points by their density under the optimal BC mixture and ask how often the latent
mixture is denser inside each stratum.

\begin{table}[t]
\centering
\small
\setlength{\tabcolsep}{5pt}
\begin{tabular}{lcccc}
\toprule
Stratum by BC-mixture density & $n$ & $\Pr[\Delta>0]$ & Mean $\Delta$ & $\Pr[\Delta>1]$ \\
\midrule
\multicolumn{5}{l}{\textit{Behaviour-statistic space}} \\
Q1: lowest BC density & 2500 & 0.760 $[0.744,0.777]$ & +8.03 & 0.694 \\
Q2 & 2500 & 0.566 $[0.547,0.586]$ & +0.17 & 0.434 \\
Q3 & 2500 & 0.472 $[0.452,0.491]$ & -0.59 & 0.288 \\
Q4: highest BC density & 2500 & 0.363 $[0.345,0.383]$ & -0.87 & 0.170 \\
Bottom 10\% by BC density & 1000 & 0.872 & +17.49 & 0.834 \\
\midrule
\multicolumn{5}{l}{\textit{VAE space}} \\
Q1: lowest BC density & 2500 & 0.033 $[0.026,0.040]$ & -33.27 & 0.029 \\
Q2 & 2500 & 0.030 $[0.023,0.036]$ & -26.68 & 0.024 \\
Q3 & 2500 & 0.037 $[0.030,0.044]$ & -23.50 & 0.027 \\
Q4: highest BC density & 2500 & 0.064 $[0.054,0.073]$ & -18.07 & 0.048 \\
Bottom 10\% by BC density & 1000 & 0.028 & -38.51 & 0.023 \\
\bottomrule
\end{tabular}
\caption{BC-tail coverage. Human points are stratified by density under the
optimal BC mixture. In behaviour-statistic space, latent proxies are most useful
precisely where BC density is lowest: the latent mixture is denser for 76.0\% of
humans in the lowest-BC-density quartile and 87.2\% of humans in the bottom
10\%. In VAE space, the learned encoder gives the opposite conclusion: the BC
mixture dominates across all strata.}
\label{tab:bc-tail-rescue}
\end{table}

The coverage claim in the main text is therefore deliberately representation-scoped. We claim that the latent evaluation suite adds coverage in an interpretable rollout-statistic space designed around directly measurable Hanabi behaviours. We do not claim that the latent suite dominates the BC suite under every representation. In particular, the learned VAE space gives a different density picture, which is expected because its geometry is itself a modeling artefact of the latent learner and is not an intrinsically interpretable target for benchmark coverage. We report both spaces to make this representation dependence visible; the behaviour-statistic space is our primary audit because it is hand-designed, falsifiable per coordinate, and not used by the latent-search objective.

This is the strongest empirical signature of the paper's concentration story in
Hanabi. In behaviour-statistic space, the BC suite covers the majority/high-density
region well, but the latent suite recovers a substantial part of the BC-tail of
human play. Among the 10\% of human points with lowest BC-mixture density, the
latent mixture is denser 87.2\% of the time, with mean advantage 17.49 nats.

\subsection{Learned-VAE space as a construction-space diagnostic}
\label{app:hgroup-audit:vae-comparison}

We also run the same coverage diagnostics in the learned 32-dimensional VAE
latent space. This representation is useful because it is the model's internal
view of trajectory-level variation. However, it is not the primary behavioural
coverage space: it is learned by the same latent model used in the method, its
axes are not directly interpretable, and a proxy that is useful after
self-play reconstruction may be embedded in a region where the human-trained
encoder has not optimised coverage.

The learned VAE space and the behaviour-statistic space are only partially
aligned. Canonical correlation analysis between the two representations gives
canonical correlations 0.714, 0.580, 0.421, 0.301, and 0.269 for the first five
axes, followed by smaller values. Linear predictability is low: behaviour
statistics explain 6.2\% of VAE variance, and VAE coordinates explain 8.2\% of
behaviour-statistic variance. Moreover, the first VAE PCA axis is largely a
colour-clue-rate direction: regressing VAE PCA-1 on behaviour coordinates gives a
coefficient 0.852 on colour-clue rate, with smaller coefficients on blind-play
rate (0.203) and chop-clue rate (-0.225).

The disagreement between spaces should therefore be interpreted as a scope
condition rather than hidden evidence against the behaviour-space claim. In VAE
space, the BC ensemble covers the human cloud much better than the latent
ensemble: reverse KL is 6.29 for BC and 32.73 for latent, and only 4.1\% of human
points are denser under the latent mixture than under the BC mixture. In
behaviour-statistic space, the latent ensemble has better reverse KL than the BC
ensemble, the all-proxy ensemble is best, and the latent mixture is especially
useful in the BC-tail. These are different estimands. The VAE-space result says
that the latent proxies are not better coverage points under the learned
encoder's internal geometry. The behaviour-statistic result says that they cover
additional regions of interpretable action-distribution behaviour.

\paragraph{Interpretation.}
This disagreement is not a robustness failure of a representation-invariant
coverage claim, because we do not make such a claim. Coverage in a heterogeneous
coordination population is not a scalar property of a proxy suite independent of
the representation used to compare behaviours. A learned trajectory encoder and
a hand-specified rollout-statistic map induce different neighbourhoods: the former
measures proximity under the latent model's internal geometry, while the latter
measures similarity of directly observable Hanabi action signatures. We therefore
treat the VAE diagnostic as a scope check, not as an alternative ground truth. It
rules out the stronger claim that the latent suite dominates the BC suite in all
representations. The claim supported by the behaviour-statistic audit is narrower:
the latent suite adds complementary coverage along interpretable rollout-level axes,
especially in regions assigned low density by the BC mixture, and the all-proxy
mixture combines both families to obtain the best behaviour-space coverage. The H-Group audit provides semantic triangulation for this interpretation: it checks whether the added behavioural variation
aligns with externally specified convention signatures on directly measurable
axes.

\begin{table}[t]
\centering
\small
\setlength{\tabcolsep}{5pt}
\begin{tabular}{lccc}
\toprule
Space & Proxy & Median Mahalanobis & Fraction beyond 99\% human threshold \\
\midrule
Behaviour & $B_1$ & 3.78 & 0.002 \\
Behaviour & $B_2$ & 3.70 & 0.000 \\
Behaviour & $Z_1$ & 3.61 & 0.000 \\
Behaviour & $Z_2$ & 3.64 & 0.001 \\
Behaviour & $Z_3$ & 3.62 & 0.000 \\
\midrule
VAE & $B_1$ & 5.31 & 0.014 \\
VAE & $B_2$ & 5.31 & 0.019 \\
VAE & $Z_1$ & 5.69 & 0.020 \\
VAE & $Z_2$ & 4.88 & 0.007 \\
VAE & $Z_3$ & 5.71 & 0.021 \\
\bottomrule
\end{tabular}
\caption{Mahalanobis sanity checks under a single human Gaussian reference in
each space. The reported thresholds are the Mahalanobis radii corresponding to the 99\%
chi-square quantiles: 6.02 in behaviour-statistic space and 7.31 in VAE space. Fractions beyond threshold are small, especially in
behaviour-statistic space, indicating that the proxy clouds are not simply
far-off-manifold outliers under this coarse check.}
\label{tab:mahalanobis-sanity}
\end{table}

\subsection{Sensitivity of coverage diagnostics}
\label{app:coverage-sensitivity}

The coverage diagnostics above use density estimates, so we test whether the conclusions depend on the main modeling choices: Laplace smoothing in distributional blocks, the number of human-density mixture components, and covariance regularisation for per-proxy Gaussian densities. These sweeps are not used to choose the latent proxies, the behaviour-statistic coordinates, $\lambda_{\mathrm{xp}}$, or $M$.

\paragraph{Laplace smoothing.}
We rebuild the behaviour-statistic matrix with Laplace smoothing $\alpha\in\{0.1,0.5,1.0\}$ and rerun the ensemble-coverage and BC-tail rescue analyses. The ordering is unchanged across an order-of-magnitude sweep: the latent ensemble has lower reverse KL than the BC ensemble at every $\alpha$, the all-proxy ensemble is best at every $\alpha$, and the bottom-decile BC-tail rescue rate remains high, ranging from $0.83$ to $0.87$.

\begin{table}[h]
\centering
\small
\setlength{\tabcolsep}{5pt}
\renewcommand{\arraystretch}{1.05}
\begin{tabular}{lccccc}
\toprule
$\alpha$ & BC KL & Latent KL & All-proxy KL & Q1 $\rightarrow$ Q4 rescue & Bottom-10\% rescue \\
\midrule
0.1 & 3.38 & 2.71 & 2.34 & 0.72 $\rightarrow$ 0.42 & 0.83 \\
0.5 & 3.41 & 2.62 & 2.29 & 0.74 $\rightarrow$ 0.37 & 0.85 \\
1.0 & 3.43 & 2.57 & 2.26 & 0.76 $\rightarrow$ 0.35 & 0.87 \\
\bottomrule
\end{tabular}
\caption{
\textbf{Sensitivity to Laplace smoothing.}
The main behaviour-space coverage conclusions are stable across $\alpha\in\{0.1,0.5,1.0\}$: latent proxies cover the BC-tail of human play, the latent ensemble has lower reverse KL than the BC ensemble, and the all-proxy ensemble is best.
}
\label{tab:sensitivity-alpha}
\end{table}

\paragraph{Human-density mixture components.}
For the concentration-under-human-density diagnostic, we refit the human GMM with $K\in\{1,2,3,4,5\}$ components. In VAE space, the qualitative concentration ranking is invariant: both BC proxies and one latent proxy are concentrated, while the other two latent proxies are off the highest-density regions. In behaviour-statistic space, all proxies concentrate relative to typical humans for every $K$. The secondary claim that BC proxies concentrate slightly more than latent proxies is sensitive at $K=1$, but holds at the BIC-selected $K=4$ and nearby $K=5$. This sensitivity affects only the concentration-under-human-density diagnostic, not the BC-tail rescue result or the ensemble-coverage comparison, which do not use the human GMM component count.

\paragraph{Covariance regularisation.}
For ensemble coverage, we refit per-proxy Gaussians using Ledoit--Wolf covariance, MLE covariance with diagonal jitter, and fixed shrinkage. In behaviour-statistic space, the latent ensemble has lower reverse KL than the BC ensemble under Ledoit--Wolf and all light/data-adaptive regularisers; the ordering flips only under aggressive fixed shrinkage, which pushes covariances toward isotropy and largely removes the shape information that the KL diagnostic is intended to measure. Crucially, the all-proxy ensemble has the lowest reverse KL under every covariance setting tested. In VAE space, the opposite representation-level result is also stable.

\begin{table}[h]
\centering
\small
\setlength{\tabcolsep}{4pt}
\renewcommand{\arraystretch}{1.05}
\begin{tabular}{lcccc}
\toprule
Covariance estimator & BC KL & Latent KL & All-proxy KL & Latent $<$ BC? \\
\midrule
Ledoit--Wolf & 4.17 & 3.27 & 2.97 & yes \\
MLE + $10^{-3}I$ & 3.81 & 2.60 & 2.22 & yes \\
MLE + $10^{-2}I$ & 3.62 & 2.42 & 2.10 & yes \\
MLE + $10^{-1}I$ & 2.33 & 2.06 & 1.61 & yes \\
fixed shrinkage $0.1$ & 2.27 & 1.98 & 1.60 & yes \\
fixed shrinkage $0.3$ & 1.21 & 1.34 & 0.95 & no \\
fixed shrinkage $0.5$ & 0.84 & 0.88 & 0.57 & no \\
\bottomrule
\end{tabular}
\caption{
\textbf{Sensitivity to covariance regularisation in behaviour-statistic space.}
The latent ensemble improves over the BC ensemble under Ledoit--Wolf and light/data-adaptive covariance regularisation. Aggressive fixed shrinkage can flip the BC-vs-latent ensemble ordering by forcing covariances toward isotropy. The all-proxy ensemble is best under every setting.
}
\label{tab:sensitivity-cov}
\end{table}

\paragraph{Summary.}
The strongest coverage claim is stable: in behaviour-statistic space, latent proxies recover a large fraction of the BC-tail of human play, with bottom-decile rescue above $0.80$ across all smoothing settings tested. The all-proxy ensemble also improves coverage under every covariance setting. The only sensitive claim is the weaker concentration comparison ``BC proxies concentrate more than latent proxies'' in behaviour-statistic space, which depends on the human-density GMM when $K=1$; we therefore treat that comparison as secondary.

\subsection{Summary and limitations}
\label{app:hgroup-audit:summary-limitations}

The audit supports five scoped conclusions.

\begin{enumerate}
    \item \textbf{The recovered policies exhibit observable human-convention
    signatures.} In the H-Group audit, latent + BC policies match the two
    discriminating positional prescriptions. For chop discarding, they put
    0.62--0.76 of discard mass on the right half of the hand, matching the
    rightmost-unclued chop prescription. For Finesse Position, they put
    0.73--1.00 of blind-play mass on slot 1, matching the leftmost-unclued
    prescription. Strong non-H-Group controls fail these prescriptions in
    coherent but different ways.

    \item \textbf{The H-Group evidence is a convention-plausibility check, not a
    full convention certificate.} We do not infer intent, common knowledge, named
    moves, or full H-Group compliance. The result is that the recovered proxies
    express externally recognisable convention signatures on directly measurable
    axes.

    \item \textbf{In behaviour-statistic space, all proxies concentrate relative
    to typical humans, and BC proxies concentrate somewhat more.} The two BC
    proxies have density ratios $\times 2.65$ and $\times 3.07$ under the fitted
    human behaviour density; the latent proxies have ratios $\times 1.77$,
    $\times 2.55$, and $\times 2.34$. The pooled BC-vs-latent density ratio is
    $\times 1.30$ with CI excluding one, but the effect size is small.

    \item \textbf{The latent ensemble adds behaviour-statistic coverage.} In
    behaviour-statistic space, reverse KL from humans to the proxy mixture is
    4.13 for the BC ensemble, 3.21 for the latent ensemble, and 2.88 for the
    all-proxy ensemble. The all-proxy optimum uses both BC and latent components,
    showing complementarity rather than replacement.

    \item \textbf{Latents cover the BC-tail in behaviour-statistic space.} Among
    humans in the lowest quartile of BC-mixture density, the latent mixture is
    denser for 76.0\% of points. In the bottom 10\% by BC density, it is denser
    for 87.2\% of points, with mean advantage 17.49 nats.

    \item \textbf{The coverage conclusion is representation-scoped.} In the learned VAE space,
    the BC mixture covers the human cloud better than the latent mixture. We treat
    this as an informative construction-space diagnostic: the latent suite is not a
    better density model of the VAE-encoded human distribution. The supported claim
    is instead that it adds complementary coverage in a pre-specified,
    interpretable rollout-statistic space, and that the all-proxy mixture combines
    both families. 
\end{enumerate}

Several limitations remain. First, the behaviour-statistic features are partial
and convention-informed; they capture important observable Hanabi signatures but
not all aspects of human convention use. Second, all coverage results are
density-model diagnostics, not ground truth. Third, the latent suite is a
coverage probe, not an estimate of human convention frequencies. The optimal
mixture weights in Table~\ref{tab:ensemble-kl} are coverage weights under fitted
densities, not estimates of how often humans use each convention. Fourth,
self-play rollouts measure each proxy's own convention; cross-play can introduce
interaction effects and is outside the scope of this behavioural audit. Fifth,
the human cloud is in-distribution for the learned VAE and behaviour statistics;
a held-out human-game coverage audit would further strengthen the result. Sixth,
the learned VAE representation and hand-crafted behaviour-statistic space give
different answers. The paper's empirical coverage claim is therefore scoped to
interpretable behaviour-statistic space, while the VAE-space result is retained
as a complementary learned-representation diagnostic.

\section{Toy Signaling Game: Marginal Matching and Convention Collapse}
\label{app:toy-signaling}

This appendix gives a minimal signaling game showing that pooled behavioural cloning can be the correct estimator of the marginal mixture induced by offline data, while KL-regularised self-play around that pooled prior remains confined to the majority-convention branch. We do not claim that BC is misspecified for the marginal object, nor that a latent-derived suite is uniquely correct. The point is narrower: marginal matching and convention-level proxy coverage are distinct.

\subsection{Dec-POMDP notation}
\label{app:setting-details}

We model the environment as a cooperative Dec-POMDP~\citep{oliehoek2007dec}
\[
\mathcal M =
\left\langle
\mathcal S,
\{\mathcal A_i\}_{i=1}^N,
\mathcal T,
R,
\{\mathcal O_i\}_{i=1}^N,
Z,
\rho_0,
\gamma,
H
\right\rangle .
\]
Here \(\mathcal S\) is the state space, \(\mathcal A_i\) and \(\mathcal O_i\) are player \(i\)'s
action and observation spaces, \(\mathcal T\) is the transition kernel, \(R\) is the shared
reward, \(Z\) is the observation kernel, \(\rho_0\) is the initial-state distribution,
\(\gamma\) is the discount factor, and \(H\) is the horizon. Player \(i\)'s local history is
\[
h_t^i=(o_1^i,a_1^i,\ldots,o_{t-1}^i,a_{t-1}^i,o_t^i),
\]
and a local policy is \(\pi^i(a_t^i\mid h_t^i)\). A joint policy
\(\pi=(\pi^1,\ldots,\pi^N)\) induces expected return
\[
J(\pi)
=
\mathbb E_{\rho_0,\mathcal T,Z,\pi}
\left[
\sum_{t=1}^{H}\gamma^{t-1}R(s_t,a_t)
\right].
\]

\subsection{Setup}

Nature draws a state \(s\in\{0,1\}\) uniformly. A sender observes \(s\) and emits a message \(m\in\{0,1\}\). A receiver observes \(m\) and chooses an action \(a\in\{0,1\}\). Both receive reward
\[
r(s,a)=\mathbf 1[a=s].
\]
There are two deterministic optimal signaling conventions:
\[
C_{\mathrm{id}}:\quad m=s,\quad a=m,
\qquad
C_{\mathrm{flip}}:\quad m=1-s,\quad a=1-m.
\]
The offline data are generated by the mixture
\[
\mathcal D \sim p\,\delta_{C_{\mathrm{id}}}+(1-p)\,\delta_{C_{\mathrm{flip}}},\qquad p\in(1/2,1).
\]
Thus the identity convention is the majority mode, while the flip convention is genuinely present.

Let
\[
x_0=\pi_S(m=0\mid s=0),\quad x_1=\pi_S(m=1\mid s=1),
\]
\[
y_0=\pi_R(a=0\mid m=0),\quad y_1=\pi_R(a=1\mid m=1).
\]
The expected self-play reward is
\[
R(x_0,x_1,y_0,y_1)=\frac12\Big[x_0y_0+(1-x_0)(1-y_1)+x_1y_1+(1-x_1)(1-y_0)\Big].
\]

\subsection{Pooled BC recovers the marginal mixture}

Cross-entropy behavioural cloning on the pooled dataset recovers the data conditionals:
\[
q_S(m=s\mid s)=p,\qquad q_S(m\ne s\mid s)=1-p,
\]
\[
q_R(a=m\mid m)=p,\qquad q_R(a\ne m\mid m)=1-p.
\]
Thus pooled BC is the estimator of the marginal mixture policy. The minority convention is in the support of this marginal whenever \(1-p>0\).

\subsection{KL-regularised self-play around pooled BC}

Define the BC-anchored KL-regularised self-play objective
\[
F_\lambda(x_0,x_1,y_0,y_1)=R(x_0,x_1,y_0,y_1)-\frac{\lambda}{2}\sum_{z\in\{x_0,x_1,y_0,y_1\}}D(p\|z),
\]
where \(\lambda>0\) and
\[
D(p\|t)=p\log\frac{p}{t}+(1-p)\log\frac{1-p}{1-t}
\]
is Bernoulli KL.

Let \(u=(x_0+x_1)/2\) and \(v=(y_0+y_1)/2\). The reward can be written as
\[
R(x_0,x_1,y_0,y_1)=uv+(1-u)(1-v)
=\frac12+2\left(u-\frac12\right)\left(v-\frac12\right).
\]
For fixed \((u,v)\), the reward is unchanged by replacing \((x_0,x_1)\) with \((u,u)\) and \((y_0,y_1)\) with \((v,v)\). The KL term weakly decreases under this replacement by Jensen's inequality, because \(D(p\|t)\) is strictly convex in \(t\in(0,1)\). Hence every global maximiser satisfies \(x_0=x_1=u\) and \(y_0=y_1=v\). The objective reduces to
\[
F_\lambda(u,v)=uv+(1-u)(1-v)-\lambda\big[D(p\|u)+D(p\|v)\big].
\]
A second Jensen argument on lines of fixed sum \(u+v\) shows that every global maximiser lies on the diagonal \(u=v\): for fixed \(u+v\), the reward term is maximised at \(u=v\), while the KL penalty is minimised at \(u=v\). Thus the problem reduces to the one-dimensional objective
\[
f_\lambda(t)=t^2+(1-t)^2-2\lambda D(p\|t),\qquad t\in(0,1).
\]

\paragraph{Proposition.} If \(p>1/2\) and \(\lambda>0\), every global maximiser
\(t_\lambda^\star\) of \(f_\lambda\) satisfies \(t_\lambda^\star > p > 1/2\).

\paragraph{Proof.} The boundary points cannot maximise \(f_\lambda\): as
\(t\to 0^+\) or \(t\to 1^-\), the Bernoulli KL diverges and
\(f_\lambda(t)\to-\infty\), while \(f_\lambda(p)\) is finite. Write
\[
f_\lambda'(t)=(4t-2)+2\lambda\,g(t),\qquad
g(t)\;:=\;\frac{p}{t}-\frac{1-p}{1-t}.
\]
Since \(g'(t) = -p/t^2 - (1-p)/(1-t)^2 < 0\) on \((0,1)\) and \(g(p)=0\),
the function \(g\) is strictly decreasing with \(g(t)>0\) on \((0,p)\) and
\(g(t)<0\) on \((p,1)\).

\emph{No maximiser lies in \((0,1/2)\).} Direct algebra gives the
reflection identity
\[
f_\lambda(t)-f_\lambda(1-t)=2\lambda(2p-1)\log\frac{t}{1-t},
\]
which is strictly negative for \(t<1/2\) and \(p>1/2\); hence
\(f_\lambda(1-t)>f_\lambda(t)\) on \((0,1/2)\).

\emph{No maximiser lies in \([1/2,p]\).} For \(t\in[1/2,p]\) the term
\(4t-2\) is non-negative (positive for \(t>1/2\)) and \(g(t)\ge 0\)
(positive for \(t<p\)). At least one of the two is strictly positive
throughout \([1/2,p]\), so \(f_\lambda'(t)>0\) on this interval. In
particular \(f_\lambda'(p)=4p-2>0\) is independent of \(\lambda\).
Hence \(f_\lambda\) is strictly increasing on \([1/2,p]\), so no point in
\([1/2,p]\) maximises \(f_\lambda\).

Combining the two cases, every global maximiser lies in \((p,1)\). \(\square\)

The theorem directly addresses the support objection. For any \(p<1\), the minority convention has nonzero probability under the pooled BC policy. Nevertheless, every KL-regularised self-play optimum lies on the majority branch. Thus support under a marginal model is weaker than operational recovery as a distinct proxy family.

\subsection{Empirical illustration}

Figure~\ref{fig:concentration} (right) illustrates the theorem by sweeping \(p\in\{0.55,0.6,0.7,0.8,0.9,0.95\}\) and \(\lambda\in\{0.05,0.1,0.2,0.5,1.0\}\). The full four-variable objective and reduced one-dimensional objective agree numerically, and all optimisers remain on the majority branch. Larger \(\lambda\) keeps reconstruction closer to the BC marginal \(t=p\); smaller \(\lambda\) pushes it toward the pure majority convention \(t=1\).

\subsection{Interpretation}

This toy separates three objects. First, pooled BC is principled for the marginal mixture. Second, the convention-level support contains both \(C_{\mathrm{id}}\) and \(C_{\mathrm{flip}}\). Third, KL-regularised reconstruction around pooled BC remains on the majority-convention branch. Thus support under BC is not the same as coverage by a reconstructed proxy family.

This is suggestive that for better evaluation coverage, proxies should explicitly model other modes. Indeed, in Appendix~\ref{app:proxy-suite-diagnostics}, we find that supplementing a BC-derived suite with additional proxies admitted by our method pipeline gives a better emulation of the underlying human population.

\subsection{Symmetric corruption and non-identifiability}
\label{app:noise-extension}
Let $S$ be balanced binary, $C=0$ denote identity with probability $p\in(1/2,1)$, and let errors be independent of $S,C$. Under coherent convention-bit corruption, draw $E\sim\mathrm{Bernoulli}(\eta)$ and execute $M=S\oplus C\oplus E$, $A=M\oplus C\oplus E=S$. Under local execution errors, draw mutually independent $U,V\sim\mathrm{Bernoulli}(\eta)$ and execute $M=S\oplus C\oplus U$, then $A=M\oplus C\oplus V$. The receiver observes the executed message. Coherent corruption preserves reward one; local errors give reward $(1-\eta)^2+\eta^2$.

In both models, population cross-entropy BC in an expressive Bernoulli class learns sender and receiver identity conditionals
\begin{equation}
q=p_\eta=p(1-\eta)+(1-p)\eta=\tfrac12+(1-2\eta)(p-\tfrac12).
\end{equation}
For the sender this follows by conditioning on $S$; for the receiver, balanced $S$ makes $M$ uniform conditional on every convention/error configuration, so $M$ is independent of those bits. The preceding Jensen reductions therefore apply with $p$ replaced by $q$, giving the exact clean-simulator reconstruction objective
\begin{equation}
f_{\lambda,q}(t)=t^2+(1-t)^2-2\lambda D(q\Vert t).
\end{equation}
For $\lambda>0$ and $q\in(1/2,1)$ every global maximizer satisfies $t^*_{\lambda,q}>q$. To see this, the objective tends to $-\infty$ at both boundaries and attains an interior maximum. For $t<1/2$,
\begin{equation}
f_{\lambda,q}(t)-f_{\lambda,q}(1-t)=2\lambda(2q-1)\log\frac{t}{1-t}<0.
\end{equation}
No maximum lies below one half. On $[1/2,q]$,
\begin{equation}
f'_{\lambda,q}(t)=4t-2+2\lambda\left(\frac qt-\frac{1-q}{1-t}\right)>0,
\end{equation}
because both terms are nonnegative and at least one is positive. Hence all maxima lie above $q$, proving $t^*_{\lambda,\eta}>p_\eta>1/2$ for $\eta<1/2$. Noise attenuates the observed majority, while self-play sharpens the residual majority against the opposing KL penalty.

At $\eta=1/2$, $q=1/2$ identifies no convention. Setting $y=(2t-1)^2$ gives $f=(1+y)/2+\lambda\log(1-y)$, strictly concave in $y$. Its maxima are
\begin{equation}
\operatorname{argmax} f_{\lambda,1/2}=\begin{cases}
\{(1-\sqrt{1-2\lambda})/2,(1+\sqrt{1-2\lambda})/2\},&0<\lambda<1/2,\\
\{1/2\},&\lambda\geq1/2.
\end{cases}
\end{equation}
Weak regularization can therefore break symmetry arbitrarily rather than force a pooled reconstruction.

For any observed $q\in(1/2,1)$, every $\eta\in[0,1-q)$ with $p=(q-\eta)/(1-2\eta)$ induces the same pooled conditionals. In the coherent model these pairs induce the same complete observable $(S,M,A)$ distribution because convention and corruption bits are unlogged. Local execution errors instead alter joint mismatch/reward statistics. These facts do not show that the paper's diagnostics identify noise. The theorem assumes population BC, balanced binary states, symmetric independent corruption, forward KL, a clean reconstruction simulator and exact global optimization; it does not establish denoising of arbitrary human errors, finite-sample guarantees, or PPO convergence in Hanabi.

\section{Suite Easiness, Family Compatibility, and Rank Uncertainty}
\label{app:suite-dependence}
We test whether evaluation conclusions remain stable under a complementary proxy family. For training family $X$ and evaluation family $Y$, let $R_{XY}$ be the equal-proxy-weight mean return, where $B,L$ denote BC and latent. Define per-game contrasts in a common direction:
\begin{equation}
d_B=R_{BB}-R_{BL},\quad d_L=R_{LB}-R_{LL},\quad E=(d_B+d_L)/2,\quad I=d_B-d_L.
\end{equation}
$E$ is conditional suite easiness, averaged over the two matched methods; $I$ is the training-family by evaluation-family compatibility interaction. Coding the latent row in its own-suite direction instead yields $A_B-A_L=d_B+d_L=2E$. That contrast measures suite easiness, rather than family compatibility. Matching self-play does not equate difficulty for external partners.

\paragraph{Protocol.}
The original audit uses 1,024 shared game keys across 15 fixed methods and seven proxies (three latent, two original BC and two earlier-checkpoint BC controls). The latter were selected to target the original latent suite's average self-play. Each method/proxy cell uses greedy policies, fixed method/proxy seats and equal component weights. The independent construction uses five fresh proxies and the same fixed method registry, evaluated on fresh common games. All invocations passed self-play validation. These analyses condition on one checkpoint per method and do not estimate training-seed or construction-run variance.

We bootstrap whole games 50,000 times, retaining all paired method/proxy scores. Two-sided paired sign-flip tests use 200,000 draws and the finite-Monte-Carlo correction $(1+\#\{\lvert T_b\rvert\geq\lvert T\rvert\})/(B+1)$, under the standard paired-symmetry assumption. Holm correction is applied across the five planned compatibility pairs, and separately across the six planned suite-by-method contrasts. Rank intervals resample games jointly across methods and rank only the 13 benchmark-compliant methods; the two 100k methods are diagnostic controls.

\subsection{Original BC checkpoints and matched-checkpoint sensitivity}

\begin{table}[htbp]
\centering\small
\begin{adjustbox}{max width=\linewidth}
\begin{tabular}{lllllll}
\toprule
Pair & I & 95\% CI & two-sided p & Holm p & E & I/2 \\
\midrule
2k & 0.413 & [0.236, 0.590] & 9.99995e-06 & 2.49999e-05 & 2.476 & 0.206 \\
100k & 1.503 & [1.324, 1.684] & 4.99998e-06 & 2.49999e-05 & 2.007 & 0.751 \\
Recon. 2k & 1.468 & [1.215, 1.725] & 4.99998e-06 & 2.49999e-05 & 2.558 & 0.734 \\
Recon. 2k + OBL & 2.391 & [1.980, 2.803] & 4.99998e-06 & 2.49999e-05 & 2.646 & 1.196 \\
2k + OBL & 0.483 & [0.253, 0.710] & 2.99999e-05 & 2.99999e-05 & 2.003 & 0.242 \\
\bottomrule
\end{tabular}
\end{adjustbox}
\caption{Original high-self-play BC suite: corrected compatibility $I$, conditional easiness $E$ and half-scaled compatibility $I/2$. Intervals quantify evaluation-game uncertainty.}
\end{table}

\begin{table}[htbp]
\centering\small
\begin{adjustbox}{max width=\linewidth}
\begin{tabular}{lllllll}
\toprule
Pair & I & 95\% CI & two-sided p & Holm p & E & I/2 \\
\midrule
2k & 0.392 & [0.208, 0.579] & 2.49999e-05 & 2.49999e-05 & 2.041 & 0.196 \\
100k & 1.507 & [1.311, 1.705] & 4.99998e-06 & 2.49999e-05 & 1.386 & 0.754 \\
Recon. 2k & 1.375 & [1.083, 1.670] & 4.99998e-06 & 2.49999e-05 & 1.923 & 0.687 \\
Recon. 2k + OBL & 2.019 & [1.558, 2.479] & 4.99998e-06 & 2.49999e-05 & 1.568 & 1.009 \\
2k + OBL & 0.683 & [0.418, 0.951] & 4.99998e-06 & 2.49999e-05 & 1.548 & 0.342 \\
\bottomrule
\end{tabular}
\end{adjustbox}
\caption{Earlier BC checkpoint targeted to comparable self-play. All five corrected interactions are Holm-significant.}
\end{table}

\begin{table}[htbp]
\centering\small
\begin{adjustbox}{max width=\linewidth}
\begin{tabular}{lll}
\toprule
Pair & I(original) - I(matched) & 95\% CI \\
\midrule
2k & 0.021 & [-0.162, 0.205] \\
100k & -0.004 & [-0.214, 0.203] \\
Recon. 2k & 0.093 & [-0.212, 0.404] \\
Recon. 2k + OBL & 0.373 & [-0.093, 0.842] \\
2k + OBL & -0.200 & [-0.467, 0.068] \\
\bottomrule
\end{tabular}
\end{adjustbox}
\caption{Changes in compatibility between original and earlier BC checkpoints. Every interval includes zero.}
\end{table}
\paragraph{Score provenance.}
The canonical original analysis retains pre-specified saved latent-plus-matched cells; rare GPU argmax differences changed 8--25 of 5,120 entries per saved matched-reference matrix in the fresh inference audit. Fresh scores and the canonical sensitivity inputs are distinguished in the analysis metadata. The OBL Level 4 invocation uses the repository-native BZA0 checkpoint. No old cells were imported into the second construction's fresh grid.
\subsection{Independent construction}
The second construction refits the encoder with seed 2 and reruns a 3,000-iteration three-code search from fitted-prior samples, compared with seed 0 and a 1,000-iteration search from farthest-first initialization originally. It shares the human source and PPO reconstruction seed 1. All three references are reconstructed; none is dropped or replaced.
The new BC control was targeted to the latent suite's average self-play. Realized common-deck means were 19.971 for BC and 19.371 for latent, difference $0.600\;[0.313,0.883]$, so the realized means are not identical. Within-latent XP was $8.751\;[8.507,8.995]$, within-BC XP $19.984\;[19.736,20.221]$, and between-family XP $18.090\;[17.949,18.228]$.

\begin{table}[htbp]
\centering\small
\begin{adjustbox}{max width=\linewidth}
\begin{tabular}{lllll}
\toprule
Pair & I(new) & 95\% CI & Holm p & E(new) \\
\midrule
2k & 0.191 & [-0.027, 0.409] & 0.08684 & 1.505 \\
100k & 1.071 & [0.850, 1.292] & 2.5e-05 & 1.503 \\
Recon. 2k & 0.457 & [0.138, 0.779] & 0.01077 & 2.121 \\
Recon. 2k + OBL & 3.168 & [2.663, 3.672] & 2.5e-05 & 3.131 \\
2k + OBL & 0.456 & [0.158, 0.757] & 0.008985 & 2.144 \\
\bottomrule
\end{tabular}
\end{adjustbox}
\caption{Independent-suite compatibility and easiness. Four of five compatibility effects remain Holm-significant; the 2k interval includes zero.}
\end{table}
\subsection{Rank intervals and planned contrasts}
The original BC middle ranks form an unresolved cluster. Significant suite-by-method contrasts do not imply that every exact point-rank reversal is certain. The two strict reversals against continuous latent NZM/ZM recur, while broad ordering remains similar. Second-suite BC/latent Kendall correlation is 0.872; old/new method suite-gap Spearman correlation across 15 fixed methods is 0.686 (descriptive).

\begin{table}[htbp]
\centering\small
\begin{adjustbox}{max width=\linewidth}
\begin{tabular}{lllllll}
\toprule
Method & BC point rank & BC 95\% rank interval & BC P(top 5) & Latent point rank & Latent 95\% rank interval & Latent P(top 5) \\
\midrule
BR-Latent-Reconstruct + OBL & 2 & [2.0, 2.0] & 1.000 & 1 & [1.0, 1.0] & 1.000 \\
BR-BC-Reconstruct & 1 & [1.0, 1.0] & 1.000 & 2 & [2.0, 2.0] & 1.000 \\
OBL Level 4 & 7 & [5.0, 9.0] & 0.321 & 3 & [3.0, 4.0] & 1.000 \\
BR-Latent-Reconstruct & 4 & [4.0, 4.0] & 1.000 & 4 & [3.0, 5.0] & 1.000 \\
BR-BC + OBL & 3 & [3.0, 3.0] & 1.000 & 5 & [4.0, 5.0] & 1.000 \\
BR-Latent + OBL & 5 & [5.0, 9.0] & 0.220 & 6 & [6.0, 6.0] & 0.000 \\
BR-Latent & 8 & [5.0, 9.0] & 0.072 & 7 & [7.0, 7.0] & 0.000 \\
BR-BC & 6 & [5.0, 9.0] & 0.183 & 8 & [8.0, 8.0] & 0.000 \\
Cts-Latent NZM & 10 & [10.0, 10.0] & 0.000 & 9 & [9.0, 9.0] & 0.000 \\
Cts-Latent ZM & 11 & [11.0, 11.0] & 0.000 & 10 & [10.0, 10.0] & 0.000 \\
BR-BC-Reconstruct + OBL & 9 & [5.0, 9.0] & 0.201 & 11 & [11.0, 11.0] & 0.000 \\
IPPO & 13 & [13.0, 13.0] & 0.000 & 12 & [12.0, 12.0] & 0.000 \\
Other-Play & 12 & [12.0, 12.0] & 0.000 & 13 & [13.0, 13.0] & 0.000 \\
\bottomrule
\end{tabular}
\end{adjustbox}
\caption{Original-suite ranks, bootstrap intervals and top-five probabilities for benchmark-compliant methods.}
\end{table}

\begin{table}[htbp]
\centering\small
\begin{adjustbox}{max width=\linewidth}
\begin{tabular}{llllll}
\toprule
Comparison & D(BC) [95\% CI] & D(latent) [95\% CI] & difference of differences & Holm p & P(joint reversal) \\
\midrule
BR-BC-Reconstruct + OBL vs OBL Level 4 & -0.045 [-0.452, 0.364] & -2.720 [-3.010, -2.430] & 2.675 [2.178, 3.171] & 2.99999e-05 & 0.414 \\
BR-BC-Reconstruct + OBL vs BR-Latent + OBL & -0.062 [-0.387, 0.253] & -2.143 [-2.392, -1.896] & 2.080 [1.679, 2.476] & 2.99999e-05 & 0.353 \\
BR-BC-Reconstruct + OBL vs BR-Latent & -0.018 [-0.349, 0.303] & -1.590 [-1.843, -1.340] & 1.572 [1.171, 1.967] & 2.99999e-05 & 0.461 \\
BR-BC-Reconstruct + OBL vs BR-BC & -0.058 [-0.382, 0.257] & -1.217 [-1.466, -0.972] & 1.159 [0.765, 1.547] & 2.99999e-05 & 0.364 \\
BR-BC-Reconstruct + OBL vs Cts-Latent NZM & 0.839 [0.510, 1.158] & -0.686 [-0.936, -0.441] & 1.525 [1.126, 1.919] & 2.99999e-05 & 1.000 \\
BR-BC-Reconstruct + OBL vs Cts-Latent ZM & 1.134 [0.807, 1.452] & -0.512 [-0.770, -0.260] & 1.646 [1.245, 2.041] & 2.99999e-05 & 1.000 \\
\bottomrule
\end{tabular}
\end{adjustbox}
\caption{Original planned comparisons of BR-BC-Reconstruct + OBL against each named method. Joint reversal probability requires both suite-specific orderings.}
\end{table}

\begin{table}[htbp]
\centering\small
\begin{adjustbox}{max width=\linewidth}
\begin{tabular}{lllll}
\toprule
Method & BC mean & Latent mean & BC rank [95\%] & Latent rank [95\%] \\
\midrule
BR-Latent-Reconstruct + OBL & 20.326 & 18.779 & 2.0 [2.0, 2.0] & 2.0 [1.0, 2.0] \\
BR-BC-Reconstruct & 21.227 & 18.878 & 1.0 [1.0, 1.0] & 1.0 [1.0, 2.0] \\
OBL Level 4 & 18.678 & 17.117 & 8.0 [7.0, 9.0] & 8.0 [8.0, 8.0] \\
BR-Latent-Reconstruct & 19.691 & 17.799 & 4.0 [4.0, 4.0] & 3.0 [3.0, 4.0] \\
BR-BC + OBL & 19.991 & 17.620 & 3.0 [3.0, 3.0] & 4.0 [3.0, 7.0] \\
BR-Latent + OBL & 19.399 & 17.483 & 5.0 [5.0, 5.0] & 6.0 [4.0, 7.0] \\
BR-Latent & 19.009 & 17.599 & 7.0 [6.0, 8.0] & 5.0 [3.0, 6.0] \\
BR-BC & 19.046 & 17.445 & 6.0 [6.0, 7.0] & 7.0 [5.0, 7.0] \\
Cts-Latent NZM & 18.159 & 16.787 & 10.0 [10.0, 10.0] & 9.0 [9.0, 9.0] \\
Cts-Latent ZM & 17.839 & 16.593 & 11.0 [11.0, 11.0] & 10.0 [10.0, 10.0] \\
BR-BC-Reconstruct + OBL & 18.610 & 13.895 & 9.0 [8.0, 9.0] & 11.0 [11.0, 11.0] \\
IPPO & 6.823 & 3.898 & 13.0 [13.0, 13.0] & 13.0 [13.0, 13.0] \\
Other-Play & 9.448 & 4.672 & 12.0 [12.0, 12.0] & 12.0 [12.0, 12.0] \\
\bottomrule
\end{tabular}
\end{adjustbox}
\caption{Second-suite scores and rank intervals for benchmark-compliant methods; 100k methods enter the compatibility audit separately.}
\end{table}

\begin{table}[htbp]
\centering\small
\begin{adjustbox}{max width=\linewidth}
\begin{tabular}{lllllll}
\toprule
Comparison & BC $\Delta$ & Latent $\Delta$ & Suite interaction & Holm p & Joint reversal P & Class \\
\midrule
OBL Level 4 & -0.067 & -3.222 & 3.154 [2.566, 3.748] & 3e-05 & 0.389 & replicated \\
BR-Latent + OBL & -0.789 & -3.588 & 2.799 [2.337, 3.258] & 3e-05 & 0.000 & replicated \\
BR-Latent & -0.398 & -3.704 & 3.305 [2.834, 3.773] & 3e-05 & 0.017 & replicated \\
BR-BC & -0.436 & -3.550 & 3.114 [2.650, 3.571] & 3e-05 & 0.009 & replicated \\
Cts-Latent NZM & 0.452 & -2.892 & 3.344 [2.893, 3.797] & 3e-05 & 0.993 & replicated \\
Cts-Latent ZM & 0.771 & -2.698 & 3.469 [3.008, 3.926] & 3e-05 & 1.000 & replicated \\
\bottomrule
\end{tabular}
\end{adjustbox}
\caption{Second-suite planned comparisons, with BR-BC-Reconstruct + OBL as target. All six suite interactions repeat; only two strict reversals have joint probability at least 0.993.}
\end{table}

\clearpage

\section{Latent Search Diagnostics: Sampling, Clustering, and Finite Search}
\label{app:latent-search-diagnostics}

This appendix explains why the operational object in our pipeline is a compact searched set of latents, not an unbounded cloud of samples from the learned latent distribution. In the limited-data regime, density under the generative model is not a reliable proxy for behavioural usefulness.

\begin{figure}[h]
    \centering
    \includegraphics[width=1.0\linewidth]{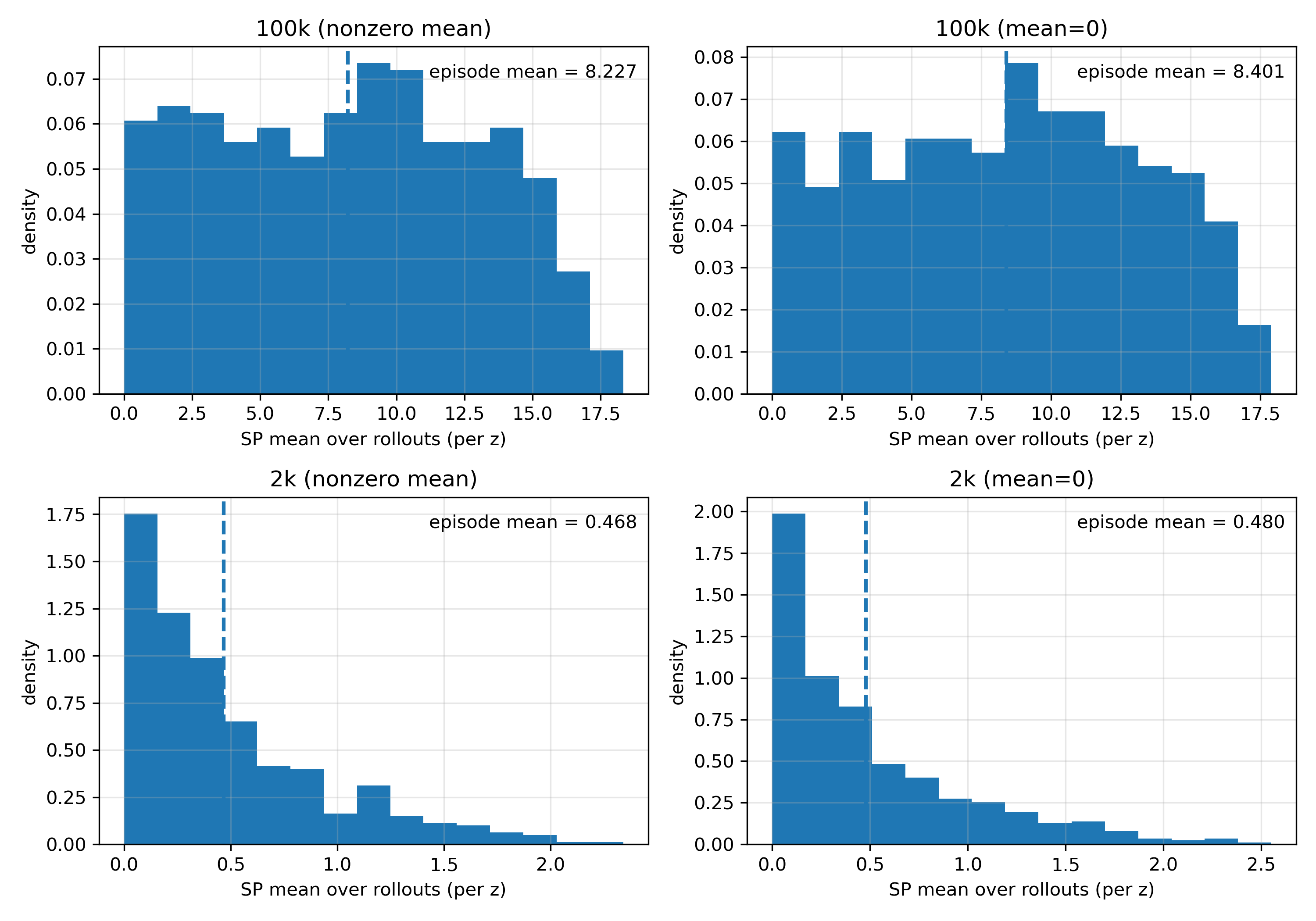}
    \caption{\textbf{Self-play performance distributions induced by continuous Gaussian latent sampling}. Shown are histograms of per-latent self-play means for VAEs trained on 100k (top) and 2k (bottom) human games, under both zero-mean and learned-mean sampling. Dashed lines denote episode-wide means. Continuous sampling frequently yields latents with low competence, particularly in the limited-data regime.}
    \label{fig:continuous_latent_sampling}
\end{figure}

\subsection{Continuous Gaussian sampling baselines}

Here we explore the viability of sampling latents continuously from a Gaussian prior, either at episode start or online during interaction~\citep{liang2024learning}. While simple, this procedure implicitly assumes that high-probability regions under the prior correspond to coherent and coordination-capable partner behaviours. In practice, this assumption often fails, particularly in limited-data regimes.

Figure~\ref{fig:continuous_latent_sampling} visualises the distribution of self-play (SP) performance obtained by sampling latents from a trained VAE and evaluating the decoded policies in self-play. For a VAE trained on 100k human games, sampling from the learned posterior mean yields an episode-wide SP mean of 8.28, while sampling from a zero-mean Gaussian prior yields a slightly higher mean of 8.40. Despite the large dataset, both distributions place substantial mass on low-performing latents.

\subsection{Low-density and low-competence regions}

The effect is even more pronounced in the low-data regime. For a VAE trained on 2k games, continuous sampling produces episode means of 0.468 (nonzero mean) and 0.480 (zero-mean sampling), with the majority of sampled latents decoding to completely nonsensical policies.

These diagnostics indicate that self-play performance is highly non-uniform across the latent space, and that sampling according to the prior---whether centred at zero or at the learned posterior mean---does not reliably recover the coherent coordination modes required for downstream reconstruction and best-response training.

\subsection{Discrete search as operational mode extraction}

In contrast, our discrete latent diversity search identifies a small set of latents whose decoded policies achieve substantially higher and more consistent self-play. For the same 100k-trained VAE, selecting \(M=8\) latents via our procedure yields an average self-play score of 16.18. Due to the reduced data support in the 2k setting, we restrict our diversity search to \(M=4\) latents; nevertheless, the resulting latents achieve an average self-play score of 5.29.

Our discrete latent search can therefore be viewed as an explicit procedure for extracting the small subset of latents that are both operationally viable and structurally distinct, rather than relying on density under the generative model as a proxy for behavioural usefulness.

These diagnostics do not imply that our searched set is an unbiased sample of the human population. They show that naive latent sampling does not reliably recover coherent, executable coordination modes, motivating the explicit competence-and-diversity search used in the main method.

\subsection{K-means versus SP-XP search}

The diagnostics above show that naive continuous latent sampling often fails to
recover coherent decoded policies. We next compare two finite latent-selection
rules. The first is the SP-XP search used in our pipeline: it selects latents whose
decoded policies have high self-play while penalising within-set cross-play. The
second is a simple k-means baseline: we run k-means with \(k=3\) on 10{,}000
per-seat human VAE encodings and use the cluster centres as latent references.

This comparison is a diagnostic of latent-reference selection, not a final proxy
benchmark. All policies in this subsection are raw VAE decoder policies before
PPO+KL reconstruction. Thus, the experiment asks what different selection rules
choose in latent space, rather than how the final reconstructed proxies behave.

The two rules select qualitatively different references. SP-XP search produces
decoded policies that are stronger in self-play and much more mutually
incompatible. Its mean self-play score is 17.34, compared with 15.01 for k-means,
while its within-set cross-play is 2.36, compared with 15.12 for k-means. The
resulting SP--XP gap is 14.98 for SP-XP search and approximately zero for
k-means. Thus, SP-XP search finds references that are playable with themselves
but difficult to mix with one another, whereas k-means selects references that are
nearly interchangeable.

\begin{table}[t]
\centering
\small
\setlength{\tabcolsep}{5pt}
\begin{tabular}{lccc}
\toprule
Selection rule & Mean SP & Within-set XP & SP--XP gap \\
\midrule
SP-XP search & 17.34 & 2.36 & 14.98 \\
K-means      & 15.01 & 15.12 & -0.11 \\
\bottomrule
\end{tabular}
\caption{
\textbf{SP-XP search selects mutually incompatible references, while k-means
selects mutually compatible modal references.}
All policies are raw VAE decoder policies before PPO+KL reconstruction.
}
\label{tab:spxp-vs-kmeans-coordination}
\end{table}

This distinction also appears in direct diversity metrics. The SP-XP set has
larger within-set separation than the k-means set: 39.52 versus 1.81 in
latent-space Mahalanobis distance, 73.34 versus 22.04 in VAE-space symmetric KL,
and 2.70 versus 1.70 in behaviour-statistic symmetric KL. SP-XP search is
therefore the stronger convention-separation mechanism.

For coverage, we use the same fitted-density reverse-KL diagnostic as
Appendix~\ref{app:proxy-suite-diagnostics}: each selected reference defines a component density, and we optimise
mixture weights $\alpha_i$ to minimise
$D(P_{\rm human}\|\sum_i \alpha_i P_i)$.

K-means, however, is the stronger modal-coverage baseline. In behaviour-statistic
space, the reverse-KL coverage of humans is 2.51 for k-means and 2.75 for SP-XP
search. In VAE space, the corresponding values are 20.41 and 31.01. This is
expected: k-means selects references near high-density regions of the encoded
human distribution, while SP-XP search is rewarded for finding references that are
competent but mutually incompatible, even if they lie away from the modal human
regions.

\begin{table}[t]
\centering
\small
\setlength{\tabcolsep}{5pt}
\begin{tabular}{lcc}
\toprule
Reference set & Behaviour 19-d & VAE 32-d \\
\midrule
SP-XP search & 2.75 & 31.01 \\
K-means      & 2.51 & 20.41 \\
All six      & 2.34 & 17.54 \\
\bottomrule
\end{tabular}
\caption{
\textbf{K-means gives better marginal human coverage, but the union is best.}
Entries are reverse KL estimates \(D(P_{\mathrm{human}}\Vert P_{\mathrm{mix}})\);
lower is better.
}
\label{tab:spxp-vs-kmeans-coverage}
\end{table}

The two sets are complementary. The combined six-reference mixture improves
coverage over either set alone, reaching reverse KL 2.34 in behaviour-statistic
space and 17.54 in VAE space. In the optimal behaviour-space mixture, k-means
receives 58\% of the mixture mass and SP-XP receives 42\%, so the improvement is
not simply due to adding unused components.

A tail analysis clarifies the kind of complementarity. In
behaviour-statistic space, among the bottom 10\% of human points by
k-means density, 
the SP-XP mixture is denser for 59.5\% of points, and roughly half
of points in each quartile. In VAE space, among the bottom 10\% of human points by
k-means density, the SP-XP mixture is denser for 70.1\% of points, while this
fraction falls to 7.4\% in the best-covered k-means quartile. The reverse direction
also holds: k-means rescues 90\% of the bottom 10\% by SP-XP density.

Overall, k-means and SP-XP search serve different purposes. K-means is the
stronger baseline for modal human coverage. SP-XP search is the stronger mechanism
for finding competent but mutually incompatible references. This supports our use
of SP-XP as a convention-separation probe, rather than as a claim that SP-XP
dominates clustering as a coverage method.

\section{Policy Reconstruction: Definitions, Assumptions, and Diagnostics}
\label{app:reconstruction-geometry}

This appendix supports the reconstruction-calibration claim. It provides formal definitions, modeling assumptions, and diagnostic evidence supporting the empirical reconstruction claims in Section~\ref{sec:inverse-reconstruction}.
While the main text focuses on the qualitative structure and implications of
KL-regularised reconstruction for AHT-HD, the goal here is to
make explicit the quantities, procedures, and assumptions underlying those claims,
so that they are auditable and reproducible.

In particular, this appendix:
(i) distinguishes which quantities are observable in the AHT-HD setting,
(ii) specifies how calibration references are constructed procedurally,
(iii) defines the normalisation constant $\mathrm{SP}_{\mathrm{norm}}$ across data regimes,
and (iv) presents diagnostic evidence for the existence, stability, and monotonicity
of the reconstruction optimum.
No new claims beyond those in the main text are introduced; in particular, we do not assert a general theorem about all KL-regularised RL operators.

\subsection{Observable and Unobservable Quantities}

In ad-hoc teamwork from offline demonstrations, several objects of interest are fundamentally unobserved.
In particular, the following quantities are not accessible:
\begin{itemize}
    \item generator policies $\pi^{(k)}$ corresponding to individual behavioural modes,
    \item mode identities for individual trajectories.
\end{itemize}

By contrast, the following quantities are directly observable or computable offline:
\begin{itemize}
    \item the offline trajectory dataset $\mathcal D$,
    \item self-play performance of any executable policy,
    \item action-level prediction error when the reference and validation distributions coincide.
\end{itemize}

All fidelity statistics and calibration rules used in our pipeline are functions only
of observable quantities. This constraint is essential in the AHT-HD setting, where
mode labels and generator policies are unavailable at deployment.

\subsection{Calibration Reference Policies}

Amortised calibration relies on a family of reference policies
$\{\pi_{\mathrm{ref}}^{(j)}\}$ constructed without access to generator identities.
In all experiments, calibration references are behavioural cloning (BC) policies
trained on varying amounts of offline data drawn from a fixed distribution.

Varying dataset size induces controlled and monotonic variation in reference quality,
while keeping the underlying data-generating process fixed.
For each reference policy $\pi_{\mathrm{ref}}^{(j)}$, reconstruction is performed by
sweeping the requested KL target $\delta_{\mathrm{tgt}}$ and evaluating
$\mathrm{Rec}_{\mathcal A}(\pi_{\mathrm{ref}}^{(j)}, \delta)$ on a held-out validation set.
The value
\[
\hat{\delta}^{(j)} \in \arg\min_{\delta}
\widehat{\mathrm{Loss}}\!\left(\mathrm{Rec}_{\mathcal A}(\pi_{\mathrm{ref}}^{(j)},\delta)\right)
\]
is recorded as the calibration-selected requested target for that reference.

This yields paired observations
$\{(x(\pi_{\mathrm{ref}}^{(j)}), \hat{\delta}^{(j)})\}$,
which are used to fit a monotone calibration mapping
$m:\mathcal X\rightarrow\mathbb{R}_+,$
where $\mathcal X$ is the range of the chosen offline statistic.
No assumptions are made about the functional form of $m$ beyond monotonicity.

\subsection{Self-Play Normalisation}\label{appendix:sp-gen}

Our self-play-based fidelity statistic may be normalised by a fixed constant
\(\mathrm{SP}_{\mathrm{norm}}\):
\[
x_{\mathrm{sp}}(\pi_{\mathrm{ref}})
=
\frac{\mathrm{SP}(\pi_{\mathrm{ref}})}{\mathrm{SP}_{\mathrm{norm}}}.
\]
The normalisation is used only to put scores on a comparable numerical scale across regimes. The calibration procedure only requires \(x_{\mathrm{sp}}\) to be computable offline and empirically predictive of the best reconstruction radius.

\paragraph{Single-generator data.}
When offline data is generated by a single behavioural mode with known generator
policy (e.g.\ synthetic experiments), $\mathrm{SP}_{\mathrm{norm}}$ is estimated as
the expected return of the generator, computed via dataset averages.

\paragraph{Heterogeneous population data.}
When offline data arises from a heterogeneous population with unobserved modes, individual generator policies are not identifiable.
In this case, we define $\mathrm{SP}_{\mathrm{norm}}$ as a normalisation factor (e.g. the average self-play return of the offline dataset, corresponding to the expected return of the mixture policy $\pi_{\mathrm{mix}}$ that generated the data).

\paragraph{Mode-specific references from heterogeneous data.}
When reconstructing references intended to approximate a single behavioural mode
extracted from heterogeneous data (e.g.\ latent-conditioned references in the human
Hanabi experiments), we continue to normalise by the dataset-average self-play return.

The choice of \(\mathrm{SP}_{\mathrm{norm}}\) affects the scale of \(x_{\mathrm{sp}}\), not the ordering of references within a regime. Since the calibration map \(m\) is fitted empirically, any fixed positive normalisation constant gives an equivalent one-dimensional statistic up to rescaling.

\subsection{Fidelity Statistics and Applicability}\label{appendix:fidelity-statistics-and-applicability}

When the reference distribution matches the validation distribution
(e.g.\ BC references evaluated on held-out data from the same source),
reference fidelity can also be measured using held-out action prediction accuracy.
In such settings, accuracy-based fidelity often yields tighter monotone fits.

\begin{figure}[t]
  \centering
  \includegraphics[width=0.9\linewidth]{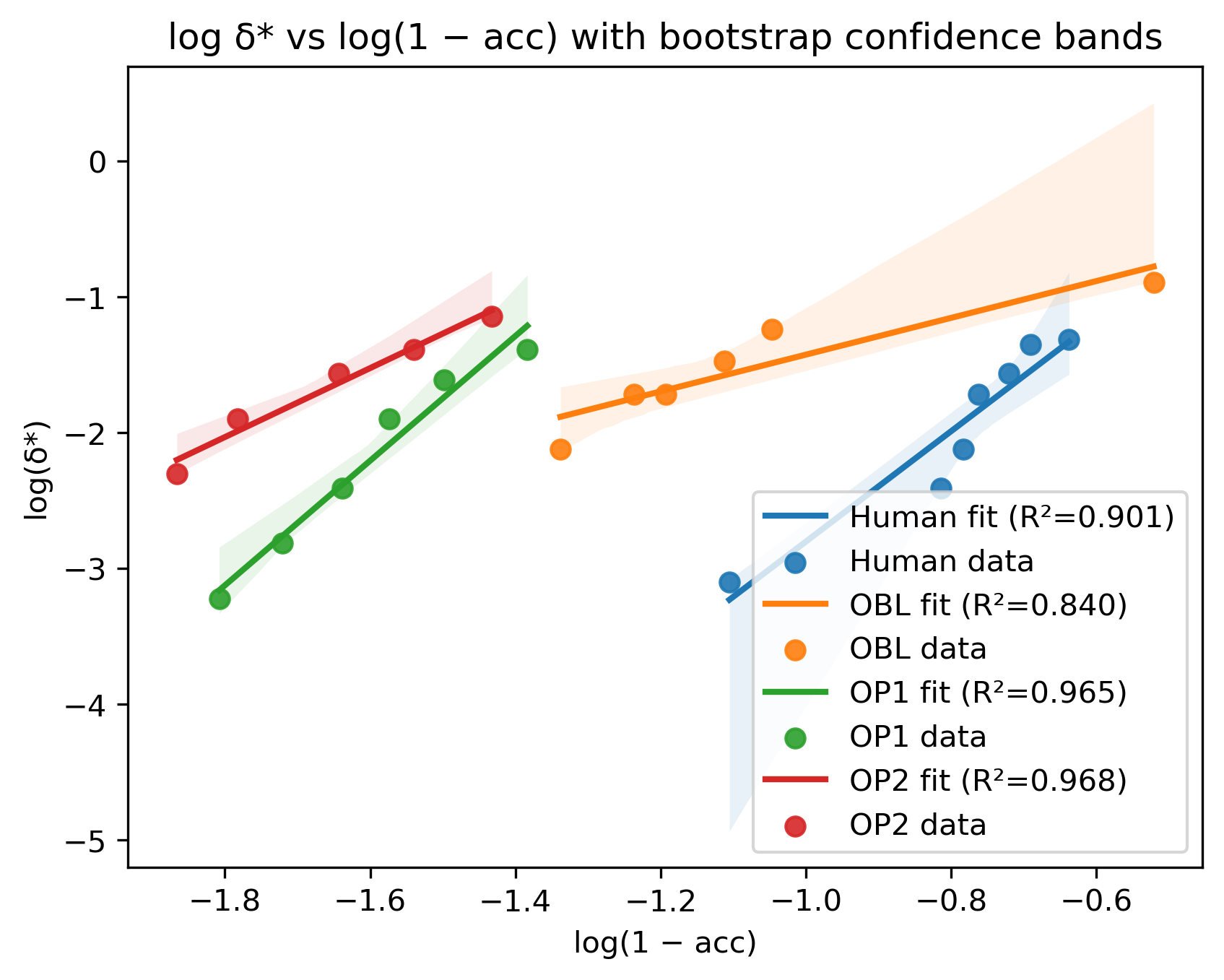}
  \caption{
  Optimal regularisation strength as a function of action prediction error.
  The same monotone geometry is observed as with self-play-based fidelity.
  }
  \label{fig:monotone_acc}
\end{figure}

\begin{figure*}[t]
  \centering
  \begin{minipage}[t]{0.5\textwidth}
    \centering
    \includegraphics[width=\linewidth]{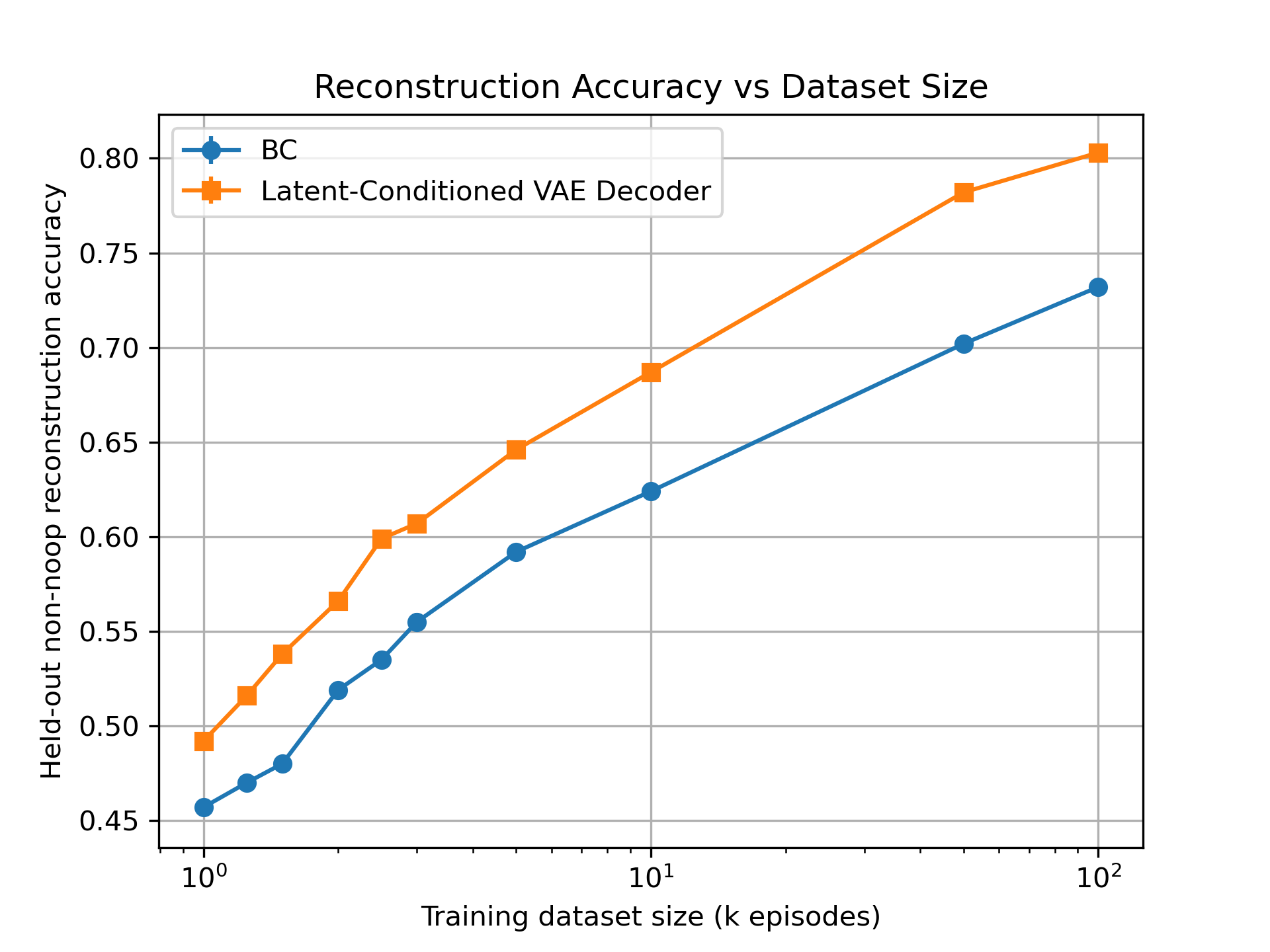}
  \end{minipage}\hfill
  \begin{minipage}[t]{0.5\textwidth}
    \centering
    \includegraphics[width=\linewidth]{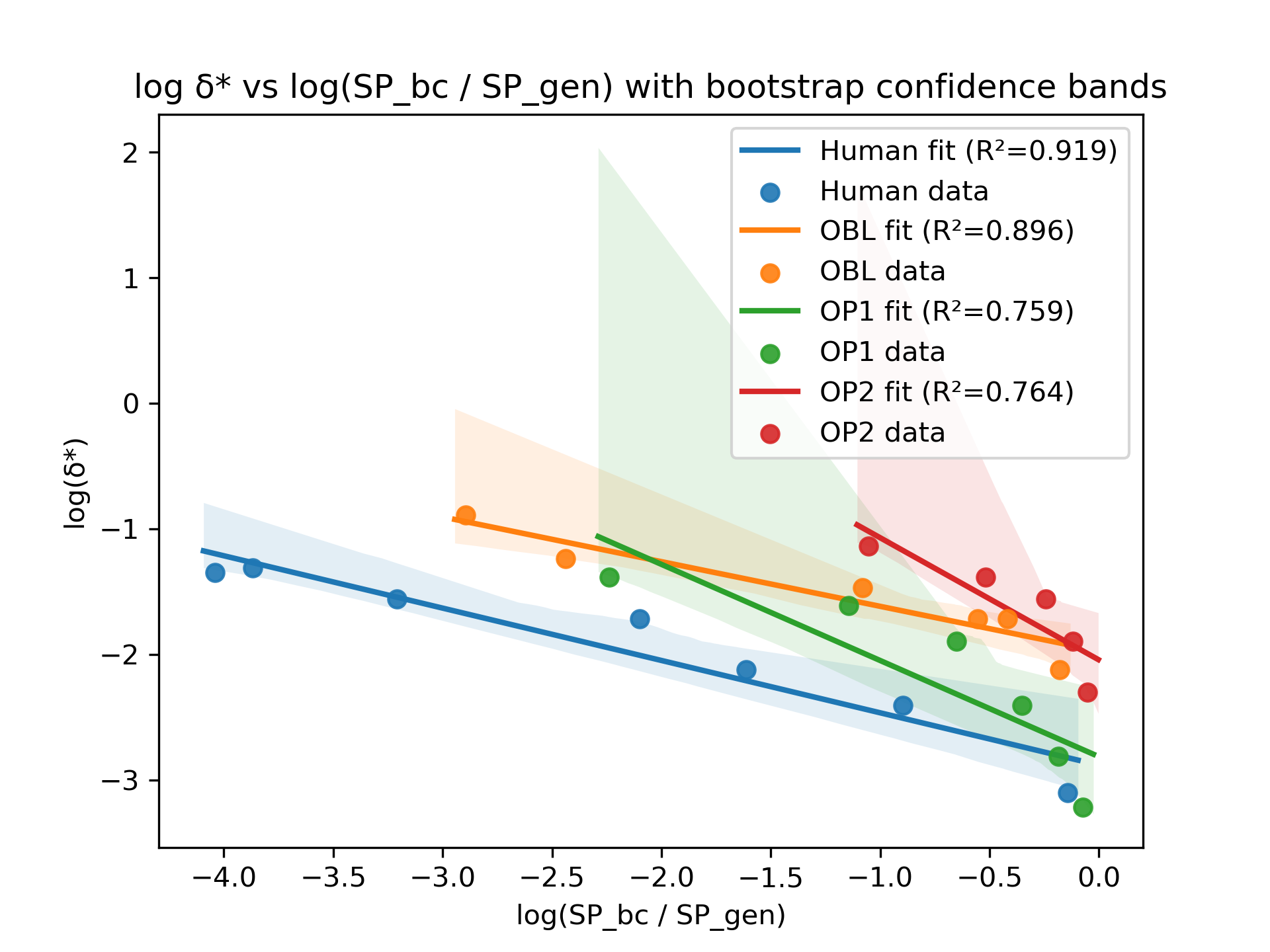}
  \end{minipage}
  \caption{\textbf{Latent modeling and KL calibration.} \textbf{Left:} latent-conditioned decoding outperforms BC on held-out non-noop prediction. Error bars (tiny) are s.e.m. from sampling only. \textbf{Right:} optimal KL radius \(\delta^\star\) varies monotonically with reference fidelity across human and synthetic references.}
  \label{fig:main_results_pair}
  \vspace{0pt}
\end{figure*}

However, accuracy-based measures are not meaningful when reconstructing single-mode references using validation data drawn from a heterogeneous mixture, since the cross-entropy between a single-mode policy and mixed data does not measure fidelity to that single mode. For this reason, self-play-based fidelity is used throughout the AHT-HD pipeline when reconstructing latent-conditioned references, as it remains well-defined and observable across regimes. When reconstructing BC on heterogeneous data, both fidelity measures are available; empirically,
they induce the same monotone reconstruction geometry (up to monotone reparameterisation) when both are applicable (Figures~\ref{fig:main_results_pair} and~\ref{fig:monotone_acc}).

\subsection{Diagnostic Evidence for Reconstruction Geometry}

This section presents diagnostic evidence validating that KL-regularised
reconstruction induces a well-conditioned one-dimensional optimisation problem.
For a fixed reference policy $\pi_{\mathrm{ref}}$, reconstruction quality is plotted
as a function of the requested KL target $\delta_{\mathrm{tgt}}$.

\begin{figure}
    \centering
    \includegraphics[width=0.9\linewidth]{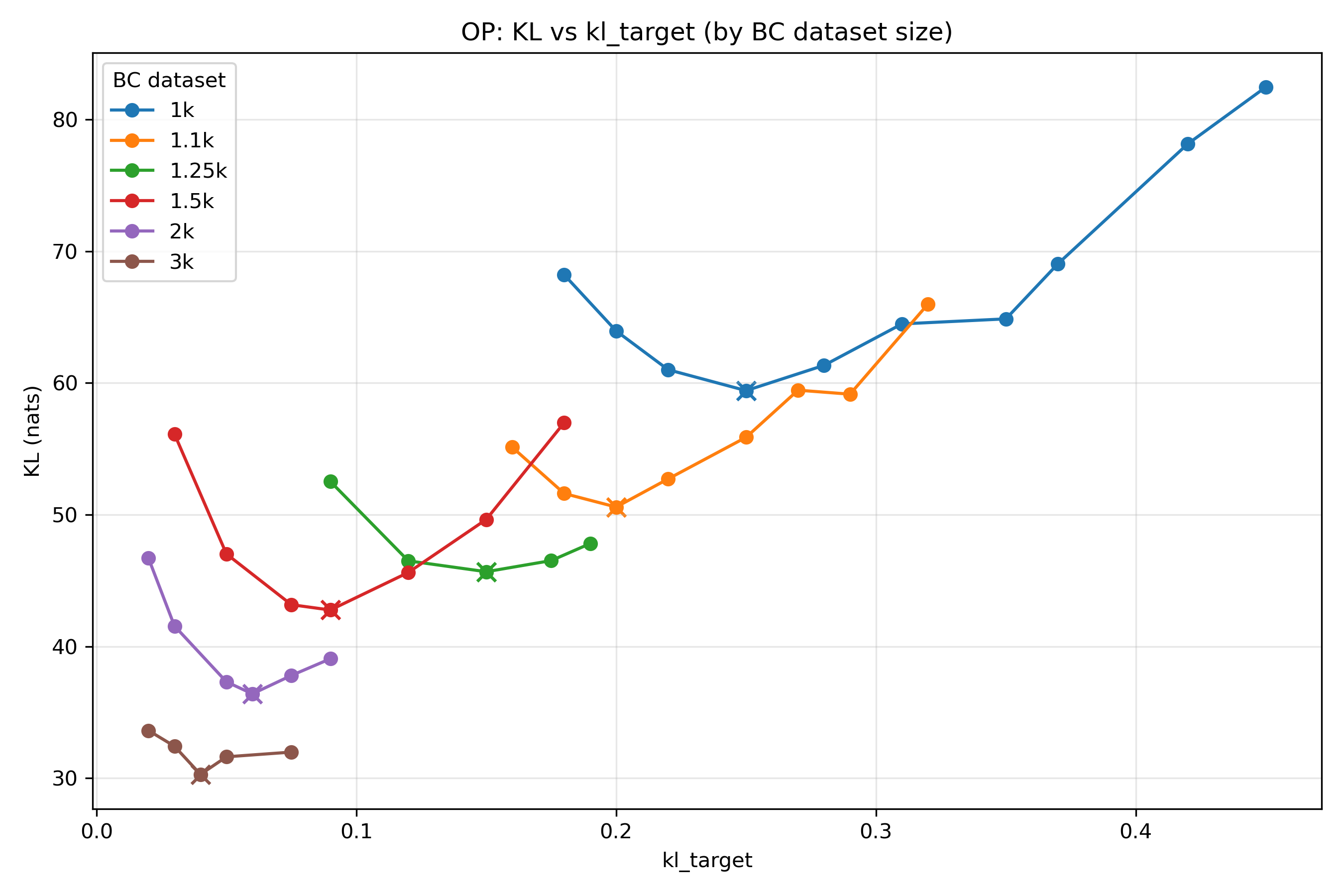}
    \caption{
\textbf{Reconstruction diagnostics under KL sweeps.}
Reconstruction loss as a function of the KL target $\delta$.
Each curve corresponds to a fixed reference policy trained from a given dataset size.
Across references and regimes, reconstruction loss exhibits a single, stable minimum,
indicating a well-conditioned reconstruction geometry.
}

    \label{fig:op_delta_sweep}
\end{figure}

\begin{figure}
    \centering
    \includegraphics[width=0.9\linewidth]{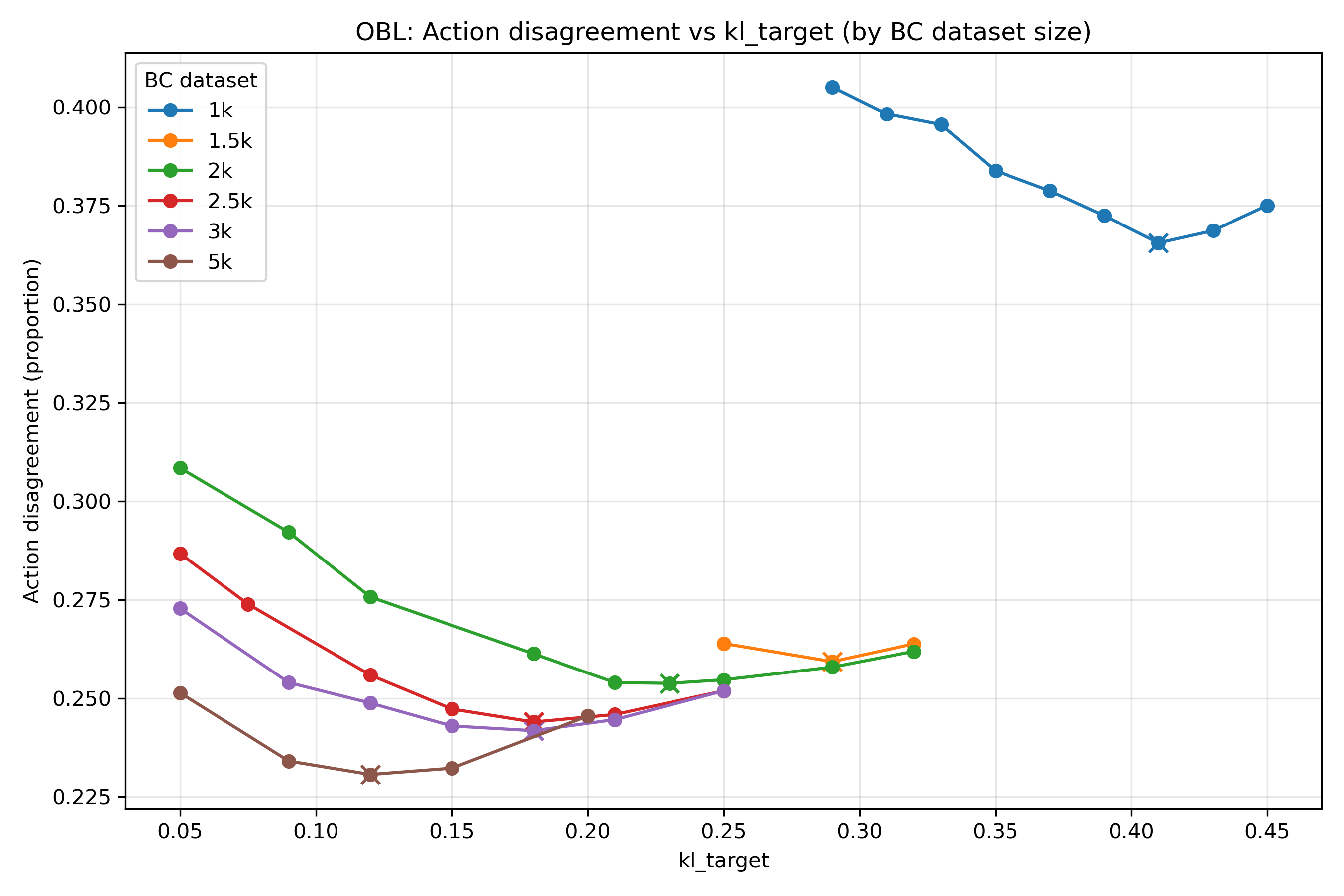}
    \caption{
\textbf{Reconstruction diagnostics under KL sweeps.}
Reconstruction loss as a function of the KL target $\delta$.
Each curve corresponds to a fixed reference policy trained from a given dataset size.
Across references and regimes, reconstruction loss exhibits a single, stable minimum,
indicating a well-conditioned reconstruction geometry.
}

    \label{fig:obl_delta_sweep}
\end{figure}

\begin{figure}
    \centering
    \includegraphics[width=0.9\linewidth]{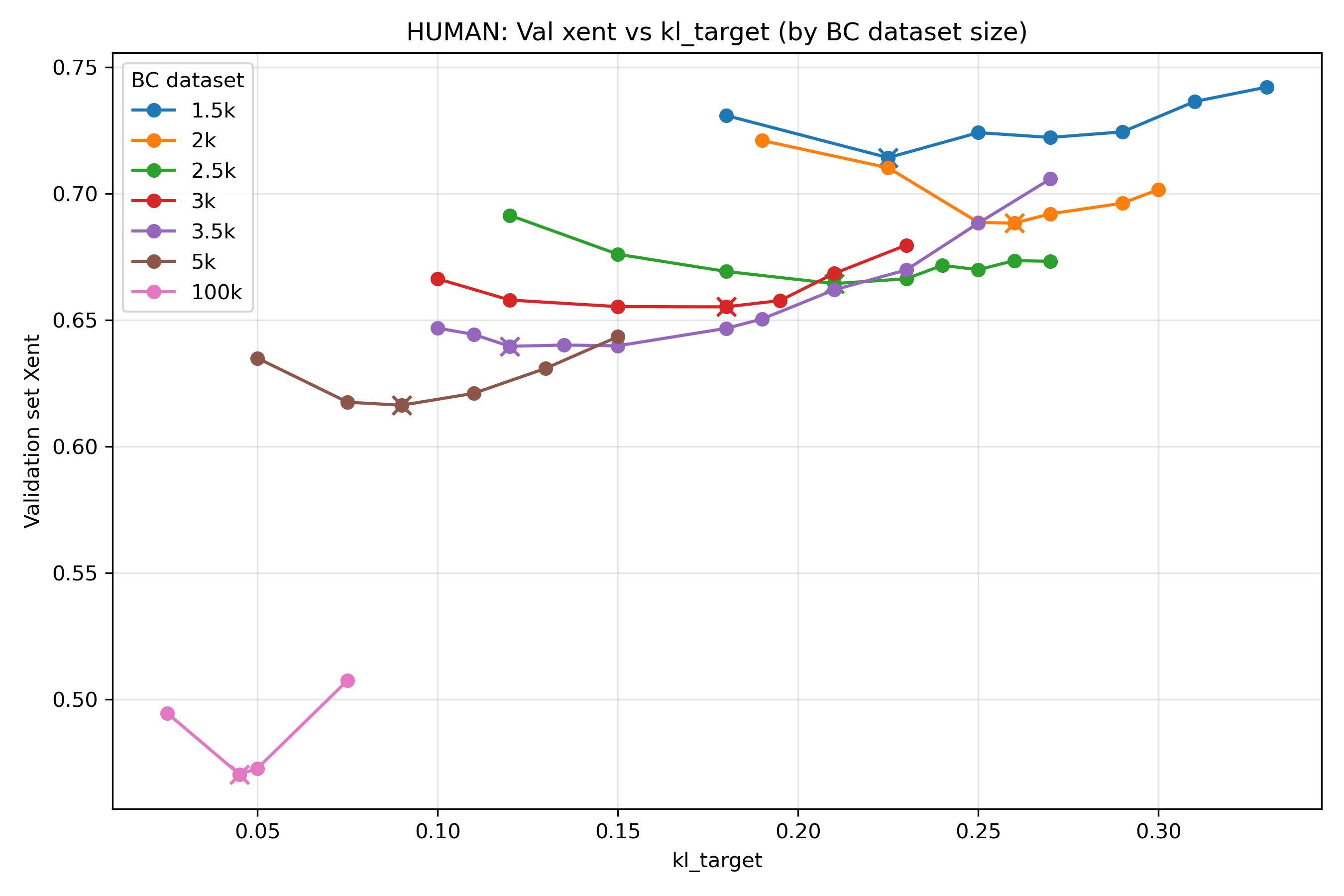}
    \caption{
\textbf{Reconstruction diagnostics under KL sweeps.}
Reconstruction loss as a function of the KL target $\delta$.
Each curve corresponds to a fixed reference policy trained from a given dataset size.
Across references and regimes, reconstruction loss exhibits a single, stable minimum,
indicating a well-conditioned reconstruction geometry.
}

    \label{fig:human_delta_sweep}
\end{figure}

Figures~\ref{fig:op_delta_sweep},~\ref{fig:obl_delta_sweep}, and~\ref{fig:human_delta_sweep}
show sweeps over $\delta$ for references derived from:
(i) single-generator synthetic policies (OP),
(ii) structured synthetic policies (OBL), and
(iii) heterogeneous human data.

Across all regimes, reconstruction loss exhibits a single, well-defined minimum.
This minimum is stable across nearby $\delta$ values and persists as reference
quality varies.
These diagnostics indicate that the reconstruction problem is empirically
well-conditioned independently of population heterogeneity.

We emphasise that these results are diagnostic rather than theoretical guarantees,
and are scoped to the policy classes, optimisation procedure, and environments studied here.

\subsection{Iterated Two-Lever Game}\label{appendix:lever-game}

We also empirically inspect the reconstruction geometry in a challenging \emph{iterated two-lever game}. This game is challenging: current general-purpose ZSC methods, such as \citet{hu2020other} and
\citet{hu2021off}, do not reliably discover the optimal human-compatible random-then-lock solution
defined below.

The purpose of this experiment is not to introduce a new benchmark, but to isolate the geometry of reconstruction from the complexities of heterogeneous human data and large Dec-POMDPs.

\paragraph{Environment.}
At each round $t \in \{1,\dots,T\}$, the two players simultaneously choose actions
$a_t^1, a_t^2 \in \{0,1\}$.
They receive reward
\[
r_t = \mathbf{1}\{a_t^1 = a_t^2\},
\]
and the episode terminates after $T$ rounds. Throughout this appendix we use $T=8$.
A history at round $t$ is
\[
h_t = \big((a_1^1,a_1^2),\dots,(a_{t-1}^1,a_{t-1}^2)\big) \in (\{0,1\}^2)^{t-1}.
\]

We study Other-Play (OP) \citep{hu2020other} symmetry under the action-label group
\[
G = \{\mathrm{id}, \mathrm{flip}\},
\]
where $\mathrm{flip}$ swaps labels $0 \leftrightarrow 1$. At episode start, each local policy independently samples one symmetry $g \in G$, applies it to its observation history, acts in local coordinates, and maps its local action back to environment coordinates.

\paragraph{Generator policy.}
Let $\pi_{\mathrm{gen}}$ denote the \emph{random-then-lock} form. That is, define
\[
\tau(h_t) =
\min\{s < t : a_s^1 = a_s^2\},
\]
with $\tau(h_t)=\infty$ if no previous round has matched, and when $\tau(h_t)<\infty$, define the matched lever
\[
m(h_t) = a_{\tau(h_t)}^1 = a_{\tau(h_t)}^2.
\]
Then $\pi_{\mathrm{gen}}$ is defined by
\[
\pi_{\mathrm{gen}}(a_t=0 \mid h_t)
=
\pi_{\mathrm{gen}}(a_t=1 \mid h_t)
=
\tfrac12,
\qquad \text{if } \tau(h_t)=\infty,
\]
and
\[
\pi_{\mathrm{gen}}(a_t=m(h_t)\mid h_t)=1,
\qquad \text{if } \tau(h_t)<\infty.
\]
That is, before the first coordinated match, the policy is uniform; after the first match, it deterministically repeats the matched convention for the remainder of the episode.

\paragraph{Behavioural cloning references.}
For each dataset size $N$, we generate $N$ trajectories from $\pi_{\mathrm{gen}}$ and train a behavioural cloning reference policy $\pi_{\mathrm{BC}}^{(N,s)}$, where $s$ indexes the BC seed. These references induce a family of reconstruction problems of varying difficulty, with smaller $N$ corresponding to poorer anchors.

\paragraph{Exact reconstruction loss.}
Because the generator is known, we can evaluate reconstruction exactly. For any candidate policy $\pi$, define the generator-occupancy-weighted reconstruction loss
\[
\mathcal{L}_{\mathrm{rec}}(\pi)
:=
\sum_{h} d_{\pi_{\mathrm{gen}}}(h)\,
\mathrm{KL}\!\left(
\pi_{\mathrm{gen}}(\cdot \mid h)\,\|\,\pi(\cdot \mid h)
\right),
\]
where $d_{\pi_{\mathrm{gen}}}(h)$ is the exact occupancy measure over histories induced by $\pi_{\mathrm{gen}}$.
This is the synthetic analogue of the held-out cross-entropy criterion used in the mixture-data regime of Section~4.2.

We also define the reference gap
\[
x(\pi_{\mathrm{ref}})
:=
\mathcal{L}_{\mathrm{rec}}(\pi_{\mathrm{ref}})
=
\sum_h d_{\pi_{\mathrm{gen}}}(h)\,
\mathrm{KL}\!\left(
\pi_{\mathrm{gen}}(\cdot \mid h)\,\|\,\pi_{\mathrm{ref}}(\cdot \mid h)
\right),
\]
which plays the role of an exactly observable BC-quality statistic.

\paragraph{Optimal shell and monotone calibration.}
For each fixed reference policy $\pi_{\mathrm{ref}}$, define the reconstruction-optimal shell
\[
\delta^\star(\pi_{\mathrm{ref}})
\in
\arg\min_{\delta \ge 0}
\mathcal{L}_{\mathrm{rec}}\!\left(
\operatorname{Rec}_{A,\beta}(\pi_{\mathrm{ref}},\delta)
\right),
\]
where
\[
\operatorname{Rec}_{A,\beta}(\pi_{\mathrm{ref}},\delta) = \max_{\pi}\;
J_{\mathrm{OP}}(\pi)
-
\beta\big(\mathbb{E}_{h \sim d_{\pi}}
\left[
\mathrm{KL}\!\left(
\pi_{\mathrm{ref}}(\cdot \mid h)\,\|\,\pi(\cdot \mid h)
\right)
\right]-\delta\big)^2,
\]
We then examine the relation between $\delta^\star(\pi_{\mathrm{ref}})$ and the reference gap $x(\pi_{\mathrm{ref}})$.
Because both quantities are exactly observable in this setting, the lever game provides a clean diagnostic of the monotone-calibration hypothesis studied in the main text.

\paragraph{Findings.}

\begin{figure}[H]
    \centering
    \includegraphics[width=0.9\linewidth]{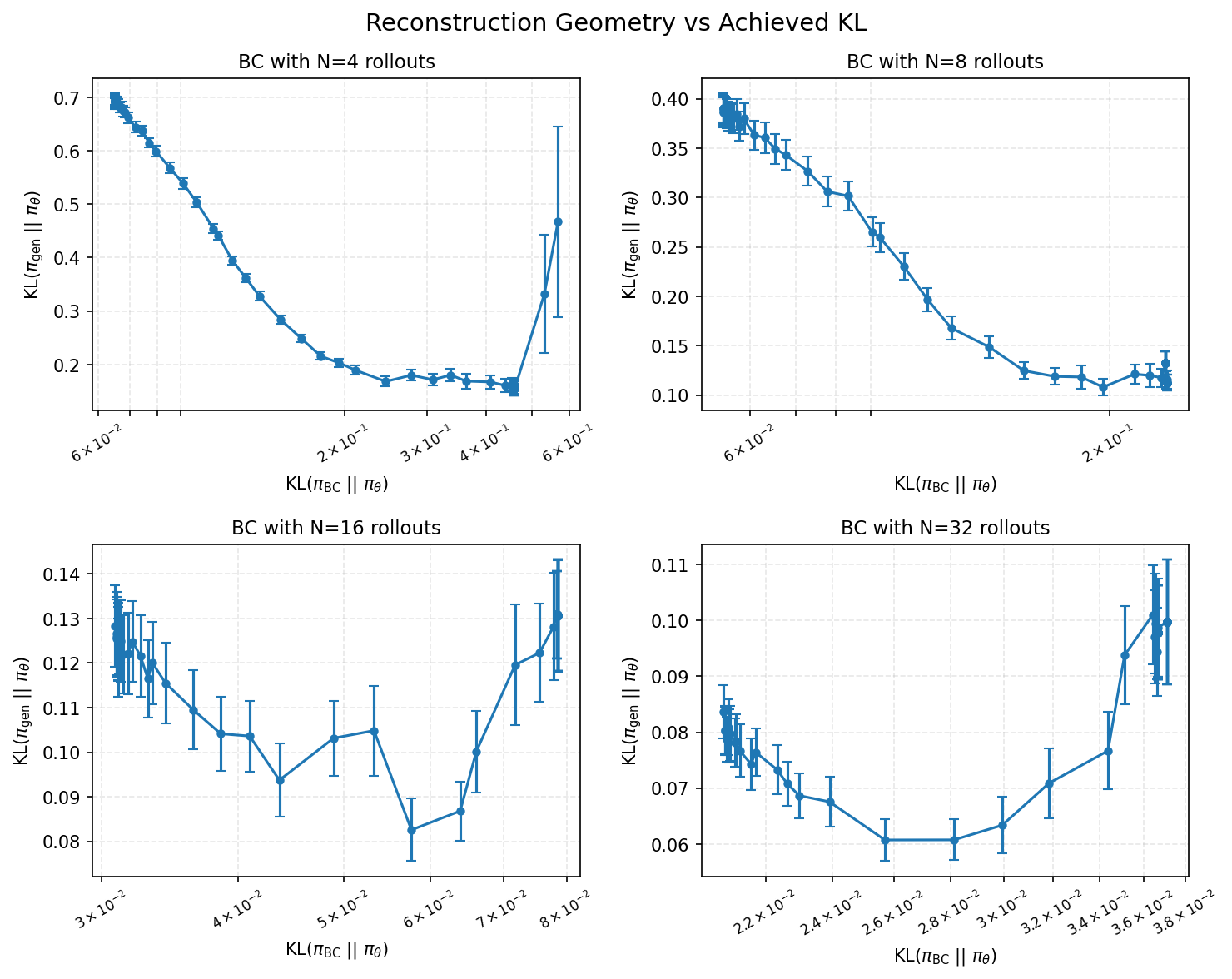}
    \caption{\textbf{Exhibition of Unimodality in Optimal KL Target}, across differing BC references in the iterated two-lever game. Error bars indicate spread across reconstruction run seeds.}
    \label{fig:lever_eqkl_geometry}
\end{figure}

\begin{figure}[H]
    \centering
    \includegraphics[width=0.9\linewidth]{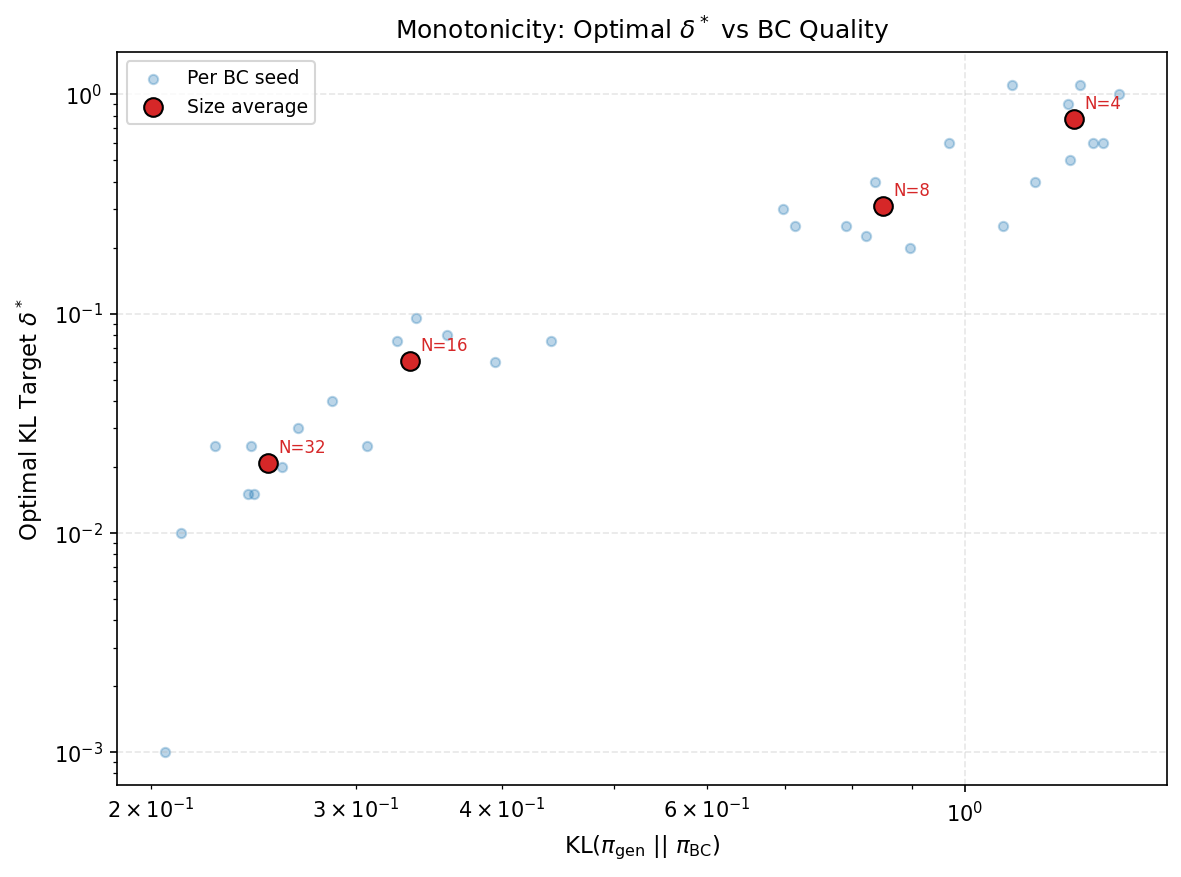}
    \caption{\textbf{Monotonic trend between BC reference fidelity and Optimal KL Target}, demonstrated for the iterated two-lever game.}
    \label{fig:lever_eqkl_monotonicity}
\end{figure}

Figure~\ref{fig:lever_eqkl_geometry} plots exact reconstruction loss against achieved anchor KL for BC references trained from datasets of increasing size. For the BC reference trained with $8$ rollouts, the right arm is shallower, but the curve remains single-modal with a well-defined minimiser.

Figure~\ref{fig:lever_eqkl_monotonicity} plots the reconstruction-optimal shell $\delta^\star$ against the BC reference gap $x(\pi_{\mathrm{BC}})$.
We observe a clear monotone relationship: poorer BC references require larger deviation from the anchor, whereas better references are optimally reconstructed at smaller shells.
This mirrors the monotone calibration pattern reported in the main text.

\subsection{Limitations}
We expect calibration transfer to fail when the offline reference-quality statistic is no longer monotone with the KL radius that best preserves the intended behaviour while improving rollout performance. This can happen, for example, if the latent reference is far outside the calibration family.

The calibration procedure is deliberately empirical. We do not assume that a
fixed reference-KL radius has the same behavioural meaning across anchors,
domains, or reference qualities. The same numerical KL can correspond to
different behavioural changes depending on the entropy of the reference policy,
the support of plausible conventions, and the reward landscape induced by
self-play. We therefore treat the calibration curve as a measured property of
the reconstruction operator for a given reference family. Its role is to choose
a fidelity-preserving reconstruction radius from offline reference-quality
statistics, not to provide a universal KL-to-human-likeness guarantee or to tune
proxy performance on the downstream evaluation suite.

\paragraph{Fitting and access.}
The calibration audit uses nonincreasing monotone piecewise-linear interpolation, enforcing monotonicity by pooled-adjacent-violators and clamping outside the fitted range. Full-corpus fitted maps are restricted benchmark artifacts; the current reproducibility materials retain calibration point sets and applied targets but do not independently regenerate the exact historical self-play-map outputs. Benchmark-compliant agent calibration uses only permitted training data. The original latent evaluation proxies request targets 0.064, 0.064 and 0.064; the second construction requests 0.064, 0.064 and 0.065. These are distinct from achieved rollout KL.

\section{Hyperparameters, Architectures, and Implementation Details}
\label{app:hyperparameters}

This appendix provides implementation details for reproducibility. The conceptual role of the proxy families and the benchmark-sensitivity analysis is documented in Appendices~\ref{app:proxy-suite-diagnostics} and \ref{app:suite-dependence}; here we specify architectures, optimisation procedures, and hyperparameters.

Here we discuss our technical setup, for reproducibility of the documented results.

Public code and usage instructions are available at \url{https://github.com/bold-lab-ai/aht-hd}.

We build on the open-sourced AH2AC2 codebase for (i) behavioural cloning (BC) baselines and
(ii) best-response (BR) training against fixed BC partner models.
We extend the codebase to support: (a) learning latent-variable partner models (VAEs) from offline demonstrations,
(b) set-level search over learned latent spaces, (c) KL-regularised reinforcement learning (RL+KL) as a reconstruction operator within a controlled KL budget,
and (d) BR training against (latent-conditioned) decoded policies and reconstructed RL+KL policies.
All training is performed in JAX/Flax, using \texttt{optax} optimisers and the \texttt{jaxmarl} Hanabi environment \citep{rutherford2024jaxmarl} implementation used by AH2AC2.

\subsection{Proxy and training-partner provenance.}
Table~\ref{tab:proxy-provenance} summarises the data sources and suite-size choices used for the evaluation proxies, training partners, and diagnostic audits. The important distinction is that evaluation proxies are held-out test partners, while benchmark-compliant methods train only on the benchmark-permissible 2k human games.

\begin{table}[h]
\centering
\small
\setlength{\tabcolsep}{4pt}
\renewcommand{\arraystretch}{1.1}
\begin{tabularx}{\linewidth}{@{}Y c Y Y@{}}
\toprule
Object & Data source & Size & Role \\
\midrule
BC evaluation proxies $P_{\mathrm{BC}}^{\mathrm{eval}}$
& full private human corpus
& 2 proxies
& Held-out BC-derived test partners used in Table~\ref{tab:crossplay_main}. \\

Latent evaluation proxies $P_{\mathrm{latent}}^{\mathrm{eval}}$
& full private human corpus
& $M=3$
& Held-out latent test partners used in Table~\ref{tab:crossplay_main}. The search is run directly with $M=3$; these proxies are not selected from a larger $M=8$ pool. \\

BR-BC training partners
& benchmark-permissible 2k human games
& 1 BC reference
& Training partners for benchmark-compliant BR-BC methods. \\

BR-Latent training partners
& benchmark-permissible 2k human games
& $M=4$
& Training partners for benchmark-compliant BR-Latent methods. \\

Full-corpus BR analysis partners
& full private human corpus
& BC and $M=8$ latent partners
& Auxiliary appendix analysis of non-benchmark-permissible BR methods; not used to generate evaluation proxies. \\

H-Group audit latents
& benchmark-permissible 2k human games
& $M=4$
& Convention-signature diagnostic using the same reconstructed latents as the benchmark-permissible BR-Latent-Reconstruct partners; kept separate from the hidden evaluation proxies. \\

Behaviour-statistic coverage proxies
& full private human corpus
& 2 BC + 3 latent
& Same proxy families as Table~\ref{tab:crossplay_main}; used only for post-hoc coverage diagnostics. \\
\bottomrule
\end{tabularx}
\caption{
\textbf{Proxy and training-partner provenance.}
The ``benchmark-compliant'' label applies to the evaluated methods, not to the held-out evaluation proxies. The latent evaluation suite is constructed directly with $M=3$ as the suite-size hyperparameter. The $M=8$ latent population is used only for auxiliary full-corpus BR analyses, not to generate or filter the evaluation proxies.
}
\label{tab:proxy-provenance}
\end{table}

\subsection{VAE Training}\label{appendix:vae-training}

\paragraph{Models Trained.}
We train three variants of a latent-variable policy model:
\begin{enumerate}
    \item \textbf{Unregularised VAE:} standard ELBO training with the masking probabilities set to zero.
    \item \textbf{Masked VAE:} identical architecture and objective, but the encoder input is stochastically corrupted by structured masking.
    \item \textbf{Mixture Masked VAE:} the masked VAE trained on a mixture of human and OBL datasets with controlled human oversampling.
\end{enumerate}
All variants share the same encoder/decoder backbone, KL controller, and optimiser.

\paragraph{Architecture.}
The model is a \emph{policy VAE} that encodes a seat-local trajectory into a single latent and decodes an autoregressive policy:
\begin{itemize}
    \item \textbf{Encoder:} a per-timestep MLP $g_\phi$ producing Gaussian parameters, aggregated into a single episode latent by mean pooling over time. The encoder input is $o_t$; in masked variants it is the corrupted observation $\tilde{o}_t$.

    \item \textbf{Latent:} $z\in\mathbb{R}^{d}$ with $d=32$.
    \item \textbf{Decoder:} a multi-layer LSTM policy (the same \texttt{MultiLayerLstm} module used in our BC baselines),
    conditioned by concatenating $z$ to each timestep’s observation.
    The decoder outputs action logits over the 21-action space, trained by cross-entropy on the demonstrated actions.
\end{itemize}

\paragraph{Objective and KL Controller.}
We minimise the negative ELBO:
\begin{align*}
\mathcal{L} \;&=\; \underbrace{\mathbb{E}\big[-\log p_\phi(a_{1:T}\mid o_{1:T}, z)\big]}_{\text{reconstruction (CE)}} \;\\&+\;
\beta\,\underbrace{\mathrm{KL}\big(q_\phi(z\mid \tilde{\tau})\,\|\,\mathcal{N}(0,I)\big)}_{\text{information budget}},
\end{align*}
where $\tilde{\tau}$ denotes the (optionally) corrupted encoder input.
Rather than fixing $\beta$, we use an adaptive controller to maintain a target KL of approximately one nat per latent dimension
(\texttt{target\_kl}=32 for $d=32$).
At each update step we adjust $\beta$ multiplicatively:
\[
\beta \leftarrow \mathrm{clip}\!\left(\beta\cdot\exp\!\left(\eta_\beta\frac{\mathrm{KL}-\mathrm{KL}_\text{target}}{\mathrm{KL}_\text{target}}\right),\, \beta_{\min},\, \beta_{\max}\right),
\]
with adaptation rate $\eta_\beta=0.05$, and clipping bounds $\beta_{\min}=10^{-4}$, $\beta_{\max}=5.0$. Across all VAE training runs, we find that the target KL of 32 is quickly reached and maintained throughout training under this optimisation scheme.

\paragraph{Optimisation.}
We use:
\begin{itemize}
    \item AdamW \citep{loshchilov2017decoupled} with weight decay $10^{-4}$;
    \item linear learning-rate decay from $5\times 10^{-3}$ to $10^{-4}$ over 100 epochs;
    \item gradient clipping with global norm 1.0;
    \item batch size 128.
\end{itemize}

\paragraph{Encoder Masking Regularisation.}
For the masked VAE variants, we apply structured corruption \emph{only} to the encoder’s observation stream at training time;
the decoder always conditions on the uncorrupted observation stream.
Masking is applied independently across timesteps and batch elements and respects the Hanabi feature structure:
\begin{itemize}
    \item \textbf{Other-hand:} drop whole card blocks (5 blocks of 25 dims) with probability $p_\text{hand\_card}=0.10$.
    \item \textbf{Discards:} drop whole colour blocks (5 blocks of 10 dims) with probability $p_\text{discards\_colour}=0.10$.
    \item \textbf{Last-action:} drop the entire last-action block with probability $p_\text{LA\_block}=0.70$, and additionally drop subfields
    corresponding to revealed attributes with probability $p_\text{LA\_reveal}=0.50$ and the revealed card identity with probability $p_\text{LA\_card}=0.30$.
    \item \textbf{Belief:} slot dropout over the 10 belief slots (35 dims each) with probability $p_\text{belief\_slot}=0.50$.
\end{itemize}
This corruption is designed to make encoding brittle, episode-specific cues expensive under a fixed KL budget, biasing $z$ toward stable conventions.

The above dropout probabilities were chosen without hyperparameter tuning. They were set based on qualitative intuition about which observation components are likely to contain episode-specific cues that make decoding actions easier under limited data. Emphasising corruption of these components increases the relative cost of encoding brittle, instance-level information under a fixed KL budget, encouraging latents to capture more stable, reusable conventions.

Mask samples are treated as exogenous randomness: we do not differentiate through the sampling operation; gradients propagate through the masked forward pass.

The masking probabilities should be read as a fixed
structured-corruption design choice rather than as tuned hyperparameters. We did
not select them by downstream proxy-suite coverage, Table~\ref{tab:crossplay_main}
rank changes, or reconstruction performance. Their role is to instantiate the
mechanism tested in Section~\ref{sec:experiments}: making high-variance,
episode-local cues less reliable to the encoder while keeping the decoder target
unchanged. The unregularised VAE ablation in Table~\ref{tab:cross_episode_transfer} is therefore
the primary test of the masking intervention: at the same latent KL budget, masking
hurts same-episode reconstruction but improves cross-episode transfer, which is the
direction predicted if the latent is less dominated by trajectory-specific details.

We have not performed a full sensitivity analysis over the individual block-dropout
rates. Consequently, we do not claim that the reported probabilities are optimal,
nor that the same values should be reused unchanged in other domains. The claims
in this paper use a single pre-fixed masked encoder as part of a fixed proxy-suite
construction pipeline. A broader study of mask-strength robustness, for example a
coarse grid over last-action and belief-slot corruption, would be useful future work
for turning the masked encoder into a separately optimised representation-learning
method.

\subsection{Mixture Training with Human Oversampling}
\label{appendix:mixture-training}

\paragraph{Motivation.}
Offline human demonstrations are scarce and cover a limited portion of the state--action space.
At the same time, zero-shot coordination policies such as Off-Belief Learning (OBL) \citep{hu2021off} provide a principled, synthetically generated prior.
We therefore augment human datasets with OBL-generated trajectories during imitation learning,
while explicitly controlling the influence of synthetic data to avoid washing out human-specific
behaviour.

This mixture-training strategy is applied \emph{both} to latent-variable partner models (VAEs) and to behavioural cloning (BC) baselines.

\paragraph{Datasets.}
Let $\mathcal{D}_{\mathrm{H}}$ denote the offline human dataset provided by AH2AC2, and
$\mathcal{D}_{\mathrm{OBL}}$ a large corpus of OBL rollouts generated independently.
All mixture-trained models use $\mathcal{D}_{\mathrm{H}}$ for validation and model selection.

\paragraph{Mixed-Batch Construction.}
During training, each minibatch consists of a fixed number of human and OBL episodes:
\[
k_h = \lfloor \texttt{human\_frac} \times B \rfloor,
\qquad
k_o = B - k_h,
\]
where $B$ is the batch size.
Human episodes are scarce signal and are therefore oversampled relative to their dataset size.

Human episodes are sampled either
without replacement using a shuffled cycle,
while OBL episodes are sampled with replacement throughout.
Within each batch, human and OBL episodes are concatenated and randomly permuted.

\paragraph{Epoch Definition.}
To keep optimisation schedules interpretable under mixture training, we define one epoch as
approximately one pass over the human dataset.
Concretely, if each step uses $k_h$ human episodes, we set
\[
\texttt{steps\_per\_epoch}
\;=\;
\left\lceil \frac{|\mathcal{D}_{\mathrm{H}}|}{k_h} \right\rceil.
\]
Learning-rate schedules, logging, and early stopping are all defined relative to this epoch notion.

\paragraph{Oversampling Sweeps and Selected Fractions.}
We sweep the human fraction \texttt{human\_frac} and select values that maximise held-out human validation performance.
For all models, we select the fraction that maximises non-noop action prediction accuracy on the human validation set.

Empirically, we find:
\begin{itemize}
    \item \textbf{VAE models:} \texttt{human\_frac} $=0.05$ is optimal, yielding held-out human
    accuracy of $0.635$, compared to $0.566$ when trained on the 2k human dataset alone.
    \item \textbf{BC models:} \texttt{human\_frac} $=0.10$ is optimal, yielding held-out human
    accuracy of $0.543$, compared to $0.519$ under human-only training.
\end{itemize}
These results indicate that a small amount of human anchoring is sufficient to preserve
human-plausible behaviour, while OBL supplementation substantially improves coverage and generalisation.

\paragraph{Interpretation.}
Mixture training should be viewed as injecting a structured, zero-shot prior into the imitation
problem, with the human fraction controlling the strength of anchoring to real human behaviour.

\subsection{Geometry-Based Greedy Initialisation}
\label{appendix:latent-init}

We describe a geometry-aware procedure for initialising a compact latent set
$Z \in \mathbb{R}^{M\times d}$, whose rows $z_1,\dots,z_M \in \mathbb{R}^d$ are refined
subsequently via evolutionary strategies.

Throughout, we consider a symmetric cooperative game.
Given a latent assignment $\boldsymbol{z}=(z^1,\dots,z^N)$ to the $N$ agents,
let $\boldsymbol{\pi}_{\boldsymbol{z}}$ denote the induced joint policy, where agent
$i$ executes $\pi(\cdot\mid h^i,z^i)$.
We write $\mathcal{J}(\boldsymbol{\pi}_{\boldsymbol{z}})$ for its expected return.
In particular, \emph{self-play} under a latent $z$ corresponds to the assignment
$\boldsymbol{z}=(z,\dots,z)$.

\paragraph{Dataset-Supported Latent Candidates.}
We run the encoder once per \emph{seat-local} trajectory in the dataset and collect
posterior means
\[
\mathcal{C}
\;\triangleq\;
\bigl\{
\mu_\phi(h_{1:\ell}^{i}(\tau^{(k)}))
\bigr\}_{k,\;i\in[N]},
\qquad
\mu_\phi(h)\;=\;\mathbb{E}_{q_\phi(z\mid h)}[z],
\]
yielding a large pool of dataset-supported latent candidates.

\paragraph{Plausibility Scoring.}
To bias selection toward latents that decode to coherent, non-degenerate partner
behaviours, we assign each $z\in\mathcal{C}$ a proxy plausibility score based on
greedy self-play.
For two-player Hanabi, define
\[
s(z)
\;\triangleq\;
R(z,z)
\;=\;
\mathcal{J}\bigl(\boldsymbol{\pi}_{(z,z)}\bigr),
\]
estimated via Monte Carlo rollouts of the decoded policy with both seats conditioned
on $z$.

\paragraph{Greedy Farthest-First Selection.}
We construct an initial latent set of size $M$ using a greedy farthest-first
procedure in a whitened latent space.
Let $\widehat{\Sigma}$ denote the sample covariance of $\mathcal{C}$ and define the
Mahalanobis distance
\[
d_{\mathrm{Mah}}(z,z')
\;\triangleq\;
\bigl\|\widehat{\Sigma}^{-1/2}(z-z')\bigr\|_2 .
\]
We normalise distances and scores over $\mathcal{C}$ to obtain
$\tilde d(\cdot,\cdot)\in[0,1]$ and $\tilde s(\cdot)\in[0,1]$.

We initialise with
\[
z_1 \in \arg\max_{z\in\mathcal{C}} s(z),
\]
and iteratively add
\begin{align*}
z_t
&\in
\arg\max_{z\in\mathcal{C}\setminus Z_{t-1}}
\Big[
\alpha_{\mathrm{init}}
\min_{z'\in Z_{t-1}} \tilde d(z,z')
\;+\;
(1-\alpha_{\mathrm{init}})\tilde s(z)
\Big],
\\[2pt]
Z_t &\gets Z_{t-1}\cup\{z_t\},
\end{align*}
until $|Z_M|=M$.
The parameter $\alpha_{\mathrm{init}}\in[0,1]$ controls the diversity--quality tradeoff. In all experiments, we select $\alpha_\mathrm{init} = 0.7$.
This procedure yields a heuristic for geometrically diverse initialisation over the data-supported latent manifold, and serves to warm start the subsequent search using evolutionary strategies.

\subsection{Latent Search}
\label{appendix:latent-search}

We now specify the optimisation objective used to refine a latent set
$Z=\{z_i\}_{i=1}^M$ via evolutionary strategies (ES), and define the aggregation
operators used to compute $\mathrm{SP}(Z)$ and $\mathrm{XP}(Z)$
(Section~\ref{sec:latent-modeling}).

\paragraph{Rollout Primitive.}
For two players and latents $z_i,z_j\in\mathbb{R}^d$, define the expected episodic
return
\[
R(z_i,z_j)
\;\triangleq\;
\mathcal{J}\bigl(\boldsymbol{\pi}_{(z_i,z_j)}\bigr),
\]
where seat~1 uses $\pi(\cdot\mid h,z_i)$ and seat~2 uses $\pi(\cdot\mid h,z_j)$.
In practice, we estimate $R(z_i,z_j)$ via Monte Carlo rollouts:
for independent environment seeds $\{\xi_k\}_{k=1}^K$,
\[
\widehat{R}_K(z_i,z_j)
\;=\;
\frac{1}{K}\sum_{k=1}^K r(\xi_k;z_i,z_j),
\]
with all latent-conditioned policies executed greedily.

\paragraph{Self-Play Aggregation.}
For each latent $z_i$, define its self-play score
\[
\widehat{s}_i
\;\triangleq\;
\widehat{R}_{K_{\mathrm{sp}}}(z_i,z_i).
\]
We aggregate per-latent self-play scores using
\[
\mathrm{SP}(Z)
\;\triangleq\;
(1-\alpha_{\mathrm{sp}})\cdot\frac{1}{M}\sum_{i=1}^M \widehat{s}_i
\;+\;
\alpha_{\mathrm{sp}}\cdot \min_{i\in[M]} \widehat{s}_i,
\]
which prevents poorly performing latents from being masked by a high average.
We use $\alpha_{\mathrm{sp}}=0.7$ in all experiments.

\paragraph{Cross-Play Sampling and Aggregation.}
Cross-play measures coordination between distinct latents.
For each unordered pair $(i,j)$ with $i<j$, define
\[
\widehat{x}_{ij}
\;\triangleq\;
\widehat{R}_{K_{\mathrm{xp}}}(z_i,z_j).
\]
Let
\[
\mathcal{I}
\;\triangleq\;
\{(i,j):1\le i<j\le M\}
\]
denote the set of all latent pairs.
At each ES evaluation, we sample a subset
$\widetilde{\mathcal{I}}\subseteq\mathcal{I}$ of size
$|\widetilde{\mathcal{I}}|=P$ uniformly without replacement
($P=\min\{\texttt{num\_pairs\_xp},|\mathcal{I}|\}$),
and aggregate cross-play via
\begin{align*}
\mathrm{XP}(Z)
\;&\triangleq\;
\beta_{\mathrm{med}}\,
\mathrm{median}\!\left(
\{\widehat{x}_{ij}:(i,j)\in\widetilde{\mathcal{I}}\}
\right)
\\[-2pt]
&\quad+\;
(1-\beta_{\mathrm{med}})
\frac{1}{P}
\sum_{(i,j)\in\widetilde{\mathcal{I}}}
\widehat{x}_{ij}.
\end{align*}
The median term reduces sensitivity to outliers; we use
$\beta_{\mathrm{med}}=0.7$.

\paragraph{Set-Level ES Objective.}
Given $\mathrm{SP}(Z)$ and $\mathrm{XP}(Z)$, the ES objective is
\[
J(Z)
\;\triangleq\;
\mathrm{SP}(Z)
\;-\;
\lambda_{\mathrm{xp}}\cdot \mathrm{XP}(Z),
\]
where $\lambda_{\mathrm{xp}}$ controls the diversity pressure. For the evaluation suites, $\lambda_{\mathrm{xp}}=0.75$, $\mathrm{SP}(Z)=0.3\,\mathrm{mean}_j\mathrm{SP}(z_j)+0.7\min_j\mathrm{SP}(z_j)$ and $\mathrm{XP}(Z)=0.7\,\mathrm{median}_{j<k}\mathrm{XP}(z_j,z_k)+0.3\,\mathrm{mean}_{j<k}\mathrm{XP}(z_j,z_k)$. All three unordered pairs enter XP when $M=3$.

We optimise $J$ using standard population-based ES.
Let $\psi=\mathrm{vec}(Z)$.
At each iteration, sample $\varepsilon_k\sim\mathcal{N}(0,I)$,
evaluate $J(\psi+\sigma\varepsilon_k)$ for $k=1,\dots,K$,
normalise the resulting scores to zero mean and unit variance,
and update
\[
\psi
\;\leftarrow\;
\psi
\;+\;
\eta\cdot\frac{1}{\sigma K}
\sum_{k=1}^K
\widetilde{J}_k\,\varepsilon_k,
\]
where $\widetilde{J}_k$ denotes the normalised objective values.

\paragraph{Suite size and compute budgets.}
The set size $M$ is a hyperparameter of the latent-search problem and differs by use case. For the held-out latent evaluation suite in Table~\ref{tab:crossplay_main}, we run the search directly with $M=3$ on the full private human corpus; the resulting three latents are reconstructed and used as the latent test proxies. For benchmark-compliant BR-Latent training partners, we use the benchmark-permissible 2k corpus and $M=4$. For auxiliary full-corpus BR analyses in the appendix, where the goal is to train against a broader partner pool rather than define a compact evaluation suite, we use $M=8$. The $M=8$ searches are never used to generate candidate evaluation proxies.

Except for the suite-size choice and the number of sampled cross-play pairs, ES hyperparameters are shared across settings: $K=256$, noise scale $\sigma=0.1$, learning rate $\eta=0.05$, $K_{\mathrm{sp}}=32$ rollouts per latent for self-play estimation, and $K_{\mathrm{xp}}=32$ rollouts per evaluated pair for cross-play estimation. We sample $P=\min\{\texttt{num\_pairs\_xp}, \binom{M}{2}\}$ cross-play pairs per ES evaluation.

\paragraph{Choosing $M$.}
We choose $M$ according to the role of the suite. For evaluation, $M=3$ gives a compact probe comparable in scale to the two-proxy BC evaluation family while still allowing multiple pairwise cross-play relationships among recovered modes. For training-pool analyses, larger $M$ exposes the learner to a broader partner distribution when the data support it. In practice, $M$ can be increased from a small value until further increments produce redundant rather than distinct latents; in the 2k-only setting, $M=8$ produced redundant latents, so we used $M=4$.

\subsection{KL-Regularised Reinforcement Learning as a Reconstruction Operator}
\label{appendix:kl-regularised-rl}

This section details the KL-regularised reinforcement learning procedure used to implement the
reconstruction operator $\mathrm{Rec}_{\mathcal A}(\pi_{\mathrm{ref}},\delta)$ from
Section~\ref{sec:inverse-reconstruction}. Throughout, $\pi_{\mathrm{ref}}$ denotes an arbitrary
\emph{reference policy} intended to model a coherent behavioural mode (e.g.\ a behavioural-cloning policy, a latent-decoded policy $\pi(\cdot\mid h,z)$, or any other fixed policy that can be queried for
action logits on visited states).

\paragraph{Objective and KL Penalty.}
We instantiate $\mathcal A$ as PPO with an additional KL penalty to the reference policy.
Let $\pi_\theta$ be the policy being trained, and let $\tau$ denote on-policy trajectories collected
under $\pi_\theta$ in the simulator. The optimisation objective is
\begin{align*}
\max_{\theta}\;
\mathcal{J}(\pi_\theta)
\;-\;
\lambda\,
\mathbb{E}_{\tau\sim\pi_\theta}\!\left[
\sum_{t} \mathrm{KL}\!\left(\pi_{\mathrm{ref}}(\cdot\mid h_t)\,\|\,\pi_\theta(\cdot\mid h_t)\right)
\right],
\end{align*}
where $\lambda\ge 0$ is a Lagrange multiplier (dual variable) controlling the effective trust-region
radius. We additionally apply legal-action masking before forming distributions, ensuring both
$\pi_{\mathrm{ref}}$ and $\pi_\theta$ assign negligible probability to illegal moves.

\paragraph{Dual Control of the KL Budget.}
Rather than fixing $\lambda$, we adapt it online to target a prescribed KL budget, which we interpret
as the effective reconstruction radius. Let
\[
\widehat{\mathrm{KL}} \;\triangleq\;
\mathbb{E}\Big[\mathrm{KL}\!\left(\pi_{\mathrm{ref}}(\cdot\mid h)\,\|\,\pi_\theta(\cdot\mid h)\right)\Big]
\]
denote the measured reference KL over the current PPO update batch. Given a target
$\mathrm{KL}_{\mathrm{tgt}}$, we update the dual variable by a clipped proportional step
\begin{equation}
\lambda \leftarrow \mathrm{clip}\!\left(\lambda + \alpha_{\lambda}\big(\widehat{\mathrm{KL}}-\mathrm{KL}_{\mathrm{tgt}}\big),\; 0,\; \lambda_{\max}\right),
\label{eq:dual_update}
\end{equation}
where $\alpha_\lambda$ is a dual step size and $\lambda_{\max}$ is a hard cap. In our implementation, $\lambda$ is carried across PPO updates and updated according to~\eqref{eq:dual_update}. Across all RL+KL runs, we find that the target KL is quickly reached and maintained throughout training under this dual controller.

\paragraph{Architectures and Reference-Policy Interface.}
The reconstructed policy $\pi_\theta$ is an LSTM actor--critic.
The actor outputs action logits and the critic predicts a scalar value from the actor embedding.
The reference policy $\pi_{\mathrm{ref}}$ is queried at every environment step to obtain reference
logits on the same observations and recurrent state. This is followed by computing $\mathrm{KL}(\pi_{\mathrm{ref}}\|\pi_\theta)$ from the two logits vectors
(after legal-action masking). The reference can be any fixed policy capable of producing logits
(e.g.\ a BC policy, a latent-conditioned decoder with a fixed $z$, or a reconstructed policy from a
previous stage).

\paragraph{Recurrent State Reset and Episode Boundaries.}
Both the learned policy and the reference policy maintain LSTM carry states across timesteps.
When an environment instance terminates, we reset the carry for the corresponding actor to zero
before continuing rollouts in that slot.

\paragraph{Hyperparameters.}
All reconstruction experiments use a fixed PPO configuration.
Unless otherwise stated, we use two-player Hanabi with
\texttt{num\_envs}=1024 parallel environments and rollout horizon
\texttt{num\_steps}=128 per update.
Policies are trained for a total of $10^{10}$ environment steps using
\texttt{update\_epochs}=4 PPO epochs and \texttt{num\_minibatches}=4 minibatches per update.
We use discount $\gamma=0.99$, GAE parameter $\lambda_{\mathrm{GAE}}=0.95$,
clip parameter $\epsilon=0.2$, entropy coefficient $c_e=10^{-3}$,
value-function coefficient $c_v=0.5$, and global gradient clipping with
maximum norm $0.5$.

Optimisation uses Adam \citep{kingma2014adam} with a linearly decaying learning rate from $5\times10^{-4}$ to $0$ over training.
The actor--critic architecture matches the behavioural-cloning backbone:
a \texttt{MultiLayerLstm} with preprocessing MLP of width $1024$,
a single LSTM layer with $512$ hidden units,
a postprocessing MLP of width $256$,
GELU activations, and no dropout.
The critic head uses a $512$-unit hidden layer.

The KL controller uses dual step size $\alpha_\lambda=0.075$ and hard cap
$\lambda_{\max}=10.0$.
For each experiment, the target KL $\mathrm{KL}_{\mathrm{tgt}}$ is swept to instantiate different reconstruction radii, as described in
Section~\ref{sec:inverse-reconstruction}.

\paragraph{Connection to the Reconstruction Radius.}
In Section~\ref{sec:inverse-reconstruction}, reconstruction is defined as a constrained problem with
radius $\delta$. In practice, we control the radius via the target KL
$\mathrm{KL}_{\mathrm{tgt}}$ in~\eqref{eq:dual_update}. The requested target $\delta_{\mathrm{tgt}}=\mathrm{KL}_{\mathrm{tgt}}$ and achieved rollout KL $\widehat\delta$ are distinct; target sweeps index reconstructions, while achieved KL measures their realized deviation.

\subsection{Best Responses}
\label{appendix:best-responses}

This section provides implementation details for training best-response (BR) agents used in our
experiments. Across all BR variants, we \emph{fix the BR learner architecture and PPO training
hyperparameters}, and vary only the \emph{partner policy distribution} against which the BR is trained.

\paragraph{Common BR training objective.}
Each BR is trained in a two-player Hanabi environment using a PPO learner
with a recurrent (GRU) actor--critic network. During training, the BR is paired with a \emph{frozen}
partner policy drawn from a specified partner distribution. We use an \emph{annealed teacher forcing}
schedule to transition from (i) self-play, where both seats execute the BR policy, to
(ii) partner-play, where the non-BR seat executes the frozen partner policy while the BR seat
continues to execute the BR policy.

Concretely, we maintain a per-environment Bernoulli mask $\alpha_e \in \{0,1\}$ indicating whether
environment $e$ is in \emph{partner-play} mode ($\alpha_e=1$) or \emph{self-play} mode ($\alpha_e=0$).
At episode boundaries, $\alpha_e$ is resampled according to a linear annealing schedule
$\rho(u)\in[0,1]$ over update steps $u$, increasing from $0$ to $1$ between
\texttt{anneal\_start} and \texttt{anneal\_horizon}. When $\alpha_e=1$, only the designated BR seat
uses BR actions; the other seat uses partner actions. When $\alpha_e=0$, both seats use BR actions.

\paragraph{Seat Masking.}
Let $i\in\{1,2\}$ index the seat designated as the BR-controlled seat in each environment.
We construct a boolean \texttt{train\_mask} over actors (environment-seat pairs) which is true
exactly for the BR seat when $\alpha_e=1$, and true for both seats when $\alpha_e=0$.
This mask is used in two places:
(i) to choose the executed action (BR vs partner), and
(ii) to restrict PPO losses (policy/value/entropy) and normalisation (GAE statistics)
to the BR-controlled actors only. This prevents the learner from receiving gradients from the
partner-controlled seat.

\paragraph{Action Masking and recurrent state resets.}
Both BR and partner policies receive legal-action masks from the environment, and we implement
masked categorical sampling via logits shifting (subtracting a large constant from illegal actions).
Recurrent hidden states are reset on episode termination using per-actor done flags.
For LSTM-based partner policies we use an explicit hidden-state-reset wrapper; for the BR GRU
we use a scanned GRU module that resets the carry on done.

\paragraph{BR Learner Architecture.}
The BR policy is a recurrent actor--critic with a GRU core:
observations are embedded by a linear layer (dimension \texttt{fc\_dim\_size}),
passed through a GRU (\texttt{gru\_hidden\_dim}), and mapped to action logits and a scalar value.
This architecture is held fixed across all BR variants.

\paragraph{Optimisation and Hyperparameters.}
All BRs are trained with the same PPO hyperparameters:
learning rate schedule (\texttt{anneal\_lr}), rollout length (\texttt{num\_steps}),
parallel environments (\texttt{num\_envs}), total timesteps (\texttt{total\_timesteps}),
PPO epochs (\texttt{update\_epochs}), minibatches (\texttt{num\_minibatches}),
discount $\gamma$, GAE parameter $\lambda$, clipping parameter $\epsilon$,
entropy coefficient, value coefficient, and global gradient clipping.
For reference, we use:
\begin{itemize}
    \item $\texttt{lr}=5\times 10^{-4},\;$
    \item $\texttt{num\_envs}=1024,\;$
    \item $\texttt{num\_steps}=128,\;$
    \item $\texttt{total\_timesteps}=10^{10},\;$
    \item $\texttt{update\_epochs}=4,\;$
    \item $\texttt{num\_minibatches}=4,\;$
    \item $\gamma=0.99,\;$
    \item $\lambda=0.95,\;$
    \item $\epsilon=0.2,\;$
    \item $c_e=0.01,\;$
    \item $c_v=0.5,\;$
    \item $\texttt{max\_grad\_norm}=0.5.$
\end{itemize}

\paragraph{Partner Distributions (BR variants).}
We instantiate different BR variants by changing only how the frozen partner actions are produced.

\begin{itemize}
  \item \textbf{BR-BC.}
  The partner is a behavioural cloning (BC) policy implemented as an LSTM actor--critic.
  We load the BC actor parameters from a saved checkpoint (safetensors), stop gradients through
  the partner parameters, and sample partner actions at each step. The teacher-forcing mask
  determines whether the partner controls the non-BR seat (partner-play) or the BR controls both seats (self-play).

  \item \textbf{BR-BC-Reconstruct.}
  The partner is an RL+KL policy trained with a BC reference. The partner has the same LSTM actor interface. Training otherwise matches BR-BC.

  \item \textbf{BR-Latent.}
  The partner is a latent-conditioned decoder policy derived from the learned VAE.
  Each environment samples a latent index $k_e\in\{1,\dots,K\}$ at episode start and holds it fixed
  for the episode. The partner policy is the decoder conditioned on $z_{k_e}$, implemented as an
  LSTM that consumes concatenated inputs $(o_t, z_{k_e})$. Partner actions are produced by applying
  the frozen decoder with the per-environment latent broadcast to seats; the BR again controls only
  the designated seat during partner-play.

  \item \textbf{BR-Latent-Reconstruct.}
  The partner distribution consists of $K$ frozen RL+KL policies each trained with a differing latent-conditioned VAE decoder reference. Each environment samples an index $k_e \in \{1, \dots, K\}$. At each episode start, environment $e$ samples an index $k_e$ and uses partner
  $k_e$ for the entire episode. Implementation-wise, we maintain a bank of partner recurrent states for all $K$ partners, compute (and sample) all $K$ partner action distributions on the full actor
  batch, and gather the selected partner action according to $k_e$ (broadcast across seats).
\end{itemize}

\paragraph{Summary.}
All BR agents share the same PPO learner and architecture; differences arise solely from the frozen partner policy class and how partners are sampled per episode. This isolates the impact of partner modeling on downstream BR performance.

\subsection{BC-Based Human Proxies}
\label{appendix:bc-human-proxies}

This section describes how we construct BC-based human proxy partners used for both benchmark-compliant evaluation and suite-dependence analysis.

\paragraph{Overview.}
BC-based proxies are intended to approximate the \emph{marginal} behaviour of the human population underlying the offline dataset.
Each proxy is obtained by training a behavioural cloning (BC) policy on the same offline human data, with diversity arising only from stochasticity in optimisation and
hyperparameter variation.

Our construction mirrors the proxy-generation procedure in \citet{dizdarevic2025ad}.

\paragraph{Behavioural Cloning Training.}
The BC is an LSTM actor--critic trained to minimise action cross-entropy on the offline
human dataset.
The architecture, observation preprocessing, legal-action masking, and optimisation setup
match those used for BC baselines elsewhere in the paper (Appendix~\ref{appendix:best-responses}),
ensuring comparability across methods.

No attempt is made to explicitly enforce diversity or incompatibility between BC proxies.
As a result, these proxies typically exhibit high cross-play and cluster closely in latent
space (Table~\ref{tab:crossplay_main}, Figure~\ref{fig:concentration}), reflecting
concentration around a shared marginal estimator of population behaviour.

\paragraph{Reconstruction via RL+KL.}
To obtain reconstructed BC-based proxies, we apply KL-regularised reinforcement learning with the BC as an anchor. To induce variability and diversity, hyperparameters are randomized, including KL-regularisation strength, entropy coefficients, gradient clipping, learning rate, etc.

\subsection{Compute Resources}
\label{app:compute}

All large-scale Hanabi training jobs reported in this paper were run with one GPU per seed, using NVIDIA A40 or NVIDIA L40S GPUs. This includes behavioural-cloning and VAE training runs, KL-regularised PPO reconstruction runs, and best-response PPO runs. A typical single-seed Hanabi job took on the order of several hours to one day, depending on the job type and configuration. The full set of Hanabi results required many such independent single-GPU jobs, since we sweep VAE variants and masking settings, dataset sizes, latent-search initialisations, reference-policy fidelities, KL reconstruction radii, synthetic generator families, and best-response training/evaluation seeds.

The iterated two-lever diagnostic study is substantially cheaper. Those experiments were run on A40 GPUs and use a small 2-player, 2-action, 8-round coordination game with exact dynamic-programming evaluation rather than Monte Carlo evaluation. The OP-PPO+KL diagnostic sweep uses 2M environment steps per run, five PPO seeds per behavioural-cloning checkpoint, and a nine-point KL-target grid for each branch. In total, the main KL-target sweep comprised 504 OP-PPO+KL runs, plus a small number of boundary-expansion reruns. Individual lever-game runs are short; the dominant cost is XLA compilation rather than environment simulation. Using grouped dispatch to amortise JIT compilation across runs, the complete lever-game sweep took on the order of a few GPU-hours.

We did not use multi-GPU distributed training for individual runs. The overall compute cost is therefore dominated by the number of independent single-GPU seeds and sweeps rather than by the resource footprint of any one run. The binary signaling-game experiment in Appendix~\ref{app:toy-signaling} is computationally negligible and can be reproduced on CPU.

\paragraph{Independent construction and additional compute.}
The original encoder/search uses seed 0 and 1,000 ES iterations with farthest-first initialization. The second uses encoder seed 2, three fitted-prior samples and 3,000 ES iterations. Both reuse the human source and reconstruction seed 1. For the Hanabi construction, after calibration, approximate A100 costs are 2 GPU-hours for the VAE, 3 for search and 26 per reconstruction, totaling 83 GPU-hours, or about 31 elapsed hours with three parallel reconstruction GPUs. These author-recorded estimates supplement the historical A40/L40S resources above and exclude calibration refitting. A new-domain map adds $N_{\rm ref}N_{\rm target}N_{\rm seed}$ reconstruction runs plus reference training/evaluation; reliable total timing for the historical calibration sweep was not preserved.

\paragraph{Requested and achieved KL notation.}
In the notation of Section~\ref{sec:inverse-reconstruction}, the measured rollout quantity is
\begin{equation}
\widehat\delta(\theta)=\mathbb E_{h\sim d_{\pi_\theta}}D_{\mathrm{KL}}(\pi_{\mathrm{ref}}(\cdot\mid h)\Vert\pi_\theta(\cdot\mid h)),
\end{equation}
with both policies renormalised over legal actions. PPO maximises $J(\pi_\theta)-\lambda\widehat\delta(\theta)$. Equation~\eqref{eq:dual_update} uses $\widehat{\mathrm{KL}}=\widehat\delta$ and $\mathrm{KL}_{\mathrm{tgt}}=\delta_{\mathrm{tgt}}$; equivalently,
\begin{equation}
\lambda_{k+1}=\mathrm{clip}\!\left(\lambda_k+\alpha_\lambda[\widehat\delta_k-\delta_{\mathrm{tgt}}],0,\lambda_{\max}\right).
\end{equation}
For the cross-episode transfer test, both models use a 32-nat latent information budget and transfer uses the eight nearest held-out seat trajectories in latent space.

\section{Latent prediction and transfer diagnostics}

\begin{table}[t]
\centering
\small
\setlength{\tabcolsep}{4.5pt}
\renewcommand{\arraystretch}{0.96}
\begin{tabular}{lccc}
\toprule
Model & Self NLL & kNN Transfer NLL & Transfer Gap \\
\midrule
Unreg. VAE & 0.24 $\pm$ 0.004 & 2.92 $\pm$ 0.02 & 2.67 $\pm$ 0.02 \\
Masked VAE & 0.41 $\pm$ 0.01  & 2.19 $\pm$ 0.02 & 1.79 $\pm$ 0.02 \\
\midrule
\end{tabular}
\caption{
\textbf{Cross-episode transfer at matched information budget.}
Self NLL measures reconstruction using the inferred latent for the same episode; kNN Transfer NLL measures prediction when that latent is reused on the eight nearest held-out seat trajectories in latent space.
With the latent KL budget fixed at 32 nats, the masked VAE sacrifices self-reconstruction but improves transfer and reduces the self-to-transfer gap, indicating more reusable latent structure.
}
\label{tab:cross_episode_transfer}
\vspace{-8pt}
\end{table}

\clearpage

\section{Human Support and Distributional Audits}
\label{app:rebuttal-audits}
\subsection{Data populations and human grounding}
The original directional coverage audit uses 5,000 human games (10,000 seat-game points) and 500 self-play games per proxy. The independent construction repeats this calculation on the same frozen 19-dimensional representation and human cloud. This is separate from the disjoint 858-game human audit set used for support, likelihood and MMD. The 1,000 development games calibrate fitted choices; 991 overlap encoder training and are not held-out test data.

Human grounding combines human-data provenance, rollout support, competence, reusable latent structure and consequential return effects. It does not establish typicality of optimized conditioning vectors or superior human-agent prediction. Density percentiles compare proxy behaviour with the audit-human reference density.

\begin{table}[htbp]
\centering\small
\begin{adjustbox}{max width=\linewidth}
\begin{tabular}{lllll}
\toprule
Proxy & Median human-density percentile & Fraction below human 5th pct. & Median Mahalanobis pct. & Fraction above human 99th pct. \\
\midrule
latent\_proxy\_0 & 45.8 & 2.3\% & 48.5 & 0.7\% \\
latent\_proxy\_1 & 55.5 & 1.6\% & 41.8 & 0.2\% \\
latent\_proxy\_2 & 49.0 & 1.0\% & 42.3 & 0.6\% \\
\bottomrule
\end{tabular}
\end{adjustbox}
\caption{Original reconstructed latent proxies: support under the disjoint audit-human behaviour density and covariance.}
\end{table}

\begin{table}[htbp]
\centering\small
\begin{adjustbox}{max width=\linewidth}
\begin{tabular}{llllll}
\toprule
Proxy & SP & 95\% CI & Mean symmetrized XP & 95\% CI & SP-XP \\
\midrule
latent\_proxy\_0 & 19.89 & [19.81, 19.97] & 12.12 & [11.91, 12.32] & 7.77 \\
latent\_proxy\_1 & 22.26 & [22.12, 22.39] & 9.33 & [9.08, 9.58] & 12.93 \\
latent\_proxy\_2 & 21.67 & [21.56, 21.77] & 15.08 & [14.86, 15.29] & 6.58 \\
\bottomrule
\end{tabular}
\end{adjustbox}
\caption{Original latent proxy competence and incompatibility on 1,024 common games per ordered pairing. SP denotes self-play and XP symmetrized cross-play.}
\end{table}

\begin{table}[htbp]
\centering\small
\begin{adjustbox}{max width=\linewidth}
\begin{tabular}{lllll}
\toprule
Latent & 5-NN pct. & 10-NN pct. & 20-NN pct. & Mahalanobis pct. \\
\midrule
z0 & 75.2 & 71.4 & 66.9 & 100.0 \\
z1 & 31.1 & 31.7 & 27.7 & 100.0 \\
z2 & 34.1 & 34.7 & 37.3 & 100.0 \\
\bottomrule
\end{tabular}
\end{adjustbox}
\caption{Selected original code geometry. Global posterior Mahalanobis support is unfavourable despite ordinary local neighbours.}
\end{table}

\begin{table}[htbp]
\centering\small
\begin{adjustbox}{max width=\linewidth}
\begin{tabular}{llll}
\toprule
Suite & Equal-weight NLL & 95\% CI & Fitted-weight NLL \\
\midrule
Raw BC & 0.9635 & [0.9444, 0.9831] & 0.9635 \\
Raw latent & 4.3065 & [4.2316, 4.3837] & 4.2970 \\
Raw BC + latent & 0.9848 & [0.9660, 1.0044] & 0.9635 \\
Reconstructed BC & 1.0216 & [0.9996, 1.0443] & 1.0113 \\
Reconstructed latent & 3.3927 & [3.3316, 3.4539] & 3.3814 \\
Reconstructed BC + latent & 1.0357 & [1.0142, 1.0584] & 1.0113 \\
\bottomrule
\end{tabular}
\end{adjustbox}
\caption{Held-out exact-action NLL. A mixture component is fixed jointly across both seats for a complete game. Equal weights are primary; development-fitted weights are secondary.}
\end{table}
Pooled BC is the stronger exact-action predictor. In the fitted BC-plus-latent likelihood mixture, latent components receive effectively zero weight. Adding them with equal weights dilutes BC mass. This differs from per-trajectory latent reconstruction, which infers a code using the target trajectory itself. The selected code and the posterior obtained by re-encoding its rollouts are also different objects.
\subsection{Independent directional coverage and support}
The KL estimand is the Gaussian plug-in estimate $D_{\rm KL}(H\Vert\sum_j\alpha_j P_j)$ in the fixed behaviour space. Component Gaussian fits use shrinkage covariance; mixture weights optimize human-cloud coverage and do not estimate convention prevalence. The union is an enlarged mixture family, so its improvement should be interpreted as complementary fitted coverage. Downstream return comparisons instead use equal proxy weights.

\begin{table}[htbp]
\centering\small
\begin{adjustbox}{max width=\linewidth}
\begin{tabular}{lll}
\toprule
Suite & Human$\to$suite reverse KL & Fitted weights \\
\midrule
bc & 3.994 & 0.000, 1.000 \\
latent & 2.417 & 0.134, 0.203, 0.663 \\
combined & 2.132 & 0.004, 0.309, 0.098, 0.000, 0.590 \\
\bottomrule
\end{tabular}
\end{adjustbox}
\caption{Independent-suite directional coverage and fitted mixture weights. The original BC/latent/union values are 4.13/3.21/2.88.}
\end{table}
The point combined-minus-BC KL is $-1.862$; the whole-game bootstrap mean is $-2.052$ with 95\% interval $[-3.069,-1.360]$. Each of 1,000 bootstrap replicates resamples whole human games and proxy games, refits the densities and mixture weights, and evaluates with Monte Carlo samples. Tail rescue is 95.5\% in BC's lowest-density decile (bootstrap interval [92.7\%,97.6\%]) and 84.6\% in its lowest-density quartile. This extends the original 87.2\% bottom-decile result.
Leaving out latent 1, 2 or 3 gives reverse KL 2.519, 2.539 or 4.085, respectively; complementarity belongs to the full suite, not every subset. Pooling old and new latent candidates improves latent-only reverse KL from 3.239 to 2.367 in the repeated calculation.

\begin{table}[htbp]
\centering\small
\begin{adjustbox}{max width=\linewidth}
\begin{tabular}{lllll}
\toprule
Proxy & Median behavior-density percentile & Below human 5th pct & Latent Mahalanobis pct & 10-NN pct \\
\midrule
latent\_new\_1 & 50.4 & 1.6\% & 100.0 & 99.4 \\
latent\_new\_2 & 53.4 & 0.8\% & 100.0 & 99.8 \\
latent\_new\_3 & 48.7 & 2.6\% & 100.0 & 99.4 \\
\bottomrule
\end{tabular}
\end{adjustbox}
\caption{Independent proxy behaviour support and conditioning-code geometry. Behavioural support does not imply typical selected codes.}
\end{table}
Raw-reference to reconstructed-proxy nearest-centroid identity is preserved for all three second-suite references. Their conditioning codes nevertheless lie at the 100th Mahalanobis percentile and 99.4--99.8th 10-NN percentile. Claims of human support refer to decoded rollout behaviour, not globally typical posterior samples.
\subsection{Full-dimensional MMD and energy distance}
We compare whole-game distributions using full 19-D development-standardized behaviour vectors and raw 32-D posterior means. Both seats stay together in game resampling and permutation. The primary multi-bandwidth Gaussian kernel uses bandwidth factors 0.5, 1 and 2; bandwidth-specific checks and energy distance corroborate the conclusions. MMD uses 10,000 permutations and 10,000 distribution-bootstrap replicates. Original-suite Holm correction covers the 20 comparisons across the two representations; the second analysis corrects across 30 comparisons in the three representations. Proxy components receive equal weight in these distributional tests.

\begin{table}[htbp]
\centering\small
\begin{adjustbox}{max width=\linewidth}
\begin{tabular}{lllllll}
\toprule
Comparison & multi-kernel MMD$^2$ & 95\% CI & raw p & Holm p (20) & energy & energy 95\% CI \\
\midrule
human\_vs\_bc & 0.011335 & [0.010050, 0.013679] & 9.999e-05 & 0.0019998 & 0.147300 & [0.130478, 0.177853] \\
human\_vs\_latent & 0.035335 & [0.032671, 0.038806] & 9.999e-05 & 0.0019998 & 0.434881 & [0.401148, 0.479686] \\
bc\_vs\_latent & 0.049956 & [0.047379, 0.053272] & 9.999e-05 & 0.0019998 & 0.619721 & [0.587093, 0.661884] \\
bc\_vs\_latent\_12 & 0.044805 & [0.042171, 0.048204] & 9.999e-05 & 0.0019998 & 0.557209 & [0.524506, 0.600174] \\
bc\_vs\_latent\_13 & 0.079062 & [0.075402, 0.083607] & 9.999e-05 & 0.0019998 & 0.973076 & [0.927638, 1.030203] \\
bc\_vs\_latent\_23 & 0.033441 & [0.031229, 0.036515] & 9.999e-05 & 0.0019998 & 0.417169 & [0.389537, 0.456129] \\
bc\_proxy\_1\_vs\_2 & 0.000572 & [0.000670, 0.002402] & 0.00809919 & 0.00809919 & 0.007602 & [0.009424, 0.031239] \\
latent\_1\_vs\_2 & 0.054531 & [0.050031, 0.060860] & 9.999e-05 & 0.0019998 & 0.646017 & [0.593195, 0.722601] \\
latent\_1\_vs\_3 & 0.005911 & [0.005073, 0.008444] & 9.999e-05 & 0.0019998 & 0.066737 & [0.058716, 0.097273] \\
latent\_2\_vs\_3 & 0.028849 & [0.025633, 0.034037] & 9.999e-05 & 0.0019998 & 0.346751 & [0.308995, 0.410855] \\
\bottomrule
\end{tabular}
\end{adjustbox}
\caption{Original behaviour-space MMD and energy distance, with bootstrap intervals and Holm correction.}
\end{table}

\begin{table}[htbp]
\centering\small
\begin{adjustbox}{max width=\linewidth}
\begin{tabular}{lllllll}
\toprule
Comparison & multi-kernel MMD$^2$ & 95\% CI & raw p & Holm p (20) & energy & energy 95\% CI \\
\midrule
human\_vs\_bc & 0.016012 & [0.014601, 0.018551] & 9.999e-05 & 0.0019998 & 0.349269 & [0.318271, 0.405642] \\
human\_vs\_latent & 0.090712 & [0.087629, 0.094598] & 9.999e-05 & 0.0019998 & 1.833516 & [1.766632, 1.918758] \\
bc\_vs\_latent & 0.092153 & [0.089745, 0.095433] & 9.999e-05 & 0.0019998 & 1.854555 & [1.802963, 1.925494] \\
bc\_vs\_latent\_12 & 0.075026 & [0.072794, 0.078230] & 9.999e-05 & 0.0019998 & 1.479719 & [1.432324, 1.549042] \\
bc\_vs\_latent\_13 & 0.165244 & [0.161910, 0.169521] & 9.999e-05 & 0.0019998 & 3.310767 & [3.239506, 3.403218] \\
bc\_vs\_latent\_23 & 0.080810 & [0.078316, 0.084171] & 9.999e-05 & 0.0019998 & 1.602739 & [1.551330, 1.674998] \\
bc\_proxy\_1\_vs\_2 & 0.004449 & [0.003887, 0.007071] & 9.999e-05 & 0.0019998 & 0.097450 & [0.085818, 0.155545] \\
latent\_1\_vs\_2 & 0.236847 & [0.232278, 0.242633] & 9.999e-05 & 0.0019998 & 4.461019 & [4.377465, 4.575772] \\
latent\_1\_vs\_3 & 0.114544 & [0.109835, 0.120644] & 9.999e-05 & 0.0019998 & 2.076301 & [1.993441, 2.192003] \\
latent\_2\_vs\_3 & 0.184046 & [0.180888, 0.188493] & 9.999e-05 & 0.0019998 & 3.417411 & [3.363381, 3.503303] \\
\bottomrule
\end{tabular}
\end{adjustbox}
\caption{Original raw-VAE-space MMD and energy distance, with bootstrap intervals and Holm correction.}
\end{table}
The joint-bootstrap human-proximity contrast $\mathrm{MMD}^2(H,B)-\mathrm{MMD}^2(H,L)$ is $-0.024000\;[-0.027372,-0.020450]$ in behaviour space and $-0.074701\;[-0.078469,-0.070675]$ in VAE space, favouring BC. Original within-latent heterogeneity exceeds BC by $0.029192\;[0.026160,0.032241]$ and $0.174030\;[0.169906,0.177564]$, respectively.

\begin{table}[htbp]
\centering\small
\begin{adjustbox}{max width=\linewidth}
\begin{tabular}{lllll}
\toprule
Representation & H–BC MMD$^2$ & H–latent MMD$^2$ & BC–latent MMD$^2$ & Latent-within minus BC-within \\
\midrule
behavior & 0.0167 & 0.0125 & 0.0256 & 0.0156 [0.0134, 0.0177] \\
vae\_independent & 0.0186 & 0.0466 & 0.0568 & 0.2088 [0.2038, 0.2133] \\
vae\_original & 0.0227 & 0.0497 & 0.0630 & 0.2325 [0.2266, 0.2379] \\
\bottomrule
\end{tabular}
\end{adjustbox}
\caption{Independent-suite distributional comparison. Greater within-latent heterogeneity repeats in all three representations; human proximity depends on representation.}
\end{table}
Thus latent-family heterogeneity is not confined to the hand-crafted behaviour coordinates. However, the original suite is farther from humans under MMD in both spaces, while the independent suite is closer only in behaviour space. MMD is symmetric and does not establish directional coverage. The human-to-mixture reverse KL and BC-tail rescue support the distinct, representation-specific complementarity claim. Neither analysis tests whether proxy scores predict actual human-agent performance.

\clearpage

\section{Temporal Stability of the Episode-Level Latent}
\label{app:temporal-latent-stability}

The latent model infers one convention component \(z\) for each seat
trajectory.  This is a modeling restriction on the convention component, not
on behavior itself.  The decoder is an autoregressive LSTM, so
\(\pi_\theta(a_t\mid h_t,z)\) and its realized actions may change with the
history \(h_t\) even when \(z\) is fixed.  Genuine changes in a convention
component \(z_t\), however, are outside the fitted model.  We performed the following diagnostic of within-game variation.

\paragraph{Protocol.}
We froze the masked 32-dimensional encoder and evaluated all 858 held-out
human games; every game contained at least 24 local decisions per seat.  A
separate set of 1,000 development games was used for every fitted choice.
For each seat we split local decisions into three contiguous equal-count
segments and also formed eight-decision windows with stride four.  We inferred
posterior means for full episodes, 25/50/75\% prefixes, segments, and windows.
We whitened them with a Ledoit--Wolf covariance fitted to development
full-episode means.  We then regressed the per-observation whitened encoder
features on additive cubic terms of normalized turn, deck size, fireworks,
information tokens, and lives, selecting ridge strength by whole-game grouped
development cross-validation.  All audit summaries use the frozen whitening
and phase model.

Phase-matched controls pair the same seat and segment positions from two
different development games.  We fit \(K\in\{2,\ldots,6\}\) residual-space
centroids by grouped development cross-validation, which selected \(K=6\).
For future prediction, the decoder was teacher-forced over the complete
recorded history and scored only final-quarter focal decisions.  The
full-episode latent is explicitly future-informed.  Finally, we compared a
mixture over constant centroid paths with a development-fitted HMM over the
same fixed centroids.  Segment-2 and segment-3 action predictions use only
earlier segment emissions, enumerate all \(K^3\) paths, and preserve the
decoder LSTM carry when \(z\) changes.  Confidence intervals below bootstrap
whole games 10,000 times, retaining both seats and all subtrajectories.

\begin{table}[t]
\centering
\small
\begin{tabular}{lcc}
\toprule
Held-out endpoint & Estimate & 95\% game-bootstrap CI \\
\midrule
Residual within-game adjacent distance & 13.498 & [13.371, 13.628] \\
Residual phase-matched between-game distance & 14.014 & [13.923, 14.107] \\
Residual within/between ratio & 0.966 & [0.958, 0.975] \\
Raw-whitened within/between ratio & 0.985 & [0.978, 0.992] \\
Endpoint-padded within/between ratio & 1.010 & [0.999, 1.021] \\
Actor-turn-only within/between ratio & 0.976 & [0.967, 0.984] \\
Adjacent residual-state persistence & 0.022 & [0.017, 0.028] \\
Phase-matched control persistence & 0.022 & [0.019, 0.026] \\
Endpoint-padded state persistence & 0.282 & [0.270, 0.295] \\
Actor-turn-only state persistence & 0.013 & [0.009, 0.017] \\
Eight-decision/stride-four persistence & 0.180 & [0.171, 0.189] \\
Segment agreement with full-episode assignment & 0.324 & [0.314, 0.335] \\
Majority-segment agreement with full assignment & 0.696 & [0.672, 0.720] \\
Prefix-25 minus matched-other NLL/action & \(+0.0896\) & [\(-0.0451\), 0.2284] \\
Dynamic-HMM minus static NLL/action & \(-1.5767\) & [\(-1.6967\), \(-1.4604\)] \\
Dynamic-HMM perplexity change (\%) & \(-47.02\) & [\(-51.52\), \(-42.46\)] \\
\bottomrule
\end{tabular}
\caption{Temporal diagnostics on locked held-out human games.  Negative NLL
and perplexity contrasts favor the switching model; positive prefix-minus-
matched NLL favors the matched other-episode control.}
\label{tab:temporal-latent-stability}
\end{table}

\paragraph{Result.}
Continuous residual distance is slightly smaller within games than under the
phase-matched between-game control, but the other diagnostics do not validate a
fixed episode component.  Discrete adjacent persistence is indistinguishable
from its matched control, and a first-quarter latent does not improve
final-quarter prediction over a phase-matched latent from another development
episode.  The actor-turn-only cadence gives the same conclusion (distance
ratio 0.976, persistence 0.013, and prefix-minus-matched NLL
\(-0.0059\;[-0.1361,0.1282]\)).  Repeating segment endpoints to the 89-frame
training horizon increases persistence to 0.282, but makes within-game
distance slightly larger than its matched control (ratio 1.010) and again
shows no prefix advantage
(\(+0.0037\;[-0.2396,0.2457]\)).  Permitting segment switches yields a large
held-out likelihood gain.
We therefore interpret one episode-level \(z\) as a coarse summary used to
construct fixed offline evaluation proxies, not as an empirically adequate
account of every within-game convention change.

\paragraph{Known-switch sensitivity and its limitation.}
Before generating synthetic hybrids, we verified the exact model invocation:
the GELU decoder reproduced 128 frozen games and returns for each of the three
selected latents exactly, and common-deck self-play means were 17.23, 16.99,
and 17.99.  We then generated all six ordered midpoint switches plus three
stationary controls, with 256 development and 512 locked audit games per
configuration, and repeated the six switches with both seats changing
together.  The development-selected residual-jump detector achieved audit
change-point AUROC 0.416 but a 0.999 stationary false-alarm rate; the HMM
switch score achieved AUROC 0.336 with the same false-alarm failure.  Their
event F1 of 0.888 is the all-positive operating point induced by the 80\%
switched condition mixture and is not evidence of useful detection.  Thus the
synthetic sensitivity check failed.  In particular, this experiment cannot
turn an absence of detected human switches into evidence for stationarity.

\paragraph{Scope and relation to adaptive partner models.}
These results narrow, rather than extend, the claim.  They do not affect the
paper's operational use of selected fixed policies as evaluation partners, but
they rule out presenting the episode-level latent as a verified model of all
Hanabi convention dynamics.  The evidence is Hanabi-specific and says nothing
about cross-domain stationarity.
TALENTS \citep{li2025modeling} dynamically reweights static
strategy experts from online partner evidence;
MeLIBA \citep{zintgraf2021deep} separates persistent character
from time-varying mental state; and
PACE \citep{ma2024fast} updates an online
peer context through context-aware exploration.  These are complementary
deployment-time partner-inference methods.  Our present objective is different:
constructing fixed, reproducible evaluation proxies from offline, unlabeled
human-human logs.

% \input{aht_hd_appendix/taget_exploratory}
% \input{aht_hd_appendix/behaviour_coverage_audit}

% \newpage
% \input{checklist.tex}

\end{document}